\documentclass[letterpaper]{article} 
\usepackage[preprint]{aaai2027}  
\usepackage[hyphens]{url}  
\usepackage{graphicx} 
\usepackage{natbib}  
\usepackage{caption} 
\usepackage{amsmath}
\usepackage{multirow}
\usepackage{booktabs}
\usepackage{array}
\definecolor{lwsnavy}{HTML}{1B2A6B}

\title{Looking Without Seeing: Visual Grounding Is Frozen at the Prompt in Vision-Language Models}
\author{
    Mahyar Ghazanfari\textsuperscript{\rm 1},
    Milad Heidari Sorkhehdizaj\textsuperscript{\rm 2},
    Peng Wei\textsuperscript{\rm 1}
}
\affiliations{
    \textsuperscript{\rm 1}The George Washington University\\
    \textsuperscript{\rm 2}University of Southern California\\
    \{mahyar.ghazanfari, pwei\}@gwu.edu, heidaris@usc.edu
}

\usepackage{xcolor}
\usepackage[most]{tcolorbox}   

\definecolor{qfill}{HTML}{FFFFFF}   \definecolor{qedge}{HTML}{1B2A6B}
\definecolor{qgrey}{HTML}{1B2A6B}   \definecolor{qbase}{HTML}{1A1A1A}
\definecolor{qgen}{HTML}{D55E00}    \definecolor{qprompt}{HTML}{0072B2}
\definecolor{qhal}{HTML}{C0392B}    \definecolor{qseen}{HTML}{1E7B4D}
\definecolor{qhalbg}{HTML}{F6DEDB}

\newtcolorbox{qualbox}{colback=qfill, colframe=qedge, boxrule=1.1pt, arc=3pt,
  left=6pt, right=6pt, top=5pt, bottom=5pt, boxsep=0pt,
  before skip=5pt, after skip=5pt}

\newcommand{\qtag}[2]{{\footnotesize\textcolor{#1}{\textbf{#2}}}}
\newcommand{\qbadge}[2]{{\footnotesize$\cdot$}\;\qtag{#1}{#2}}  
\newcommand{\hallu}[1]{\textcolor{qhal}{\textbf{#1}}}
\newcommand{\seen}[1]{\textcolor{qseen}{\textbf{#1}}}

\definecolor{qpqa}{HTML}{1E7B4D}    \definecolor{qpnocot}{HTML}{B7791F}
\definecolor{qpcap}{HTML}{7D3C98}
\definecolor{pbnavy}{HTML}{1B2A6B}  \definecolor{pbnavyfill}{HTML}{EAEEF9}
\definecolor{pbgreen}{HTML}{1E7B4D} \definecolor{pbgreenfill}{HTML}{E7F4EC}
\definecolor{pbgold}{HTML}{A67C00}  \definecolor{pbgoldfill}{HTML}{FBF3D9}
\definecolor{pbred}{HTML}{B3141B}   \definecolor{pbredfill}{HTML}{FBE8E8}
\newtcolorbox{promptbox}[1]{colback=#1fill, colframe=#1, boxrule=1.1pt, arc=3pt,
  left=6pt, right=6pt, top=5pt, bottom=5pt, boxsep=0pt,
  before skip=5pt, after skip=5pt, breakable}
\newcommand{\ptitle}[2]{{\small\textcolor{#1}{\textbf{#2}}}}

\usepackage{colortbl}
\definecolor{catnavy}{HTML}{1B2A6B}
\colorlet{catrow}{catnavy!9}
\newcommand{\fitcol}[1]{\resizebox{\ifdim\width>\linewidth\linewidth\else\width\fi}{!}{#1}}

\begin{document}

\maketitle

\begin{abstract}
Vision-language models (VLMs) keep attending to image tokens while they generate, and many
methods prune, amplify, or otherwise manipulate that generation-time attention. We investigate whether attending to image tokens during generation provides additional visual information beyond what the model has already encoded from the image and question. In option-based visual question answering, this additional access contributes little to accuracy. Cutting a model's access to the image during generation changes 34\% of its
answers, yet the changes that alter correctness are nearly as likely to help as to hurt
(46\% vs.\ 54\%); cutting the same access at the prompt makes 73\% of them harmful. Pooled over ten VLMs (2B to 32B), 87\% of the image's accuracy gain is
already secured when only the prompt can see the image. Generated tokens do use visual information: replacing the image's keys and values with those from another image harms accuracy more than removing them entirely. However, this information largely duplicates what the model has already encoded during prompt processing. Answers that need the image survive generation-time blinding as often
as they survive a strength-matched knockout of random prompt text. State corruption and a
cross-image transplant place the prompt-time encoding in mid-depth question-token
states. Blinded models keep describing the image without noticing the loss, and
chain-of-thought does not move the depth at which the answer locks in. Generation-time visual access becomes increasingly important as outputs require more detailed descriptions of the image. On the same A-OKVQA images, multiple-choice
answers keep about 100\% of the gain at the prompt, option-free answers 83\% in 7--8B
models and up to 95\% at 14B, and detailed descriptions about a third. In captioning,
blinding during generation raises object hallucination fourfold on average. Evicting
image keys and values after the prompt frees 69\% of the decode-time KV cache at a cost
of 2.1 points, and survival under blinding is a training-free confidence signal.
\end{abstract}

\begin{links}
    \link{Code}{https://github.com/Mahyar-GH79/looking-without-seeing}
\end{links}

\section{Introduction}

When a vision-language model (VLM) answers a question about an image, it keeps
attending to the image tokens at every step of generation. Two research lines
act on that behavior. Token-pruning and cache-compression
methods decide \emph{which} image tokens generation may attend to
\citep{chen2024fastv,lin2025vtw,xing2025pyramiddrop,yang2025topv,wan2024lookm}, while
hallucination-mitigation methods push attention back toward the image to restore
visual grounding \citep{liu2024pai,huang2024opera,leng2024vcd}. Both assume that what
a model reads from the image while generating carries visual information the model
does not already have.

\begin{figure*}[t]
\centering
\includegraphics[width=1.0\textwidth]{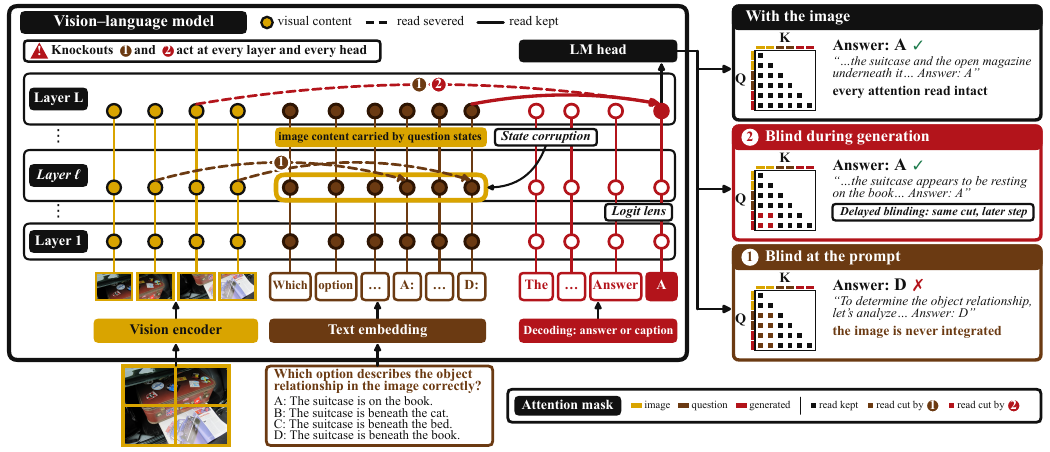}
\caption{Experimental framework. The VLM reads image tokens (gold) and question tokens
(brown) at the prompt, then generates (red). Arcs point in the direction information
flows, from the token being attended to (the key) to the token attending to it (the
query): an arc from an image token to a question token is the question token reading the
image. Knockout~1
(prompt-blinding) removes every text token's attention to the image, so the image is
never integrated. Knockout~2 (generation-blinding) removes it
only for generated tokens, which is equivalent to evicting the image keys and values
from the decode-time cache. Delayed blinding applies knockout~2 from a later decode step.
State corruption overwrites the question-token states at mid-depth. The logit lens reads
the depth at which the answer locks in. Right: an MMStar item (InternVL3-2B) and the
attention mask of each condition. Generation-blinding keeps the correct answer while the
reasoning text changes; prompt-blinding loses it.}
\label{fig:overview}
\end{figure*}

We test that assumption causally with two matched attention knockouts during
\emph{free-running} generation, where the model writes its own continuation
(Figure~\ref{fig:overview}). \emph{Prompt-blinding} severs all text-to-image attention at
the prompt, so the model never integrates the image. \emph{Generation-blinding} severs it
only during generation: The model processes the image and question together, then generates its answer without attending to image tokens. Earlier causal analyses either report net accuracy,
which suggests that generation-time access barely matters
\citep{zhang2025crossmodal,kaduri2024whatsimage}, or block attention layer by layer
within one forward pass \citep{yin2025lifting}. But net accuracy hides churn: an
intervention that breaks as many answers as it fixes leaves it unchanged. We therefore
vary \emph{when} the image is cut, not at which layer, and record whether each answer
\emph{flips}.

Blinding a model during generation is not a quiet intervention: it changes 34\% of all
answers, yet the changes are barely directional. Of the \emph{decisive} flips (those that
change correctness), 54\% break a correct answer and 46\% repair a wrong one; even an
uninformative perturbation would break 63\% and repair 37\%. Blinding at the prompt makes 73\%
of decisive flips harmful (Figure~\ref{fig:directionality}). Replacing the original image's keys and values with those from another image harms accuracy more than removing the original image's keys and values altogether, showing that generated tokens use the visual information they read. However, this information largely duplicates what the question tokens already encoded during prompt processing. Correct answers that need the image survive
generation-blinding as often as they survive a strength-matched knockout of random prompt
text (75\% vs.\ 72\%). Pooled over ten models, 87\% of the image's accuracy gain is
secured at the prompt.

Correct answers are substantially more resistant to generation-blinding than incorrect
ones, which flip twice as often. Under prompt-blinding this difference nearly disappears
($2.0\times$ vs.\ $1.1\times$). Causal state corruption reveals that visual information is encoded in question-token states at mid-depth. Overwriting the question-token states at mid-depth
with their image-blind counterparts destroys most of the visual advantage, even though
every later layer and every generated token can still see the image. Question-token
states taken from a different image pull the answer toward that image's answer. Blinded
mid-generation, models refer to the image as often as sighted runs do and acknowledge its
absence in 0.1\% of outputs. Reasoning aloud neither improves accuracy ($-2.9$ points) nor
moves the depth at which the answer locks in (84\% of layers with reasoning, 89\%
without), in line with reports that chain-of-thought (CoT) gains do not extend to
perception \citep{sprague2025cot,jin2026look}.

The redundancy of generation-time visual attention depends on what the output must specify. On the same A-OKVQA questions
and images, multiple-choice answers keep about 100\% of the gain at the prompt,
option-free short answers 83\% in the 7--8B models and 85--95\% in the two larger ones,
captions less, and detailed descriptions about a third on average. In captioning, blinding
during generation costs up to 90\% of caption quality and raises object hallucination
fourfold on average. The models' own predictive uncertainty also reacts an order of
magnitude more than in question answering (54\% vs.\ 6\% of a typical step's entropy), so
the question-answering result is not an artifact of an insensitive measurement.
Generation-time access to image tokens contributes little to answer selection but becomes increasingly important as outputs require more detailed visual information.

Two practical points follow. First, generation-blinding is exactly the eviction of image
keys and values from the decode-time cache, which frees 69\% of that cache at a cost of
2.1 points. Second, whether an answer survives generation-blinding is a deterministic,
training-free confidence signal. Keeping only surviving answers raises accuracy by $+8.6$
points on average at 66\% coverage, and does so in each of the six models tested.
Sampling-based self-consistency \citep{wang2023selfconsistency} gains more at matched
compute, so we present the probe as a proof of concept rather than a competing method.

Our contributions are as follows:
\begin{itemize}
\item \textbf{Flip-level anatomy.} Per-answer tracking under matched knockouts shows that,
in option-based question answering, removing image access during generation changes many
answers (34\%) but with little net direction (directionality $+0.05$, against $+0.32$ for
prompt-blinding). Image-dependent answers survive this removal as often as they survive a
matched random-text knockout.
\item \textbf{Integrated but redundant reads.} Controls without attention
renormalization, and a swap to another image's keys and values, show that generation
integrates what it reads. Yet across eight models from three language-model
families and three benchmarks, with 14B and 32B checks, the visual gain is largely
secured at the prompt.
\item \textbf{Where the encoding sits, its boundary and uses.} State corruption and a
cross-image transplant place the encoding in the question-token states at mid-depth. A
same-image format test shows the redundancy falling as outputs specify more. These
findings justify decode-time KV eviction and yield a training-free confidence signal.
\end{itemize}

\section{Related Work}

\paragraph{Visual information flow and token redundancy.}
Attention knockouts show that image content is integrated in stages and that
question positions, not image positions, directly drive the prediction
\citep{zhang2025crossmodal}; \citet{yin2025lifting} find that shallow layers move visual
content into instruction tokens while deeper layers mostly exchange it among image
tokens. Visual token representations become interpretable in vocabulary space with depth
\citep{neo2025towards}, and causal tracing places multimodal information storage in the
early-to-mid layers \citep{basu2024understanding,li2026causal}. The visual signal is
funneled through narrow token bottlenecks \citep{serra2025narrow}, a distinct subset of
attention heads \citep{kim2025interpreting}, and a few fusion layers
\citep{song2026where}, and middle layers are implicated in both integration and
hallucination \citep{jiang2025devils}. Query tokens alone support surprisingly
descriptive generation, which suggests prompt tokens already hold global image
information \citep{kaduri2024whatsimage}.

Efficiency research reaches a compatible conclusion from the opposite direction.
Attention over visual tokens is inefficient past the early layers
\citep{chen2024fastv}, visual information migrates into text tokens within the first
few layers so that all vision tokens can be withdrawn at depth \citep{lin2025vtw}, and
redundancy grows deeper in the network
\citep{xing2025pyramiddrop,yang2025topv,wan2024lookm}. These studies vary the layer, not
the generation step, and judge by net accuracy: \citet{zhang2025crossmodal} and
\citet{yin2025lifting} use single forward passes, \citet{chen2024fastv} and
\citet{lin2025vtw} optimize efficiency, and \citet{kaduri2024whatsimage} is
correlational. To tell an empty channel from one whose content is already encoded
elsewhere, one needs outcomes for each sample and a strength-matched control on the same
samples. We supply both, varying when the image is cut during free-running generation.

\paragraph{Hallucination and attention manipulation.}
Object-hallucination research attributes failures to language priors overriding visual
evidence, and intervenes at decoding time: contrastive decoding against distorted
images \citep{leng2024vcd}, penalizing over-trust of summary tokens
\citep{huang2024opera}, and amplifying attention to image tokens \citep{liu2024pai}.
A related line characterizes visual attention sinks and redistributes attention away
from them \citep{kang2025see,luo2025sink,darcet2024vision}. Our results qualify the
premise behind attention amplification in option-based question answering. Removing the
generation-time reads these methods act on flips answers nearly as often toward the
correct option as away from it, and their content is largely available from the prompt
already. Models blinded mid-generation also go on describing the image without
noticing, a causal counterpart of the ``text inertia'' these works observe
correlationally. Captioning, the regime these methods primarily target, does depend on
generation-time access, so our result narrows their scope rather than contradicting
them.

\paragraph{Chain-of-thought faithfulness and confidence estimation.}
Generated rationales can misrepresent the true cause of a model's answer
\citep{turpin2023language,lanham2023measuring,arcuschin2026chain}, CoT gains
concentrate in math and symbolic reasoning \citep{sprague2025cot}, and in the
multimodal setting CoT can harm perception tasks \citep{jin2026look}, rarely
articulates image-based biases \citep{balasubramanian2025closer}, and fails
faithfulness diagnostics \citep{lv2026spdfaith}. In text-only reasoning models,
answers cross a commitment boundary past which further reasoning has no effect
\citep{scalena2026beyond}. In our VLMs the decision locks in at nearly the same depth
with or without CoT, which fits a grounding that is largely fixed before
generation begins. Confidence in multimodal models is usually estimated by
sampling-based self-consistency \citep{wang2023selfconsistency} or by grounding-based
calibration \citep{padhi2025calibrating}.

\section{Method}

\paragraph{Models and data.}
We study eight open-weight VLMs spanning three language-model families: Qwen2.5-VL-3B
and -7B \citep{bai2025qwen25vl}, InternVL3-2B and -8B \citep{zhu2025internvl3}, and
LLaVA-OneVision-7B \citep{li2024llavaonevision} (Qwen2-family language backbones);
Idefics2-8B \citep{laurencon2024idefics2} (Mistral backbone); and Gemma3-4B and -12B
\citep{gemmateam2025gemma3} (Gemma backbone). For question answering we use three
multiple-choice benchmarks: MMStar (1{,}500 vision-indispensable questions;
\citealp{chen2024mmstar}), the multiple-choice subset of MathVista testmini (540;
\citealp{lu2024mathvista}), and MMMU validation (801; \citealp{yue2024mmmu}). Models
generate a free-form chain of thought followed by a forced answer commitment. Answers
are extracted by rule-based letter matching only, with no model-based judging. Decoding
is greedy throughout, so every intervention is deterministic and exactly reproducible.
All eight models enter the core causal comparison (24 model--dataset cells,
$n{\approx}22{,}000$ interventions). The six Qwen- and Mistral-family models form the
\emph{aligned set} used for the mechanism, captioning, and uncertainty experiments. As
larger-scale checks we add InternVL3-14B and Qwen2.5-VL-32B on the first 600 MMStar
items and the full MathVista and MMMU sets, with the language model quantized to 4-bit
NF4 \citep{dettmers2023qlora}.
Implementation details, per-model results and all additional controls are in the technical appendix (App.~A--M), which follows the references.
\paragraph{Phase-resolved attention knockout.}
Consider a prompt of length $P$ whose image tokens occupy positions
$\mathcal{I} \subset \{1,\dots,P\}$, followed by generated positions
$t = P{+}1, P{+}2, \dots$ At every layer and head, attention logits
$s_{q,k}$ are masked before the softmax,
\begin{equation}
\tilde{s}_{q,k} =
\begin{cases}
-\infty & \text{if } q \in \mathcal{Q} \text{ and } k \in \mathcal{K},\\
s_{q,k} & \text{otherwise,}
\end{cases}
\label{eq:knockout}
\end{equation}
so the remaining attention mass renormalizes over the surviving keys
\citep{geva2023dissecting}. The key set is always the image tokens,
$\mathcal{K}=\mathcal{I}$, and the query window $\mathcal{Q}$ selects the phase.
\emph{Generation-blind} uses $\mathcal{Q}=\{q : q > P\}$, so the image and question are
encoded normally. Only the first generated token, predicted at the last prompt position,
still sees the image (for one-token answers we cut from that position; App.~E).
All runs use the key-value cache, and for generated queries this mask is exactly the
eviction of the image keys and values from it. \emph{Prompt-blind} uses
$\mathcal{Q}=\{q : q > \max\mathcal{I}\}$, so no text token reads the image. Both are
compared against an unmodified \emph{base} run, and all three conditions are
free-running rather than teacher-forced, which makes answer flips observable.

\paragraph{Controls.}
The \emph{random-text knockout} tests whether any knockout of equal strength does the
same damage. It applies Eq.~\ref{eq:knockout} with
$\mathcal{Q}=\{q : q > P\}$ and $\mathcal{K}$ a random subset of non-image prompt
positions, $\mathcal{K} \subset \{2,\dots,P\}\setminus\mathcal{I}$ with
$|\mathcal{K}| = \lfloor \kappa \, |\{2,\dots,P\}\setminus\mathcal{I}| \rfloor$.
Position~1 is excluded because removing the attention sink is damaging on its own
\citep{xiao2024streamingllm,kang2025see}. The fraction $\kappa$ is calibrated on a
held-out set to match the generation-blind flip rate, and subsets are seeded per sample.
Because Eq.~\ref{eq:knockout} moves attention mass onto the text, three
generation-time controls avoid renormalization: \emph{value-zeroing} (image weights set
to zero after the softmax), \emph{mean-value} (every image value replaced by their mean),
and an \emph{image swap} (keys and values of another image with the same token layout).
Two variants restrict generation-blinding to the most- or least-attended half of the image
tokens, or to one third of the layers (App.~D). \emph{Delayed blinding}
applies the generation-blind knockout only from decode step $T$ onward,
$\mathcal{Q}=\{q : q > P + T\}$ with $T \in \{16, 48, 128\}$.

\paragraph{Causal tracing and state transplant.}
To locate where visual information resides, we adapt causal tracing
\citep{meng2022locating}. A \emph{blind} forward pass applies Eq.~\ref{eq:knockout}
with $\mathcal{Q}=\{q : q > \max\mathcal{I}\}$ during prompt encoding. This deprives the
text tokens of visual information while leaving the image-token hidden states
bit-identical to the sighted run, which we verify exactly. Writing
$h_L^{\text{sighted}}(j)$ and $h_L^{\text{blind}}(j)$ for the hidden state of token $j$
at layer $L$ under the two passes, the corrupted run replaces
\begin{equation}
h_L^{\text{sighted}}(j) \leftarrow h_L^{\text{blind}}(j) \quad \text{for } j \in S
\end{equation}
during a sighted forward pass, for a token set $S$ (the question tokens, or the image
tokens as a protocol check) and layer $L$, after which generation proceeds from the
corrupted state. We summarize the effect as
\begin{equation}
\mathrm{Destruction}(S, L) \;=\; \frac{\mathrm{Acc}_{\text{sighted}} - \mathrm{Acc}_{\text{corrupt}(S,L)}}{\mathrm{Acc}_{\text{sighted}} - \mathrm{Acc}_{\text{blind}}},
\label{eq:destruction}
\end{equation}
the fraction of the sighted-over-blind advantage that the corruption removes. We call
the blind run the \emph{question-blind} baseline: like the corrupted runs, it lets
generated tokens read the image. Values above $1$ mean the corruption pushed the model
below this baseline. A \emph{transplant} keeps the substitution on-manifold:
the donor states are those the same question produces at layer $L$ with a
\emph{different} image of the same size, while the image tokens and all generated tokens
still see the true image. We count how often the answer follows the donor, i.e., matches
the model's answer on the donor image, against chance (App.~G).

\paragraph{Flip-level metrics.}
Let $a$ and $a'$ be the base and intervened answers and $y$ the ground truth. A
\emph{flip} ($a' \neq a$) is a \emph{break} if $a = y \neq a'$, a \emph{fix} if
$a \neq y = a'$, and \emph{lateral} otherwise; breaks and fixes are the \emph{decisive}
flips. We report the flip rate and the \emph{directionality}
\begin{equation}
d \;=\; \frac{n_{\text{break}} - n_{\text{fix}}}{n_{\text{flip}}} \;\in\; [-1, 1]
\label{eq:directionality}
\end{equation}
is $+1$ when every flip breaks a correct answer and $0$ when breaks and fixes balance,
so that flips leave accuracy unchanged on average. The \emph{anchoring ratio} is
$\rho = \Pr(\text{flip} \mid a \neq y) \,/\, \Pr(\text{flip} \mid a = y)$. The \emph{landing rate} is the fraction of flipped
incorrect answers with $a' = y$. The \emph{share of the gain kept} at the prompt,
$1 - (\mathrm{Acc}_{\text{base}} -
\mathrm{Acc}_{\text{gen}})/(\mathrm{Acc}_{\text{base}} - \mathrm{Acc}_{\text{prompt}})$,
is the fraction of the image's accuracy gain that survives generation-blinding.
The landing rate is tested against a permutation null that shuffles ground-truth labels
within (model, dataset, base-answer) strata, so it preserves every letter marginal.
Uncertainty is quantified with multinomial bootstrap (2{,}000 resamples) and stratified
permutation ($p$-values from 2{,}000 shuffles).

\paragraph{Text-corpus analysis.}
Every condition stores its full generated text. We measure where blinded and base texts
first diverge, how often the post-divergence text refers to the image (a fixed lexicon of
image nouns and visual verbs), and whether a response \emph{acknowledges} the missing
image. An acknowledgment requires an explicit statement of missing access, validated
against a keyword lexicon (App.~J). The \emph{survival probe} keeps an answer if and only
if generation-blinding leaves it unchanged ($a' = a$).

\paragraph{Captioning.}
We repeat the three conditions on image captioning, with no reasoning component and a
prompt asking for a single sentence, on the Karpathy test splits \citep{karpathy2015deep}
of MS-COCO \citep{lin2014coco} (5{,}000 images) and Flickr30k
\citep{young2014flickr30k} (1{,}000), each with five references. Quality is measured by
corpus BLEU (orders 1 and 4), ROUGE-L, and CIDEr, with a self-contained implementation and
no model-based judging, and object hallucination by CHAIR \citep{rohrbach2018object}
against COCO instance annotations. Reference scores are biased by the caption
style of instruction-tuned VLMs, so our endpoint is the \emph{within-model difference}
between conditions on identical images.

\paragraph{Onset-locked uncertainty.}
A null effect of blinding could also mean an insensitive measurement, so we ask whether the
model's own predictive uncertainty responds when image access is severed at onset $T$.
We take the mean next-token entropy over the
$W$ steps after the onset minus that over the $W$ steps before it, and subtract the same
quantity in the unblinded run. Greedy decoding makes the two runs identical up to step
$T$, so the subtraction removes the natural entropy drift. We report the result relative
to a typical step's entropy, with $W=8$, $T \in \{16,48,128\}$ for question answering and
$W=2$, $T \in \{2,4,8\}$ for the much shorter captions.

\begin{table*}[t]
\centering
\small
\begin{tabular*}{\textwidth}{@{\extracolsep{\fill}}l<{\hspace{4pt}}@{}>{\hspace{4pt}}r<{\hspace{4pt}}@{}>{\hspace{4pt}}r<{\hspace{4pt}}@{}>{\hspace{4pt}}r<{\hspace{4pt}}@{}>{\hspace{4pt}}r<{\hspace{4pt}}@{}>{\hspace{4pt}}r<{\hspace{4pt}}@{}>{\hspace{4pt}}r<{\hspace{4pt}}@{}>{\hspace{4pt}}r<{\hspace{4pt}}@{}>{\hspace{4pt}}r<{\hspace{4pt}}@{}>{\hspace{4pt}}r@{}}
\toprule
 & \multicolumn{3}{c}{\textbf{MMStar}} & \multicolumn{3}{c}{\textbf{MathVista}} & \multicolumn{3}{c}{\textbf{MMMU}} \\
\cmidrule(lr){2-4} \cmidrule(lr){5-7} \cmidrule(lr){8-10}
\textbf{Model} & \textbf{Base} & \textbf{$\Delta$Gen.} & \textbf{$\Delta$Prompt} & \textbf{Base} & \textbf{$\Delta$Gen.} & \textbf{$\Delta$Prompt} & \textbf{Base} & \textbf{$\Delta$Gen.} & \textbf{$\Delta$Prompt} \\
\midrule
\multicolumn{10}{@{}l}{\textcolor{lwsnavy}{\textbf{Small models (2B--12B)}}} \\
Qwen2.5-VL-3B & 47.7 & $-$5.3 & $-$27.3 & 61.7 & $-$4.4 & $-$19.6 & 43.0 & $-$0.6 & $-$15.2 \\
Qwen2.5-VL-7B & 55.1 & $-$3.8 & $-$29.0 & 68.1 & $-$4.1 & $-$20.3 & 48.8 & $+$0.3 & $-$7.6 \\
InternVL3-2B & 53.5 & $-$0.9 & $-$28.3 & 64.3 & $-$5.0 & $-$14.3 & 46.1 & $-$1.9 & $-$7.5 \\
InternVL3-8B & 62.4 & $-$0.7 & $-$33.3 & 74.8 & $+$0.6 & $-$16.3 & 56.6 & $+$1.8 & $-$9.9 \\
Idefics2-8B & 44.3 & $-$0.5 & $-$16.0 & 52.8 & $-$1.4 & $-$27.0 & 41.4 & $+$0.6 & $-$15.5 \\
LLaVA-OneVision-7B & 49.0 & $-$1.6 & $-$22.5 & 62.6 & $-$5.0 & $-$11.5 & 43.3 & $-$1.2 & $-$5.7 \\
Gemma3-4B & 48.4 & $-$6.0 & $-$18.5 & 52.8 & $-$2.7 & $-$7.9 & 43.5 & $-$0.2 & $-$3.7 \\
Gemma3-12B & 56.7 & $-$4.8 & $-$24.8 & 62.6 & $-$4.2 & $-$11.3 & 51.1 & $-$1.1 & $-$8.9 \\
\midrule
\textbf{All small models} & \textbf{52.1} & \textbf{$-$2.9} & \textbf{$-$25.0} & \textbf{62.6} & \textbf{$-$3.3} & \textbf{$-$16.1} & \textbf{46.9} & \textbf{$-$0.3} & \textbf{$-$9.5} \\
\addlinespace[4pt]\midrule\addlinespace[5pt]
\multicolumn{10}{@{}l}{\textcolor{lwsnavy}{\textbf{Large models (14B--32B)}}} \\
InternVL3-14B & 67.4 & $-$3.3 & $-$37.6 & 76.7 & $-$0.6 & $-$17.0 & 61.2 & $-$0.2 & $-$12.6 \\
Qwen2.5-VL-32B & 64.5 & $-$6.9 & $-$34.2 & 73.6 & $-$1.6 & $-$16.7 & 56.9 & $-$1.9 & $-$8.8 \\
\bottomrule
\end{tabular*}
\caption{Accuracy with the image (\emph{Base}) and the change when the image is severed
during generation ($\Delta$Gen.) or at the prompt ($\Delta$Prompt), in percentage
points. The pooled row covers the eight small models. All prompt-blind changes except
Gemma3-4B on MMMU are significant at $p<0.01$ under McNemar's test. Generation-blind changes
are significant for four of the eight small models on MMStar, sporadically on MathVista, and
for none on MMMU; for the large models (4-bit language model; first 600 MMStar items, full
MathVista and MMMU), only Qwen2.5-VL-32B on MMStar is significant. Small-model cells contain
1{,}484--1{,}500 items (MMStar), 494--540 (MathVista), and 526--801 (MMMU).}
\label{tab:accuracy}
\end{table*}

\begin{table*}[t]
\centering
\small
\begin{tabular*}{\textwidth}{@{\extracolsep{\fill}}l@{\hspace{6pt}}l@{\hspace{6pt}}r@{\hspace{6pt}}r@{\hspace{6pt}}r@{\hspace{6pt}}r@{\hspace{6pt}}r@{\hspace{6pt}}r@{\hspace{6pt}}r@{}}
\toprule
\textbf{\shortstack[l]{Blinding\\phase}} & \textbf{Dataset} & \textbf{\shortstack{Flip\\rate (\%)}} & \textbf{\shortstack{Break:Fix\\(\% of decisive)}} & \textbf{\shortstack{Direction-\\ality}} & \textbf{P(flip $\mid$ correct)} & \textbf{P(flip $\mid$ wrong)} & \textbf{Landing (\%)} & \textbf{Chance (\%)} \\
\midrule
Generation & MMStar & 32 & 55:45 & $+$0.07 & 23 & 42 & 49 & 33 \\
 & MathVista & 31 & 57:43 & $+$0.10 & 20 & 51 & 53 & 34 \\
 & MMMU & 39 & 51:49 & $+$0.01 & 26 & 51 & 44 & 33 \\
 & \textbf{pooled} & \textbf{34} & \textbf{54:46} & \textbf{$+$0.05} & \textbf{23} & \textbf{46} & \textbf{48} & \textbf{33} \\
\midrule
Prompt & MMStar & 68 & 78:22 & $+$0.39 & 69 & 66 & 32 & 32 \\
 & MathVista & 50 & 71:29 & $+$0.33 & 43 & 62 & 51 & 33 \\
 & MMMU & 57 & 64:36 & $+$0.18 & 50 & 62 & 40 & 31 \\
 & \textbf{pooled} & \textbf{61} & \textbf{73:27} & \textbf{$+$0.32} & \textbf{58} & \textbf{64} & \textbf{37} & \textbf{32} \\
\bottomrule
\end{tabular*}
\caption{Flip-level anatomy of the two blinding interventions (six aligned models: all small models except the Gemma 3 family).
Break:Fix gives the split of decisive flips into answers broken
(correct$\to$incorrect) and fixed (incorrect$\to$correct). Landing: share of flipped
wrong answers that land on the correct option, against a stratified permutation null
(Chance).}
\label{tab:flips}
\end{table*}

\section{Results}

\subsection{Grounding Is Largely Fixed at the Prompt}

Table~\ref{tab:accuracy} reports the core asymmetry for eight small and two large models on
three benchmarks. Prompt-blinding removes most of
the image's benefit. Pooled over the small models ($n{=}22{,}289$), accuracy falls from
52.7\% to 33.6\%, a drop of $19.0$ points that reaches $33.3$ for InternVL3-8B on MMStar. The drop is significant at $p<0.01$ under
McNemar's test in 23 of 24 cells; the exception, Gemma3-4B on MMMU,
has the smallest prompt-blind drop in the table. Blinding the same model \emph{during
generation}, after a single sighted read of the image and question, costs 2.3 points on
average and less than prompt-blinding in all 24 cells. It is
significant for four of eight models on MMStar, sporadic on MathVista, and vanishes on
MMMU, where the mean change is $-0.3$ points and three models are nominally
\emph{better} when blinded. The cost also does not track how much a benchmark depends on vision: across the 24 cells,
it shows no significant correlation with the prompt-blind drop ($r = +0.26$, $p = 0.23$). The two large models
follow the same pattern on every benchmark. InternVL3-14B keeps 91, 97 and 98\% of
the image's gain at the prompt (MMStar, MathVista, MMMU), and Qwen2.5-VL-32B keeps 80, 90
and 78\%. Pooled over all ten models (30 cells, 24{,}410
items), the share kept is 87\% [84, 91] (App.~C).

\subsection{Generation-Time Reads Are Integrated but Redundant}

\begin{figure}[tb]
\centering
\includegraphics[width=0.80\columnwidth]{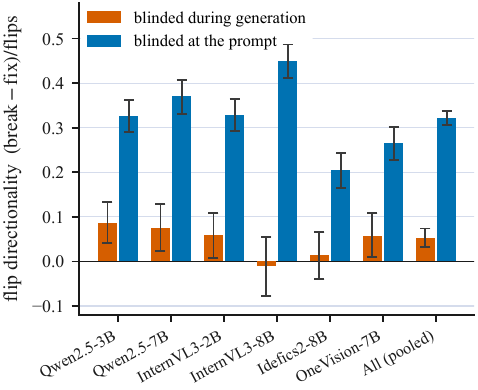}
\caption{Flip directionality by model, pooled over the three question-answering
benchmarks (whiskers: bootstrap 95\% CIs). Generation-phase flips (orange) sit far
below the $+0.15$ an uninformative perturbation would produce, while prompt-phase
flips (blue) are strongly directional in every model.}
\label{fig:directionality}
\end{figure}

Net accuracy hides what generation-blinding does. Resolved per answer
(Table~\ref{tab:flips}), generation-blinding changes $34\%$ of all answers, with
$2{,}081$ breaks against $1{,}773$ fixes, a directionality (Eq.~\ref{eq:directionality})
of $+0.05$ (95\% CI $[+0.03, +0.07]$). Prompt-blinding flips $61\%$ of answers
at $+0.32$ ($[+0.31, +0.34]$). However, the appropriate reference point is not zero because even an uninformative perturbation is expected to have positive directionality: breaking a correct answer always harms, whereas flipping a wrong answer recovers the correct option only one-third of the time. With our observed flip rates, this yields an expected directionality of $+0.15$, lower than the $63{:}37$ break-to-fix split suggests because $d$ also counts lateral flips. Generation-blinding reaches only one-third of this baseline.
Prompt-blinding nearly reaches its own null of $+0.35$, the pattern expected when the
removed channel carries information missing from the rest of the input. The two regimes
do not overlap in any model (Figure~\ref{fig:directionality}): across the six aligned
models, generation-phase directionality stays within $[-0.01, +0.09]$ and
prompt-phase directionality ranges from $+0.20$ to $+0.45$.

The image-swap experiment confirms that generation-time reads carry visual information. Replacing the image keys and
values with another image's during generation costs 4.5 points on MMStar (eight models),
more than removing them (2.1), so generated tokens integrate what they read and wrong
content hurts. However, the other controls show that little of this information is new. Neither
mean-value replacement (2.8 points) nor value-zeroing without renormalization (5.9)
comes close to prompt-blinding (27). In Qwen2.5-VL-32B, where eviction costs most
(11.1 points on this subset), mean-value replacement costs $-0.5$, so the patch-specific
content is not needed there either. Blinding only the half of the image tokens the
question attends to most costs 0.8 points, as much as blinding all of them (six models).
Of the three layer bands, the middle third, where image-to-text transfer peaks, carries
most of the cost ($+2.3$ points, against $-0.8$ early and $+1.2$ late; App.~D).

A strength-matched knockout of random \emph{prompt-text} keys is at least as directional
as image blinding ($+0.09$ against $+0.06$ on the same samples, at least as high in five
of six models; App.~C). Random text could itself carry visual content, since the text
tokens have read the image. We therefore test the answers where image content matters
most: correct answers that prompt-blinding breaks ($n{=}2{,}870$, six models). They
survive generation-blinding in 75\% of cases and the random-text knockout in 72\%. Measured
as extra loss relative to correct answers that do not need the image, the two
interventions do the same damage ($+5.2$ vs.\ $+4.8$
points, difference $+0.4$ [$-2.9$, $+4.0$]). The two knockouts also flip the same fragile
items, often to the same wrong option (App.~C). Generation-time attention is not
degenerate either. It decays from roughly 10\% to 3\% of
attention mass but keeps landing on the patches the prompt used, at a rank correlation of
0.71--0.78 with the prompt-phase map (App.~M). Delaying the onset of blinding to decode
step $T$ leaves a cost that decays monotonically ($+1.8$, $+1.3$, $+0.6$, $+0.3$ points
at $T=0, 16, 48, 128$) and is indistinguishable from zero for $T \geq 16$ (App.~I), so
no later onset shows a measurable cost.

\subsection{Correct Answers Are Anchored, and Only by the Prompt}

Correct answers are more resistant to generation-time blinding than incorrect ones.
A correct answer survives generation-blinding 77\% of the time
while a wrong one flips at twice the rate (23\% vs.\ 46\%, anchoring ratio $2.0$;
Table~\ref{tab:flips}), and $1.6\times$ to $3.1\times$ across models (App.~C). Under prompt-blinding the protection vanishes: 58\% of correct and 64\%
of wrong answers flip, a ratio of $1.1$, and between $1.0\times$ and $1.1\times$ in every
model. Once prompt-time grounding is removed, correct answers become nearly as unstable
as wrong ones. The same signatures hold at higher accuracy in InternVL3-14B and
Qwen2.5-VL-32B (67\% and 65\% on MMStar; App.~F). Under generation-blinding their
break:fix splits are 59:41 and 65:35 and their anchoring ratios $2.4$ and $1.7$; under
prompt-blinding the splits are 87:13 and 84:16 and the ratio is $0.9$. The converse also holds for initially incorrect answers: among those that flip under generation-blinding, 48\% switch to the correct option, significantly above the 33\% expected under the stratified permutation null ($p<0.001$). This above-chance rate holds in every model, exceeding its model-specific permutation null by 10--23 percentage points. Under prompt-blinding, flipped wrong answers land near chance (37\% vs.\
32\%). Cutting the generation-time reads often \emph{returns} the model to a prompt-time
commitment that was right.

\subsection{Question-Token States Mediate the Image}

\begin{figure}[tb]
\centering
\includegraphics[width=0.80\columnwidth]{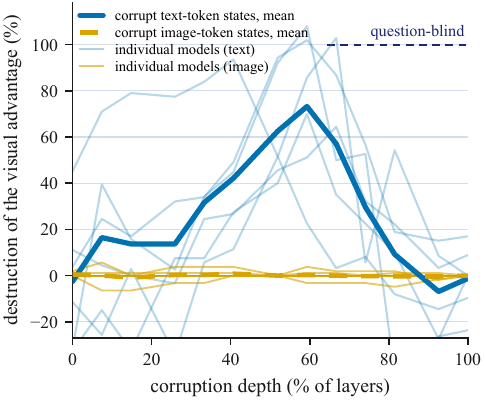}
\caption{Corruption tracing on MMStar. Corrupting question-token states (blue; pale:
per model, bold: mean) destroys the visual advantage with a mid-depth peak. The
image-token curve (gold) is a protocol check: those states are bit-identical in
the two passes, and it stays near zero. Values above 100\% mean corruption below
the question-blind baseline, in which generated tokens still read the image.}
\label{fig:transcription}
\end{figure}

Causal tracing locates the anchor (Figure~\ref{fig:transcription}). We overwrite the
\emph{question-token} hidden states at mid-depth with their image-blind counterparts. At
the peak, at 60\% depth, this destroys on average 73\% of the sighted run's advantage
over the question-blind run, and more than 100\% for several models. The image tokens
are untouched by this corruption, so every layer above $L$ and every generated token can
still attend to unmodified image keys. Generation-time reads do real work when the
question tokens never read the image: in the question-blind run they recover 42--61\% of
the gap to a fully blind run in four of six models (App.~G). They add little once the
question tokens hold the image content. Corrupting all question tokens is far more
destructive than corrupting any sixteen of them, so the content is distributed across
the question rather than concentrated in a few positions (App.~G).

The transplant shows that these states carry image-specific content, not just a signal
whose removal is damaging. We insert question-token states computed with another image at
mid-depth while the true image stays fully visible. Answers follow the donor image in
31\% of cases against 19\% expected by chance, and above chance in all eight models. When the question tokens are also prevented from re-reading the true image after
that layer, following rises to 38\% (chance 21\%), although the generated tokens still
read the true image at every layer. Blinding the generated tokens as well raises it to
49\%. Generation-time access thus repairs only part of a wrong prompt-time encoding: the
image's effect on the answer is mediated by the question-token states (App.~G).

If grounding is fixed before the first reasoning token, reasoning aloud should not
improve perception, and it does not. Chain-of-thought changes accuracy by $-10.0$ to
$+3.0$ points across models and datasets, $-2.9$ on average. A logit-lens readout also
places the lock-in at nearly the same relative depth with and without
reasoning: at 84\% of layers with reasoning and 89\% without, a gap of at most
seven points in each of the six models. (The readout uses the option letters at the
commitment position, without learned translators \citep{belrose2023eliciting}; lock-in is the first layer within 10\% of maximal agreement with the final answer; App.~H.) This shows that CoT does not move the decision depth, not that every rationale is post hoc. Consistent with this, the
generation-blind cost is largest for question categories that demand multi-step
reasoning and smallest for perception and knowledge (App.~H). In MMStar subcategories, recognition and localization lose 0.0 points, while counting loses 2.0. The significant
costs are in cross-instance relations ($+8.6$, $p<0.001$), image style
($+5.8$, $p=0.003$) and common reasoning ($+5.0$, $p=0.008$), against 11--60 points under
prompt-blinding.

\subsection{What the Blinded Text Reveals}

\emph{Confabulated seeing.} After blinded and sighted texts diverge,
generation-blinded models reference the image as often as sighted ones (52\% vs.\
49\%) and acknowledge the missing image in 0.1\% of outputs, against 7.3\% under
prompt-blinding (App.~J). A model that never integrated the image says so far more often; a
model whose access is cut mid-sentence almost never does, consistent with its description
being read from the prompt-time encoding rather than the image. App.~K shows
outputs under all three conditions.

\emph{A training-free confidence signal.} Whether an answer survives generation-blinding
predicts its correctness. Keeping only surviving answers raises accuracy from
52.8\% to 61.4\% at 66\% coverage, with gains in all six models ($+5.6$ to $+10.5$
points).
The probe is deterministic, needs one extra greedy pass, and beats thresholding on
the model's own answer confidence in five of six models ($+8.6$ vs.\ $+4.0$ points at
matched coverage). Self-consistency with one sampled generation, at the same compute, is
stronger ($+9.5$ and $+10.7$ against $+7.8$ and $+6.3$ points in the two models we
sampled; App.~I), so the probe is a proof of concept rather than a competing method.

\subsection{The Redundancy Grades with What the Output Must Specify}

Multiple-choice options could let a model settle the answer at the prompt and make
generation-time access superfluous. We therefore pose each A-OKVQA question
\citep{schwenk2022aokvqa} on its COCO image in four formats: multiple choice or
option-free short answer, each answered directly or after CoT. We also caption the same
images in one sentence and in detail. Option-free answers are scored by VQA accuracy
against the ten human answers, and captions by object recall.
Table~\ref{tab:factorial} shows that options are not the cause. Multiple-choice answers
keep about 100\% of the gain at the prompt in all eight models, and option-free direct
answers keep 83\% in the 7--8B models, 95\% in InternVL3-14B, and 85\% in
Qwen2.5-VL-32B. The share grows with scale within each family (InternVL3
2B$\to$8B$\to$14B: 25$\to$82$\to$95\%). Captions keep less, and from 7B up detailed
descriptions keep least (36\% at 7--8B, 32\% at 14B, 55\% at 32B). At 2--3B, option-free answers
already keep only 45\% and one-sentence captions almost nothing. To test for answering by
option position, we rotate the MMStar options by one slot so every correct
answer moves; the rotated items keep 88\% [79, 98] of the gain against
98\% unrotated on the same items (App.~E). Neither output length nor uncertainty explains
the gradient. In question answering, longer and higher-entropy chains need the
image \emph{less}: the cost falls from 3.1 to 1.7 to 0.7 points over length tertiles
and 5.0 to 0.9 to $-0.5$ over entropy tertiles.

\begin{table}[t]
\centering
\small
\begin{tabular}{@{}l@{\hspace{9pt}}c@{\hspace{9pt}}c@{\hspace{9pt}}c@{\hspace{9pt}}c@{}}
\toprule
\textbf{Output format} & \textbf{2--3B} & \textbf{7--8B} & \textbf{14B} & \textbf{32B} \\
\midrule
Multiple choice, direct & 100 & 100 & 101 & 101 \\
Multiple choice, CoT & 93 & 95 & 94 & 106 \\
Option-free, direct & 45 & 83 & 95 & 85 \\
Option-free, CoT & 32 & 83 & 89 & 68 \\
Caption, one sentence & 4 & 58 & 89 & 64 \\
Description, detailed & 20 & 36 & 32 & 55 \\
\bottomrule
\end{tabular}
\caption{Share of the image's gain kept when only the prompt can see the image (\%), for
the same A-OKVQA questions and COCO images. 2--3B: Qwen2.5-VL-3B, InternVL3-2B; 7--8B:
Qwen2.5-VL-7B, InternVL3-8B, Idefics2-8B, LLaVA-OneVision-7B; 14B: InternVL3-14B; 32B:
Qwen2.5-VL-32B. Groups pool items; values above 100 mean that blinding
helped. Per-model values are discussed in App.~E.}
\label{tab:factorial}
\end{table}

\begin{figure}[tb]
\centering
\includegraphics[width=0.80\columnwidth]{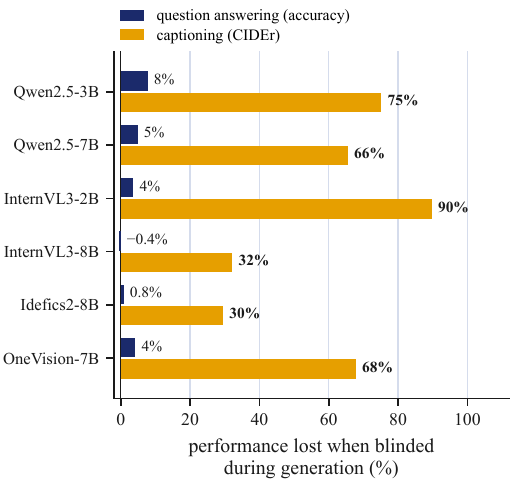}
\caption{Performance lost when the image is severed during generation, per model:
accuracy in question answering (navy) versus CIDEr in captioning (gold). The same
intervention is nearly free in one task and costly in the other. App.~L gives absolute
CIDEr and CHAIR values per model and condition.}
\label{fig:boundary}
\end{figure}

Captioning on MS-COCO and Flickr30k shows the far end of the gradient
(Figure~\ref{fig:boundary}). Across the six aligned models, blinding during generation
costs at most 8\% of accuracy in question answering but between 30\% and 90\% of CIDEr in
captioning. Object hallucination rises in all six models, by factors of $1.3$ to $8.6$
(App.~L). The earlier blinding starts, the worse the caption. For LLaVA-OneVision-7B,
CIDEr falls from 1.51 with sight to 1.43, 1.12, 0.76, and 0.50 when blinding starts
after 8, 4, 2, and 0 caption tokens, while the share of captions with a hallucinated
object rises from 7.8\% to 56.6\%. CIDEr declines monotonically in all six models.

\begin{figure}[tb]
\centering
\includegraphics[width=0.80\columnwidth]{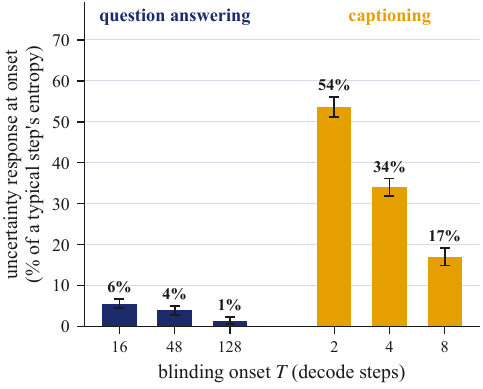}
\caption{Onset-locked uncertainty response: change in next-token entropy when
image access is severed, relative to a typical step's entropy for the same model and
task (whiskers: bootstrap 95\% CIs). The same measurement barely moves in question
answering and rises sharply in captioning.}
\label{fig:entropy}
\end{figure}

The models' uncertainty tracks this difference (Figure~\ref{fig:entropy}). Aligned
to the moment image access is cut, predictive entropy rises by 6\% of a typical step's
entropy in question answering and by 54\% in captioning: an order of magnitude more,
measured identically in the same models. Yet when captioning, models
almost never say the image is missing: the signal is present internally
and does not reach the output.

\section{Discussion}

\paragraph{Two regimes, and what they imply for practice.}
``Generation-time visual attention'' is not one thing. What separates the two regimes
is how much the output must specify beyond what the prompt-time encoding already holds: a
choice among given options, a short answer, or a description in which each phrase is a new
commitment. The two literatures that manipulate this channel are affected in opposite
directions. Token-pruning and cache-compression methods
\citep{chen2024fastv,lin2025vtw,xing2025pyramiddrop} find support in the answering
regime, although we did not evaluate these methods themselves: evicting all image keys
and values after the prompt frees 69\% of the decode-time KV cache at a cost of 2.1
points. The support does not extend to description, where the same removal costs up to
90\% of caption quality. Methods that \emph{amplify} generation-time attention to reduce
hallucination \citep{liu2024pai,huang2024opera,leng2024vcd} face the opposite case. Even
the most-attended half of the image tokens is redundant during generation, so amplifying
those reads adds little evidence in option-based question answering. Our captioning
results, however, support their premise in the regime where they are mostly evaluated.
We expect such methods to help on open-ended description benchmarks and to do little on
multiple-choice or binary probes. All our models place the image before the question, so the question tokens are the first
text that can read the image; that is the transfer we trace. A question-first order would
let image tokens condition on the question during encoding, which we expect to
strengthen prompt-time grounding further. We leave this to future work.

\section{Conclusion}

We asked whether the attention a vision-language model pays to an image while generating
an answer carries information it does not already have. In option-based question
answering it mostly does not. Severing that access changes a third of all answers, yet
many of the wrong answers it changes land on the correct option, and answers that need
the image survive it as often as they survive a matched random-text knockout. The reads
are integrated, since wrong image content hurts more than none. But what they carry is
largely encoded at the prompt already, in question-token states at mid-depth, and
chain-of-thought does not move the depth at which the answer is decided. The redundancy
belongs to the task rather than to visual attention in general: it shrinks as outputs
require more detailed descriptions. In captioning the same intervention is costly and the models' uncertainty
spikes, yet they still almost never say the image is gone. Vision-language models keep
looking at the image while they talk, but for answering they mostly see it while they
read the question. Knowing which of the two a system relies on tells us whether its
visual attention is worth pruning, amplifying, or simply trusting.

\begin{small}
\bibliography{aaai2027}

\begin{thebibliography}{49}
\providecommand{\natexlab}[1]{#1}

\bibitem[{Arcuschin et~al.(2026)Arcuschin, Janiak, Krzyzanowski, Rajamanoharan,
  Nanda, and Conmy}]{arcuschin2026chain}
Arcuschin, I.; Janiak, J.; Krzyzanowski, R.; Rajamanoharan, S.; Nanda, N.; and
  Conmy, A. 2026.
\newblock Chain-of-Thought Reasoning in the Wild Is Not Always Faithful.
\newblock In \emph{International Conference on Machine Learning (ICML)}.

\bibitem[{Bai et~al.(2025)Bai, Chen, Liu, Wang, Ge, Song, Dang, Wang, Wang,
  Tang et~al.}]{bai2025qwen25vl}
Bai, S.; Chen, K.; Liu, X.; Wang, J.; Ge, W.; Song, S.; Dang, K.; Wang, P.;
  Wang, S.; Tang, J.; et~al. 2025.
\newblock Qwen2.5-{VL} Technical Report.
\newblock \emph{arXiv preprint arXiv:2502.13923}.

\bibitem[{Balasubramanian, Basu, and Feizi(2025)}]{balasubramanian2025closer}
Balasubramanian, S.; Basu, S.; and Feizi, S. 2025.
\newblock A Closer Look at Bias and Chain-of-Thought Faithfulness of Large
  (Vision) Language Models.
\newblock In \emph{Findings of the Association for Computational Linguistics:
  EMNLP 2025}, 13406--13439.

\bibitem[{Basu et~al.(2024)Basu, Grayson, Morrison, Nushi, Feizi, and
  Massiceti}]{basu2024understanding}
Basu, S.; Grayson, M.; Morrison, C.; Nushi, B.; Feizi, S.; and Massiceti, D.
  2024.
\newblock Understanding Information Storage and Transfer in Multi-Modal Large
  Language Models.
\newblock In \emph{Advances in Neural Information Processing Systems
  (NeurIPS)}, volume~37, 7400--7426.

\bibitem[{Belrose et~al.(2023)Belrose, Ostrovsky, McKinney, Furman, Smith,
  Halawi, Biderman, and Steinhardt}]{belrose2023eliciting}
Belrose, N.; Ostrovsky, I.; McKinney, L.; Furman, Z.; Smith, L.; Halawi, D.;
  Biderman, S.; and Steinhardt, J. 2023.
\newblock Eliciting Latent Predictions from Transformers with the Tuned Lens.
\newblock \emph{arXiv preprint arXiv:2303.08112}.

\bibitem[{Chen et~al.(2024{\natexlab{a}})Chen, Li, Dong, Zhang, Zang, Chen,
  Duan, Wang, Qiao, Lin et~al.}]{chen2024mmstar}
Chen, L.; Li, J.; Dong, X.; Zhang, P.; Zang, Y.; Chen, Z.; Duan, H.; Wang, J.;
  Qiao, Y.; Lin, D.; et~al. 2024{\natexlab{a}}.
\newblock Are We on the Right Way for Evaluating Large Vision-Language Models?
\newblock In \emph{Advances in Neural Information Processing Systems
  (NeurIPS)}.

\bibitem[{Chen et~al.(2024{\natexlab{b}})Chen, Zhao, Liu, Bai, Lin, Zhou, and
  Chang}]{chen2024fastv}
Chen, L.; Zhao, H.; Liu, T.; Bai, S.; Lin, J.; Zhou, C.; and Chang, B.
  2024{\natexlab{b}}.
\newblock An Image Is Worth 1/2 Tokens after Layer 2: Plug-and-Play Inference
  Acceleration for Large Vision-Language Models.
\newblock In \emph{European Conference on Computer Vision (ECCV)}, 19--35.

\bibitem[{Darcet et~al.(2024)Darcet, Oquab, Mairal, and
  Bojanowski}]{darcet2024vision}
Darcet, T.; Oquab, M.; Mairal, J.; and Bojanowski, P. 2024.
\newblock Vision Transformers Need Registers.
\newblock In \emph{International Conference on Learning Representations
  (ICLR)}.

\bibitem[{Dettmers et~al.(2023)Dettmers, Pagnoni, Holtzman, and
  Zettlemoyer}]{dettmers2023qlora}
Dettmers, T.; Pagnoni, A.; Holtzman, A.; and Zettlemoyer, L. 2023.
\newblock {QLoRA}: Efficient Finetuning of Quantized {LLMs}.
\newblock In \emph{Advances in Neural Information Processing Systems
  (NeurIPS)}.

\bibitem[{{Gemma Team}(2025)}]{gemmateam2025gemma3}
{Gemma Team}. 2025.
\newblock Gemma 3 Technical Report.
\newblock \emph{arXiv preprint arXiv:2503.19786}.

\bibitem[{Geva et~al.(2023)Geva, Bastings, Filippova, and
  Globerson}]{geva2023dissecting}
Geva, M.; Bastings, J.; Filippova, K.; and Globerson, A. 2023.
\newblock Dissecting Recall of Factual Associations in Auto-Regressive Language
  Models.
\newblock In \emph{Proceedings of the 2023 Conference on Empirical Methods in
  Natural Language Processing (EMNLP)}.

\bibitem[{Huang et~al.(2024)Huang, Dong, Zhang, Wang, He, Wang, Lin, Zhang, and
  Yu}]{huang2024opera}
Huang, Q.; Dong, X.; Zhang, P.; Wang, B.; He, C.; Wang, J.; Lin, D.; Zhang, W.;
  and Yu, N. 2024.
\newblock {OPERA}: Alleviating Hallucination in Multi-Modal Large Language
  Models via Over-Trust Penalty and Retrospection-Allocation.
\newblock In \emph{Proceedings of the IEEE/CVF Conference on Computer Vision
  and Pattern Recognition (CVPR)}, 13418--13427.

\bibitem[{Jiang et~al.(2025)Jiang, Chen, Zhu, Luo, Shen, and
  Yang}]{jiang2025devils}
Jiang, Z.; Chen, J.; Zhu, B.; Luo, T.; Shen, Y.; and Yang, X. 2025.
\newblock Devils in Middle Layers of Large Vision-Language Models:
  Interpreting, Detecting and Mitigating Object Hallucinations via Attention
  Lens.
\newblock In \emph{Proceedings of the IEEE/CVF Conference on Computer Vision
  and Pattern Recognition (CVPR)}, 25004--25014.

\bibitem[{Jin et~al.(2026)Jin, Zhu, Yuan, Hao, Cao, Chen, Liu, and
  Zhao}]{jin2026look}
Jin, Z.; Zhu, K.; Yuan, H.; Hao, Y.; Cao, P.; Chen, Y.; Liu, K.; and Zhao, J.
  2026.
\newblock Look Light, Think Heavy: What Multimodal Chain-of-Thought Reasoning
  Can and Cannot Do.
\newblock In \emph{Proceedings of the 64th Annual Meeting of the Association
  for Computational Linguistics (ACL)}, 8567--8608.

\bibitem[{Kaduri, Bagon, and Dekel(2025)}]{kaduri2024whatsimage}
Kaduri, O.; Bagon, S.; and Dekel, T. 2025.
\newblock What's in the Image? A Deep-Dive into the Vision of Vision Language
  Models.
\newblock In \emph{Proceedings of the IEEE/CVF Conference on Computer Vision
  and Pattern Recognition (CVPR)}, 14549--14558.

\bibitem[{Kang et~al.(2025)Kang, Kim, Kim, and Hwang}]{kang2025see}
Kang, S.; Kim, J.; Kim, J.; and Hwang, S.~J. 2025.
\newblock See What You Are Told: Visual Attention Sink in Large Multimodal
  Models.
\newblock In \emph{International Conference on Learning Representations
  (ICLR)}.

\bibitem[{Karpathy and Li(2015)}]{karpathy2015deep}
Karpathy, A.; and Li, F.-F. 2015.
\newblock Deep Visual-Semantic Alignments for Generating Image Descriptions.
\newblock In \emph{Proceedings of the IEEE Conference on Computer Vision and
  Pattern Recognition (CVPR)}.

\bibitem[{Kim et~al.(2025)Kim, Kang, Park, Kim, and
  Hwang}]{kim2025interpreting}
Kim, J.; Kang, S.; Park, J.; Kim, J.; and Hwang, S.~J. 2025.
\newblock Interpreting Attention Heads for Image-to-Text Information Flow in
  Large Vision-Language Models.
\newblock \emph{arXiv preprint arXiv:2509.17588}.

\bibitem[{Lanham et~al.(2023)}]{lanham2023measuring}
Lanham, T.; et~al. 2023.
\newblock Measuring Faithfulness in Chain-of-Thought Reasoning.
\newblock \emph{arXiv preprint arXiv:2307.13702}.

\bibitem[{Lauren{\c{c}}on et~al.(2024)Lauren{\c{c}}on, Tronchon, Cord, and
  Sanh}]{laurencon2024idefics2}
Lauren{\c{c}}on, H.; Tronchon, L.; Cord, M.; and Sanh, V. 2024.
\newblock What Matters When Building Vision-Language Models?
\newblock In \emph{Advances in Neural Information Processing Systems
  (NeurIPS)}.

\bibitem[{Leng et~al.(2024)Leng, Zhang, Chen, Li, Lu, Miao, and
  Bing}]{leng2024vcd}
Leng, S.; Zhang, H.; Chen, G.; Li, X.; Lu, S.; Miao, C.; and Bing, L. 2024.
\newblock Mitigating Object Hallucinations in Large Vision-Language Models
  through Visual Contrastive Decoding.
\newblock In \emph{Proceedings of the IEEE/CVF Conference on Computer Vision
  and Pattern Recognition (CVPR)}.

\bibitem[{Li et~al.(2025)Li, Zhang, Guo, Zhang, Li, Zhang, Zhang, Zhang, Li,
  Liu, and Li}]{li2024llavaonevision}
Li, B.; Zhang, Y.; Guo, D.; Zhang, R.; Li, F.; Zhang, H.; Zhang, K.; Zhang, P.;
  Li, Y.; Liu, Z.; and Li, C. 2025.
\newblock {LLaVA-OneVision}: Easy Visual Task Transfer.
\newblock \emph{Transactions on Machine Learning Research (TMLR)}.

\bibitem[{Li et~al.(2026)Li, Ye, Feng, Zhong, Ma, and Feng}]{li2026causal}
Li, Q.; Ye, Z.; Feng, X.; Zhong, W.; Ma, W.; and Feng, X. 2026.
\newblock Causal Tracing of Object Representations in Large Vision Language
  Models: Mechanistic Interpretability and Hallucination Mitigation.
\newblock In \emph{Proceedings of the AAAI Conference on Artificial
  Intelligence}.

\bibitem[{Lin et~al.(2014)Lin, Maire, Belongie, Bourdev, Girshick, Hays,
  Perona, Ramanan, Zitnick, and Doll{\'a}r}]{lin2014coco}
Lin, T.-Y.; Maire, M.; Belongie, S.; Bourdev, L.; Girshick, R.; Hays, J.;
  Perona, P.; Ramanan, D.; Zitnick, C.~L.; and Doll{\'a}r, P. 2014.
\newblock Microsoft {COCO}: Common Objects in Context.
\newblock In \emph{European Conference on Computer Vision (ECCV)}.

\bibitem[{Lin et~al.(2025)Lin, Lin, Lin, and Ji}]{lin2025vtw}
Lin, Z.; Lin, M.; Lin, L.; and Ji, R. 2025.
\newblock Boosting Multimodal Large Language Models with Visual Tokens
  Withdrawal for Rapid Inference.
\newblock In \emph{Proceedings of the AAAI Conference on Artificial
  Intelligence}, volume~39, 5334--5342.

\bibitem[{Liu, Zheng, and Chen(2024)}]{liu2024pai}
Liu, S.; Zheng, K.; and Chen, W. 2024.
\newblock Paying More Attention to Image: A Training-Free Method for
  Alleviating Hallucination in {LVLMs}.
\newblock In \emph{European Conference on Computer Vision (ECCV)}, 125--140.

\bibitem[{Lu et~al.(2024)Lu, Bansal, Xia, Liu, Li, Hajishirzi, Cheng, Chang,
  Galley, and Gao}]{lu2024mathvista}
Lu, P.; Bansal, H.; Xia, T.; Liu, J.; Li, C.; Hajishirzi, H.; Cheng, H.; Chang,
  K.-W.; Galley, M.; and Gao, J. 2024.
\newblock {MathVista}: Evaluating Mathematical Reasoning of Foundation Models
  in Visual Contexts.
\newblock In \emph{International Conference on Learning Representations
  (ICLR)}.

\bibitem[{Luo et~al.(2026)Luo, Fan, Wang, He, Rahman, Abolmaesumi, and
  Sigal}]{luo2025sink}
Luo, J.; Fan, W.-C.; Wang, L.; He, X.; Rahman, T.; Abolmaesumi, P.; and Sigal,
  L. 2026.
\newblock To Sink or Not to Sink: Visual Information Pathways in Large
  Vision-Language Models.
\newblock In \emph{International Conference on Learning Representations
  (ICLR)}.

\bibitem[{Lv et~al.(2026)Lv, Feng, Xia, Wang, Jing, Chen, and
  Chen}]{lv2026spdfaith}
Lv, W.; Feng, Y.; Xia, X.; Wang, J.; Jing, Y.; Chen, W.; and Chen, B. 2026.
\newblock {SPD-Faith Bench}: Diagnosing and Improving Faithfulness in
  Chain-of-Thought for Multimodal Large Language Models.
\newblock In \emph{Findings of the Association for Computational Linguistics:
  ACL 2026}, 19875--19927.

\bibitem[{Meng et~al.(2022)Meng, Bau, Andonian, and
  Belinkov}]{meng2022locating}
Meng, K.; Bau, D.; Andonian, A.; and Belinkov, Y. 2022.
\newblock Locating and Editing Factual Associations in {GPT}.
\newblock In \emph{Advances in Neural Information Processing Systems
  (NeurIPS)}.

\bibitem[{Neo et~al.(2025)Neo, Ong, Torr, Geva, Krueger, and
  Barez}]{neo2025towards}
Neo, C.; Ong, L.; Torr, P.; Geva, M.; Krueger, D.; and Barez, F. 2025.
\newblock Towards Interpreting Visual Information Processing in Vision-Language
  Models.
\newblock In \emph{International Conference on Learning Representations
  (ICLR)}.

\bibitem[{Padhi et~al.(2025)Padhi, Kaur, Cobb, Acharya, Roy, Samplawski,
  Matejek, Berenbeim, Bastian, and Jha}]{padhi2025calibrating}
Padhi, T.; Kaur, R.; Cobb, A.~D.; Acharya, M.; Roy, A.; Samplawski, C.;
  Matejek, B.; Berenbeim, A.~M.; Bastian, N.~D.; and Jha, S. 2025.
\newblock Calibrating Uncertainty Quantification of Multi-Modal {LLM}s using
  Grounding.
\newblock \emph{arXiv preprint arXiv:2505.03788}.

\bibitem[{Rohrbach et~al.(2018)Rohrbach, Hendricks, Burns, Darrell, and
  Saenko}]{rohrbach2018object}
Rohrbach, A.; Hendricks, L.~A.; Burns, K.; Darrell, T.; and Saenko, K. 2018.
\newblock Object Hallucination in Image Captioning.
\newblock In \emph{Proceedings of the 2018 Conference on Empirical Methods in
  Natural Language Processing (EMNLP)}.

\bibitem[{Scalena et~al.(2026)Scalena, Candussio, Bortolussi, Fersini, Nissim,
  and Sarti}]{scalena2026beyond}
Scalena, D.; Candussio, S.; Bortolussi, L.; Fersini, E.; Nissim, M.; and Sarti,
  G. 2026.
\newblock Beyond the Commitment Boundary: Probing Epiphenomenal
  Chain-of-Thought in Large Reasoning Models.
\newblock \emph{arXiv preprint arXiv:2606.13603}.

\bibitem[{Schwenk et~al.(2022)Schwenk, Khandelwal, Clark, Marino, and
  Mottaghi}]{schwenk2022aokvqa}
Schwenk, D.; Khandelwal, A.; Clark, C.; Marino, K.; and Mottaghi, R. 2022.
\newblock {A-OKVQA}: A Benchmark for Visual Question Answering Using World
  Knowledge.
\newblock In \emph{European Conference on Computer Vision (ECCV)}, 146--162.

\bibitem[{Serra et~al.(2025)Serra, Ortu, Panizon, Valeriani, Basile, Ansuini,
  Doimo, and Cazzaniga}]{serra2025narrow}
Serra, A.~P.; Ortu, F.; Panizon, E.; Valeriani, L.; Basile, L.; Ansuini, A.;
  Doimo, D.; and Cazzaniga, A. 2025.
\newblock The Narrow Gate: Localized Image-Text Communication in Native
  Multimodal Models.
\newblock In \emph{Advances in Neural Information Processing Systems
  (NeurIPS)}.

\bibitem[{Song et~al.(2026)Song, Li, Zhao, Li, Wan, Wang, Yan, Ma, and
  Yu}]{song2026where}
Song, S.; Li, S.; Zhao, S.; Li, X.; Wan, Q.; Wang, C.; Yan, T.; Ma, J.; and Yu,
  J. 2026.
\newblock Where Does Vision Meet Language? Understanding and Refining Visual
  Fusion in {MLLM}s via Contrastive Attention.
\newblock In \emph{Proceedings of the IEEE/CVF Conference on Computer Vision
  and Pattern Recognition (CVPR)}.

\bibitem[{Sprague et~al.(2025)Sprague, Yin, Rodriguez, Jiang, Wadhwa, Singhal,
  Zhao, Ye, Mahowald, and Durrett}]{sprague2025cot}
Sprague, Z.; Yin, F.; Rodriguez, J.~D.; Jiang, D.; Wadhwa, M.; Singhal, P.;
  Zhao, X.; Ye, X.; Mahowald, K.; and Durrett, G. 2025.
\newblock To CoT or Not to CoT? Chain-of-Thought Helps Mainly on Math and
  Symbolic Reasoning.
\newblock In \emph{International Conference on Learning Representations
  (ICLR)}.

\bibitem[{Turpin et~al.(2023)Turpin, Michael, Perez, and
  Bowman}]{turpin2023language}
Turpin, M.; Michael, J.; Perez, E.; and Bowman, S.~R. 2023.
\newblock Language Models Don't Always Say What They Think: Unfaithful
  Explanations in Chain-of-Thought Prompting.
\newblock In \emph{Advances in Neural Information Processing Systems
  (NeurIPS)}.

\bibitem[{Wan et~al.(2024)Wan, Wu, Liu, Huang, Zhu, Jin, Wang, and
  Yuan}]{wan2024lookm}
Wan, Z.; Wu, Z.; Liu, C.; Huang, J.; Zhu, Z.; Jin, P.; Wang, L.; and Yuan, L.
  2024.
\newblock {LOOK-M}: Look-Once Optimization in {KV} Cache for Efficient
  Multimodal Long-Context Inference.
\newblock In \emph{Findings of the Association for Computational Linguistics:
  EMNLP 2024}, 4065--4078.

\bibitem[{Wang et~al.(2023)Wang, Wei, Schuurmans, Le, Chi, Narang, Chowdhery,
  and Zhou}]{wang2023selfconsistency}
Wang, X.; Wei, J.; Schuurmans, D.; Le, Q.; Chi, E.; Narang, S.; Chowdhery, A.;
  and Zhou, D. 2023.
\newblock Self-Consistency Improves Chain of Thought Reasoning in Language
  Models.
\newblock In \emph{International Conference on Learning Representations
  (ICLR)}.

\bibitem[{Xiao et~al.(2024)Xiao, Tian, Chen, Han, and
  Lewis}]{xiao2024streamingllm}
Xiao, G.; Tian, Y.; Chen, B.; Han, S.; and Lewis, M. 2024.
\newblock Efficient Streaming Language Models with Attention Sinks.
\newblock In \emph{International Conference on Learning Representations
  (ICLR)}.

\bibitem[{Xing et~al.(2025)Xing, Huang, Dong, Lu, Zhang, Zang, Cao, He, Wang,
  Wu, and Lin}]{xing2025pyramiddrop}
Xing, L.; Huang, Q.; Dong, X.; Lu, J.; Zhang, P.; Zang, Y.; Cao, Y.; He, C.;
  Wang, J.; Wu, F.; and Lin, D. 2025.
\newblock Conical Visual Concentration for Efficient Large Vision-Language
  Models.
\newblock In \emph{Proceedings of the IEEE/CVF Conference on Computer Vision
  and Pattern Recognition (CVPR)}, 14593--14603.

\bibitem[{Yang et~al.(2025)Yang, Sui, Xiao, Huang, Gong, Li, Yan, Bai,
  Sadayappan, Hu, and Yuan}]{yang2025topv}
Yang, C.; Sui, Y.; Xiao, J.; Huang, L.; Gong, Y.; Li, C.; Yan, J.; Bai, Y.;
  Sadayappan, P.; Hu, X.; and Yuan, B. 2025.
\newblock {TopV}: Compatible Token Pruning with Inference Time Optimization for
  Fast and Low-Memory Multimodal Vision Language Model.
\newblock In \emph{Proceedings of the IEEE/CVF Conference on Computer Vision
  and Pattern Recognition (CVPR)}, 19803--19813.

\bibitem[{Yin, Si, and Wang(2025)}]{yin2025lifting}
Yin, H.; Si, G.; and Wang, Z. 2025.
\newblock Lifting the Veil on Visual Information Flow in {MLLMs}: Unlocking
  Pathways to Faster Inference.
\newblock In \emph{Proceedings of the IEEE/CVF Conference on Computer Vision
  and Pattern Recognition (CVPR)}, 9382--9391.

\bibitem[{Young et~al.(2014)Young, Lai, Hodosh, and
  Hockenmaier}]{young2014flickr30k}
Young, P.; Lai, A.; Hodosh, M.; and Hockenmaier, J. 2014.
\newblock From Image Descriptions to Visual Denotations: New Similarity Metrics
  for Semantic Inference over Event Descriptions.
\newblock \emph{Transactions of the Association for Computational Linguistics},
  2: 67--78.

\bibitem[{Yue et~al.(2024)Yue, Ni, Zhang, Zheng, Liu, Zhang, Stevens, Jiang,
  Ren, Sun et~al.}]{yue2024mmmu}
Yue, X.; Ni, Y.; Zhang, K.; Zheng, T.; Liu, R.; Zhang, G.; Stevens, S.; Jiang,
  D.; Ren, W.; Sun, Y.; et~al. 2024.
\newblock {MMMU}: A Massive Multi-Discipline Multimodal Understanding and
  Reasoning Benchmark for Expert {AGI}.
\newblock In \emph{Proceedings of the IEEE/CVF Conference on Computer Vision
  and Pattern Recognition (CVPR)}, 9556--9567.

\bibitem[{Zhang et~al.(2025)Zhang, Yadav, Han, and
  Shutova}]{zhang2025crossmodal}
Zhang, Z.; Yadav, S.; Han, F.; and Shutova, E. 2025.
\newblock Cross-Modal Information Flow in Multimodal Large Language Models.
\newblock In \emph{Proceedings of the IEEE/CVF Conference on Computer Vision
  and Pattern Recognition (CVPR)}, 19781--19791.

\bibitem[{Zhu et~al.(2025)Zhu, Wang, Chen, Liu, Ye, Gu, Tian, Duan, Su, Shao
  et~al.}]{zhu2025internvl3}
Zhu, J.; Wang, W.; Chen, Z.; Liu, Z.; Ye, S.; Gu, L.; Tian, H.; Duan, Y.; Su,
  W.; Shao, J.; et~al. 2025.
\newblock {InternVL3}: Exploring Advanced Training and Test-Time Recipes for
  Open-Source Multimodal Models.
\newblock \emph{arXiv preprint arXiv:2504.10479}.

\end{thebibliography}
\end{small}

\clearpage
\twocolumn[{\centering\vskip 0.25in{\LARGE\bf Technical Appendix\par}\vskip 0.3in}]
\setcounter{figure}{0}
\setcounter{table}{0}
\setcounter{secnumdepth}{1}
\renewcommand{\thefigure}{S\arabic{figure}}
\renewcommand{\thetable}{S\arabic{table}}
\renewcommand{\topfraction}{0.92}
\renewcommand{\bottomfraction}{0.8}
\renewcommand{\textfraction}{0.06}
\renewcommand{\floatpagefraction}{0.85}
\renewcommand{\dbltopfraction}{0.92}
\renewcommand{\dblfloatpagefraction}{0.85}
\setcounter{topnumber}{4}
\setcounter{bottomnumber}{3}
\setcounter{totalnumber}{6}
\setcounter{dbltopnumber}{3}
\makeatletter
\setlength{\@fptop}{0pt}\setlength{\@fpsep}{10pt plus 2pt}\setlength{\@fpbot}{0pt plus 1fil}
\setlength{\@dblfptop}{0pt}\setlength{\@dblfpsep}{10pt plus 2pt}\setlength{\@dblfpbot}{0pt plus 1fil}
\makeatother
\raggedbottom

\noindent This appendix accompanies the main paper. Its figures and tables are numbered
S1, S2, \dots; Figures~1--5 and Tables~1--3 refer to the main paper. Sections A and B
cover implementation and limitations. Sections C--I give the per-model results and the
additional controls behind each claim of the Results section, in the order in which the
main paper uses them. Sections J--M cover the blinded text, qualitative examples,
captioning, and uncertainty and attention.

\paragraph{Terms used throughout.}
The \emph{base} run is the unmodified model with the image. Under
\emph{generation-blinding}, the image and question are encoded normally, but queries at
generated positions cannot attend to the image tokens; for generated queries this is the
same as evicting the image keys and values from the decode-time cache. Under
\emph{prompt-blinding}, every text token's attention to the image is removed, so the image
is never integrated. A \emph{flip} is a change of answer relative to the base run. A
\emph{break} turns a correct answer wrong, a \emph{fix} turns a wrong answer correct, and a
\emph{lateral} flip moves from one wrong answer to another; breaks and fixes are the
\emph{decisive} flips. \emph{Directionality} is
$(n_{\text{break}}-n_{\text{fix}})/n_{\text{flip}}$: it is $+1$ when every flip breaks a
correct answer and $0$ when breaks and fixes balance. The \emph{anchoring ratio} is
$\Pr(\text{flip}\mid\text{wrong})/\Pr(\text{flip}\mid\text{correct})$, and the
\emph{landing rate} is the share of flipped wrong answers that land on the correct option.
The \emph{share of the gain kept} is $1-(\mathrm{Acc}_{\text{base}}-
\mathrm{Acc}_{\text{gen}})/(\mathrm{Acc}_{\text{base}}-\mathrm{Acc}_{\text{prompt}})$, the
part of the image's accuracy gain that remains when only the prompt can see the image. The
\emph{six aligned models} are the Qwen- and Mistral-family models: Qwen2.5-VL-3B and -7B,
InternVL3-2B and -8B, LLaVA-OneVision-7B, and Idefics2-8B.

\appendix

\section{Implementation and Reproducibility}
\label{sec:implementation}

\paragraph{Implementation.}
All experiments use Hugging Face \texttt{transformers} 4.57.1 with a custom eager attention
function registered under the name \texttt{eager\_ko} through the library's attention
interface. It applies the mask of Eq.~1 of the main paper to pre-softmax logits at every
layer and head and stays active throughout \texttt{generate}. Decoding is greedy in every
condition, so each intervention is deterministic and its comparison to the base run is
exact. Before reusing the stored base answers across experiments, we verified on a
held-out subset that re-generating them reproduces them. Every condition stores the full
generated text and the extracted answer per sample, so the flip-level and text-corpus
analyses can be run after the fact.

\paragraph{Precision and image preprocessing.}
All models run in bfloat16. Before preprocessing, every image is resized so that its
longest side is at most 768 pixels (384 for LLaVA-OneVision-7B, to keep its
any-resolution tiling within memory). Qwen2.5-VL uses
$\texttt{min\_pixels}=256\cdot28^2$ and $\texttt{max\_pixels}=1280\cdot28^2$, and InternVL3
caps dynamic tiling at six tiles; the other models use their processor defaults on the
resized image. InternVL3-14B and Qwen2.5-VL-32B load the language model in 4-bit NF4 with
bfloat16 compute \citep{dettmers2023qlora}, while the vision tower, projector and output
head stay in bfloat16. This lets each of them fit on one 32\,GB GPU with eager attention.

\paragraph{Model-specific inputs.}
Two passes rebuild the input sequence: the forced four-token \texttt{\textbackslash nAnswer:}
continuation, used when a model's text contains no parseable answer
(App.~\ref{sec:prompts}), and the donor pass of the corruption tracing. Both receive every
processor output besides the token ids, including Idefics2's \texttt{pixel\_attention\_mask},
which masks the padding of its image crops, and Gemma3's \texttt{token\_type\_ids}, which make
the image block attend bidirectionally. Omitting either changes the visual features.

\paragraph{Sample sizes.}
The core comparison uses the complete benchmark splits (1{,}500 MMStar, 540 MathVista,
801 MMMU) for all eight models under three conditions. InternVL3-14B and Qwen2.5-VL-32B use
the first 600 MMStar items and the full MathVista and MMMU splits. The other experiments use the following sample sizes.
The random-text control uses 1{,}500 MMStar samples per model. Delayed blinding uses 600
MMStar samples per model at three onsets. Corruption tracing uses 500 samples per model and
dataset, and the depth profile of Figure~3 uses 300 samples at thirteen depths. The
logit-lens readouts use 400 samples per model and dataset.
Captioning uses the full Karpathy test splits (5{,}000 MS-COCO, 1{,}000 Flickr30k) for six
models under three conditions. The uncertainty experiments use 600 MMStar samples and 500
MS-COCO images per model, each under five conditions. The additional controls of App.~\ref{sec:path} use 600 MMStar
items per 2B--8B model (fewer where noted in each table), 300 for InternVL3-14B and 200
for Qwen2.5-VL-32B. The transplant and option-rotation runs use the first 200--300 MMStar
items per model, and the format test uses 300--600 A-OKVQA validation questions per
model.

\paragraph{Computing infrastructure and software.}
All experiments were run on a single workstation with two NVIDIA GeForce RTX 5090 GPUs
(32\,GB VRAM each, driver 580.82.07, CUDA 13.0), an AMD Ryzen Threadripper PRO 7955WX
(16 cores, 32 threads), and 503\,GiB of system memory, under Ubuntu 22.04.5 LTS with Linux
kernel 6.8.0. The two GPUs ran independent jobs concurrently; no experiment uses model or
data parallelism, and every individual run fits within one 32\,GB GPU. The software stack
is Python 3.10.20 with PyTorch 2.12.0 (CUDA 13.0 build), Hugging Face
\texttt{transformers} 4.57.1, \texttt{bitsandbytes} for the 4-bit models,
\texttt{datasets} 3.6.0, NumPy 1.26.4, SciPy 1.15.3, Pillow 12.2.0, and Matplotlib 3.10.9.
All model weights are the public Hugging Face checkpoints named in the Method section.
All experiments together took approximately 550 GPU-hours.

\paragraph{Hyperparameters.}
Table~\ref{tab:hparams} lists every value used. Decoding is greedy in all conditions
except the self-consistency baseline of App.~\ref{sec:survival}, which samples by design.
Apart from that baseline, no sampling hyperparameters exist, and each intervention is
deterministic given the checkpoint. The only tuned quantity is the random-text control
fraction $\kappa$. We swept $\kappa \in \{0.10, 0.25, 0.50, 0.75\}$ on a held-out set of
100 MMStar samples and selected $\kappa = 0.25$, the value whose flip rate came closest to
the generation-blind flip rate on the same samples. We then applied it unchanged to all six
models. The blinding onsets, entropy windows, corruption depths and resampling counts
were fixed in advance. On the full set, the random-text knockout flips somewhat more often
than the image knockout (37\% against 33\% pooled), because $\kappa$ was calibrated once
rather than re-tuned per model. Expressing each knockout's directionality as a fraction of
its own uninformative baseline removes the difference: on the paired samples, the image
knockout reaches $0.41$ of its baseline and the random-text knockout $0.43$ of its own.

\begin{table}[!htb]
\centering\footnotesize
\setlength{\tabcolsep}{2pt}
\begin{tabular}{@{}p{0.43\columnwidth}@{\hspace{4pt}}p{0.52\columnwidth}@{}}
\toprule
\textbf{Parameter} & \textbf{Value} \\
\midrule
\multicolumn{2}{@{}l}{\emph{Decoding}}\\
Sampling & disabled (greedy) \\
No-repeat $n$-gram size & 3 \\
Max new tokens (QA / caption) & 768 / 60 \\
Max new tokens (forced commit) & 4 \\
Precision & bfloat16 \\
\midrule
\multicolumn{2}{@{}l}{\emph{Interventions}}\\
Random-text fraction $\kappa$ & 0.25 (swept 0.10--0.75) \\
Excluded key position & 1 (attention sink) \\
Delayed-blinding onsets $T$ & 0, 16, 48, 128 \\
Corruption depths & 25/50/75\% (table); 13 evenly spaced (profile) \\
Corruption sites & all text; first, last, random 16; image (control) \\
Transplant depth & 50\% of layers (table), also 75\% \\
Swap donor & next MMStar image, resized \\
Self-consistency samples & temperature 0.7, 1 or 3 \\
\midrule
\multicolumn{2}{@{}l}{\emph{Uncertainty}}\\
Entropy window $W$ (QA / caption) & 8 / 2 \\
Onsets $T$ (QA) & 16, 48, 128 \\
Onsets $T$ (captioning) & 2, 4, 8 \\
Entropy convention & $0\log 0 = 0$, full vocabulary \\
\midrule
\multicolumn{2}{@{}l}{\emph{Readout and statistics}}\\
Logit lens & untuned (final norm, unembedding) \\
Lock-in threshold & $\alpha(\ell) \geq 0.9\max_{\ell'}\alpha(\ell')$ \\
Bootstrap resamples & 2{,}000 \\
Permutation shuffles & 2{,}000 \\
\midrule
\multicolumn{2}{@{}l}{\emph{Preprocessing}}\\
Longest image side & 768\,px (LLaVA-OneVision: 384\,px) \\
Qwen2.5-VL pixels & $256\cdot28^2$ to $1280\cdot28^2$ \\
InternVL3 tiles & at most 6 \\
14B / 32B language model & 4-bit NF4, bfloat16 compute \\
\bottomrule
\end{tabular}
\caption{Complete list of hyperparameters.}
\label{tab:hparams}
\end{table}

\paragraph{Randomness and seeding.}
Greedy decoding makes generation deterministic, so the only stochastic components are the
random-text control, the sampled generations of the self-consistency baseline, and the
resampling procedures. The random-text subset for each sample is drawn from a seed derived
from that sample's dataset index (\texttt{md5(index)}), so the same subset is regenerated
on any machine without storing it. Dataset iteration uses a fixed seed of 0, and bootstrap
and permutation procedures use fixed seeds and the counts in Table~\ref{tab:hparams}. The
one unseeded draw is the random 16-token corruption site of Table~\ref{tab:sites}, which
therefore varies between runs.

\subsection{Prompts and Answer Extraction}
\label{sec:prompts}

Every condition uses the same prompt; the interventions act only on attention, never on
the text. The prompts below are reproduced verbatim.

\begin{promptbox}{pbnavy}
\ptitle{pbnavy}{question answering}\par\smallskip
{\small The benchmark question and its options, verbatim, followed by:
``First describe the parts of the image that are relevant to the question, then reason step
by step about each option, and only at the very end state your final answer in the form
`Answer: X' where X is the option letter.''}
\end{promptbox}

\begin{promptbox}{pbgreen}
\ptitle{pbgreen}{without chain of thought}\par\smallskip
{\small The identical prompt, but with \texttt{\textbackslash nAnswer:} appended directly,
forcing the model to commit before it can produce a single reasoning token. This is the
second arm of the lock-in depth comparison.}
\end{promptbox}

\begin{promptbox}{pbgold}
\ptitle{pbgold}{captioning}\par\smallskip
{\small ``Provide a one-sentence caption for this image.'' No reasoning instruction is
appended, so the output matches the style of the reference captions.}
\end{promptbox}

Answers are extracted by a single case-insensitive regular expression, applied to the
\emph{last} match in the generated text:

\begin{promptbox}{pbred}
\ptitle{pbred}{answer extraction}\par\smallskip
{\footnotesize\ttfamily (?:final\textbackslash{}s+answer|answer)\textbackslash{}s*(?:is)?\textbackslash{}s*\\
{[}:\textbackslash{}-]?\textbackslash{}s*\textbackslash{}(?\textbackslash{}s*([A-H])\textbackslash{}b}
\end{promptbox}

If no match is found we force a four-token \texttt{\textbackslash nAnswer:} continuation and
read the letter the model commits to, which yields a parseable letter for essentially every
sample; the remainder are excluded. No model-based judging is used anywhere in the paper.

\paragraph{Code and data availability.}
All source code required to reproduce the paper is public under the MIT licence at
\url{https://github.com/Mahyar-GH79/looking-without-seeing}. It contains the intervention
implementation, the data loaders and preprocessing for all six benchmarks, every
experiment driver, all metric implementations (BLEU, ROUGE-L, CIDEr and CHAIR are
self-contained, with no external scorer), the statistical analysis, and the scripts that
produce every figure and table from the stored run outputs. No new dataset is introduced.
All benchmarks are public and used as distributed: MMStar~\citep{chen2024mmstar},
MathVista~\citep{lu2024mathvista}, MMMU~\citep{yue2024mmmu},
A-OKVQA~\citep{schwenk2022aokvqa}, and the Karpathy test splits~\citep{karpathy2015deep} of
MS-COCO~\citep{lin2014coco} and Flickr30k~\citep{young2014flickr30k}. CHAIR is computed
against the public COCO 2014 instance annotations.

\section{Limitations}
\label{sec:limitations}

Our conclusions are bounded by the settings we tested. Multiple-choice benchmarks and
A-OKVQA short answers represent the answering regime, and one-sentence and detailed
captions the description regime. Interleaved multi-image inputs, video, yes/no probes and
queries that need repeated inspection of the image are untested. All interventions use
greedy decoding, and all our models place the image before the question and take in visual
features only at the prompt, so architectures that re-inject them during decoding, and
reinforcement-tuned reasoning models, may behave differently. The mechanism, captioning and
uncertainty analyses rest on six 2B--8B models from two language-model families, and the
two larger models use a 4-bit language model. We did not evaluate the cited pruning,
compression or amplification methods themselves; our evidence concerns the reads they act
on. Answers are extracted by rule-based letter matching (scoring unparseable outputs as
wrong changes generation-blind costs by at most 0.6 points; App.~\ref{sec:controls}),
caption metrics are compared only within a model, and CHAIR is limited to MS-COCO. The
landing-rate null does not control how plausible each option is from the question alone,
although prompt-blinding, which leaves that prior available, lands only $+5$ points
above its own chance against $+15$ for generation-blinding. The survival probe doubles
inference cost and is weaker than self-consistency at matched compute. Finally, the 24
cell-level tests of Table~1 are not corrected for multiple comparisons, although 19 of
the 24 prompt-blind effects clear a Bonferroni threshold of $\alpha = 4 \times 10^{-4}$.

\section{Per-Model Results and Random-Text Controls}
\label{sec:controls}

\begin{figure}[!htb]
\centering
\includegraphics[width=0.95\columnwidth]{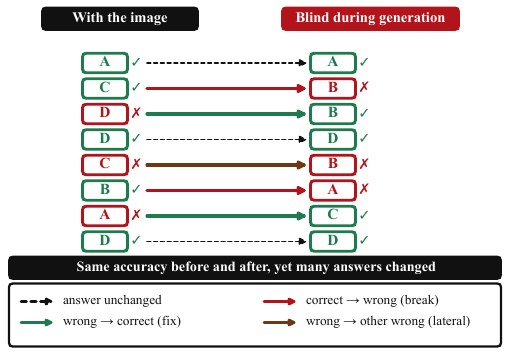}
\caption{Schematic (illustrative answers, not data): an intervention that changes many
answers can leave accuracy unchanged when breaks and fixes balance. Each row is one
question; boxes show the chosen option, green when correct and red when wrong.}
\label{fig:churn}
\end{figure}

\paragraph{Why net accuracy hides churn.}
Figure~\ref{fig:churn} illustrates why we resolve the interventions per answer. When an
intervention breaks some correct answers and fixes about as many wrong ones, net accuracy
barely moves even though many answers change. Directionality (Eq.~4 of the main paper)
separates this case, in which breaks and fixes balance, from an intervention that removes
information and mostly breaks answers.

\paragraph{Share of the gain kept, per cell.}
Table~\ref{tab:sharekept} gives, for each of the 30 model--benchmark cells, the share of
the image's accuracy gain that is kept when only the prompt can see the image,
$1 - (\mathrm{Acc}_{\text{base}} -
\mathrm{Acc}_{\text{gen}})/(\mathrm{Acc}_{\text{base}} - \mathrm{Acc}_{\text{prompt}})$.
Pooled over all cells (24{,}410 items), it is 87\% [84, 91]. The MMMU intervals are wide
because the denominator, the prompt-blind drop, is small there. Values above 100\% mean
that generation-blinding helped.

\begin{table}[!htb]
\centering
\footnotesize
\fitcol{\begin{tabular}{@{}l@{\hspace{6pt}}r@{\hspace{6pt}}r@{\hspace{6pt}}r@{}}
\toprule
\textbf{Model} & \textbf{MMStar} & \textbf{MMMU} & \textbf{MathVista} \\
\midrule
Qwen2.5-VL-3B & 75\,{\scriptsize[65, 86]} & 95\,{\scriptsize[70, 129]} & 76\,{\scriptsize[57, 100]} \\
Qwen2.5-VL-7B & 87\,{\scriptsize[78, 96]} & 100\,{\scriptsize[56, 173]} & 78\,{\scriptsize[59, 96]} \\
Qwen2.5-VL-32B & 79\,{\scriptsize[69, 89]} & 76\,{\scriptsize[42, 118]} & 90\,{\scriptsize[68, 115]} \\
InternVL3-2B & 97\,{\scriptsize[89, 105]} & 78\,{\scriptsize[31, 128]} & 65\,{\scriptsize[34, 95]} \\
InternVL3-8B & 98\,{\scriptsize[92, 104]} & 118\,{\scriptsize[90, 157]} & 103\,{\scriptsize[85, 126]} \\
InternVL3-14B & 91\,{\scriptsize[83, 100]} & 98\,{\scriptsize[77, 123]} & 97\,{\scriptsize[80, 117]} \\
Idefics2-8B & 98\,{\scriptsize[83, 115]} & 101\,{\scriptsize[82, 128]} & 100\,{\scriptsize[73, 147]} \\
LLaVA-OneVision-7B & 93\,{\scriptsize[83, 106]} & 78\,{\scriptsize[11, 170]} & 56\,{\scriptsize[13, 94]} \\
Gemma3-4B & 68\,{\scriptsize[55, 82]} & 90\,{\scriptsize[$-$73, 350]} & 58\,{\scriptsize[9, 112]} \\
Gemma3-12B & 80\,{\scriptsize[72, 90]} & 81\,{\scriptsize[50, 118]} & 66\,{\scriptsize[28, 106]} \\
\midrule
\textbf{All models} & \textbf{87\,{\scriptsize[84, 90]}} & \textbf{93\,{\scriptsize[83, 104]}} & \textbf{81\,{\scriptsize[72, 89]}} \\
\textbf{All, 3 benchmarks} & \multicolumn{3}{c}{\textbf{87\,{\scriptsize[84, 91]} ($n$ = 24,410)}} \\
\bottomrule
\end{tabular}
}
\caption{Share of the image's gain kept at the prompt (\%), with bootstrap 95\% CIs, per
model and benchmark, on the paired population of items with a parseable answer in all
three conditions. Table~1 scores each condition on its own parseable answers, so a few
cells differ from the shares implied by Table~1. InternVL3-14B and Qwen2.5-VL-32B were run
on the first 600 MMStar items and the full MathVista and MMMU sets.}
\label{tab:sharekept}
\end{table}

\paragraph{Random-text control.}
Table~\ref{tab:control} reports the random-text control in full. This control removes a
random subset of the non-image prompt keys from the generated tokens' view, with the
subset size matched in strength to image blinding. The subset fraction $\kappa$ was
calibrated once, on a held-out set of 100 samples, to reproduce the generation-blind flip
rate. This gave $\kappa = 0.25$, which we then applied unchanged to all six models.
Removing a quarter of the non-image prompt keys is at least as directional as removing the
entire image. Pooled directionality is $+0.09$ against $+0.06$ (random text against image), and the
random-text value is at least as high in five of six models. The one exception, LLaVA-OneVision, differs by
$0.03$, well inside sampling noise at this flip count.

\begin{table*}[!htb]
\centering
\small
\begin{tabular*}{\textwidth}{@{\extracolsep{\fill}}lrrrr@{}}
\toprule
 & \multicolumn{2}{c}{\textbf{Image knockout}} & \multicolumn{2}{c}{\textbf{Random-text knockout}} \\
\cmidrule(lr){2-3} \cmidrule(lr){4-5}
\textbf{Model} & \textbf{Flip rate (\%)} & \textbf{Directionality} & \textbf{Flip rate (\%)} & \textbf{Directionality} \\
\midrule
Qwen2.5-VL-3B & 45 & +0.12 & 46 & +0.12 \\
Qwen2.5-VL-7B & 37 & +0.10 & 40 & +0.11 \\
InternVL3-2B & 31 & +0.03 & 37 & +0.11 \\
InternVL3-8B & 23 & +0.03 & 29 & +0.07 \\
Idefics2-8B & 24 & +0.02 & 34 & +0.13 \\
LLaVA-OneVision-7B & 34 & +0.05 & 34 & +0.02 \\
\midrule
\textbf{Pooled} & \textbf{33} & \textbf{+0.06} & \textbf{37} & \textbf{+0.09} \\
\bottomrule
\end{tabular*}
\caption{Image knockout versus a strength-matched random-text knockout during generation
(MMStar, 1{,}500 samples per model). The random-text subset fraction was calibrated once,
on a held-out set, to match the image-knockout flip rate.}
\label{tab:control}
\end{table*}

\paragraph{Answers that need the image.}
One caveat applies to the random-text control. The text tokens whose keys it removes
have themselves read the image, so the control is not free of visual content. We therefore
compare the two interventions where image content matters most
(Table~\ref{tab:rtsurvival}): correct answers that prompt-blinding breaks, which need the
image, against correct answers that survive prompt-blinding and so do not. If
generation-time reads protected image-dependent answers, the image knockout should cost
those answers more, relative to the image-free ones, than the random-text knockout does.
It does not. Image-dependent answers survive generation-blinding in 75\% of cases and the
random-text knockout in 72\%. Their excess loss over image-free answers is $+5.2$ points
under generation-blinding and $+4.8$ under the random-text knockout, a difference of
$+0.4$ [$-2.9$, $+4.0$].

The two interventions also flip the same items (Table~\ref{tab:rtoverlap}). An item
flipped by image blinding is flipped by the random text 55\% of the time, against 26\% for
items that image blinding leaves alone. Of the items flipped by both, 57\% land on the
same wrong option, against a third by chance.

\begin{table*}[!htb]
\centering
\footnotesize
\fitcol{\begin{tabular}{@{}l@{\hspace{5pt}}r@{\hspace{5pt}}r@{\hspace{5pt}}r@{\hspace{5pt}}r@{\hspace{5pt}}r@{\hspace{5pt}}r@{\hspace{5pt}}r@{\hspace{5pt}}r@{\hspace{5pt}}r@{}}
\toprule
 & \multicolumn{3}{c}{\textbf{Needs the image}} & \multicolumn{3}{c}{\textbf{Does not need it}} & \multicolumn{3}{c}{\textbf{Excess loss when the image is needed (pp)}} \\
\cmidrule(lr){2-4} \cmidrule(lr){5-7} \cmidrule(lr){8-10}
\textbf{Model} & \textbf{$n$} & \textbf{Gen.-blind} & \textbf{Random text} & \textbf{$n$} & \textbf{Gen.-blind} & \textbf{Random text} & \textbf{Gen.-blind} & \textbf{Random text} & \textbf{Difference [95\% CI]} \\
\midrule
Qwen2.5-VL-3B & 442 & 59 & 60 & 125 & 69 & 66 & $+$10.0 & $+$6.9 & $+$3.1 [$-$9.5, $+$15.6] \\
Qwen2.5-VL-7B & 448 & 72 & 74 & 200 & 80 & 84 & $+$8.8 & $+$10.6 & $-$1.8 [$-$9.6, $+$6.2] \\
InternVL3-2B & 572 & 77 & 71 & 229 & 83 & 72 & $+$6.1 & $+$0.3 & $+$5.8 [$-$2.0, $+$14.3] \\
InternVL3-8B & 600 & 82 & 79 & 332 & 89 & 86 & $+$7.1 & $+$6.5 & $+$0.6 [$-$5.3, $+$6.0] \\
Idefics2-8B & 314 & 83 & 69 & 136 & 77 & 66 & $-$6.2 & $-$2.9 & $-$3.3 [$-$14.4, $+$7.5] \\
LLaVA-OneVision-7B & 494 & 75 & 76 & 239 & 71 & 74 & $-$4.0 & $-$1.0 & $-$2.9 [$-$11.2, $+$4.7] \\
\midrule
\textbf{Pooled (6 models)} & \textbf{2,870} & \textbf{75} & \textbf{72} & \textbf{1,261} & \textbf{80} & \textbf{77} & \textbf{$+$5.2} & \textbf{$+$4.8} & \textbf{$+$0.4 [$-$2.9, $+$4.0]} \\
\bottomrule
\end{tabular}
}
\caption{Survival (\%) of correct answers under generation-blinding and under the matched
random-text knockout, split by whether prompt-blinding breaks the answer (needs the image)
or not. Excess loss: survival when the image is not needed minus survival when it is.
Difference: image minus random text, with a bootstrap 95\% CI (MMStar, six models).}
\label{tab:rtsurvival}
\end{table*}

\begin{table}[!htb]
\centering
\footnotesize
\fitcol{\begin{tabular}{@{}l@{\hspace{2.5pt}}r@{\hspace{2.5pt}}r@{\hspace{2.5pt}}r@{\hspace{2.5pt}}r@{\hspace{2.5pt}}r@{\hspace{2.5pt}}r@{}}
\toprule
 & & \multicolumn{2}{c}{\textbf{Flip rate}} & \multicolumn{2}{c}{\textbf{P(rand.\ flip)}} & \\
\cmidrule(lr){3-4} \cmidrule(lr){5-6}
\textbf{Model} & \textbf{$n$} & \textbf{Image} & \textbf{\shortstack{Rand.\\ text}} & \textbf{\shortstack{$\mid$~image\\ flip}} & \textbf{\shortstack{$\mid$~no\\ image\\ flip}} & \textbf{\shortstack{Same\\ option}} \\
\midrule
Qwen2.5-VL-3B & 1,456 & 45 & 45 & 57 & 35 & 44 \\
Qwen2.5-VL-7B & 1,394 & 37 & 36 & 56 & 24 & 57 \\
InternVL3-2B & 1,500 & 31 & 37 & 53 & 30 & 59 \\
InternVL3-8B & 1,495 & 23 & 29 & 54 & 21 & 70 \\
Idefics2-8B & 1,469 & 24 & 33 & 53 & 27 & 62 \\
LLaVA-OneVision-7B & 1,495 & 34 & 34 & 55 & 23 & 62 \\
\midrule
\textbf{Pooled} & \textbf{8,809} & \textbf{32} & \textbf{36} & \textbf{55} & \textbf{26} & \textbf{57} \\
\bottomrule
\end{tabular}
}
\caption{Overlap of the items flipped by the two knockouts (MMStar). Flip rates in \%.
P(random-text flip $\mid$ image flip) and P(random-text flip $\mid$ no image flip): how
often the random-text knockout flips an item that image blinding does or does not flip.
Same option: among items flipped by both, the share that land on the same wrong option
(chance $\approx$33\%).}
\label{tab:rtoverlap}
\end{table}

\paragraph{Per-model flips and anchoring.}
Table~\ref{tab:permodel} breaks down by model the anchoring result that Table~2 of the
main paper reports pooled. The anchoring ratio measures how much more often wrong answers
flip than correct ones. Under generation-blinding, a wrong answer is between $1.6\times$ and $3.1\times$
more likely to flip than a correct one, in every model. Under prompt-blinding the same
ratio collapses to between $1.0\times$ and $1.1\times$. The protection that correctness gives is thus a
property of the prompt-time encoding, not of the answer being correct as such.

\begin{table*}[!htb]
\centering
\small
\setlength{\tabcolsep}{4pt}
\begin{tabular*}{\textwidth}{@{\extracolsep{\fill}}lrrrrrr@{}}
\toprule
 & \multicolumn{3}{c}{\textbf{Blinded during generation}} & \multicolumn{3}{c}{\textbf{Blinded at the prompt}} \\
\cmidrule(lr){2-4} \cmidrule(lr){5-7}
\textbf{Model} & \textbf{Flips} & \textbf{\shortstack{P(flip $\mid$ correct)\\ / P(flip $\mid$ wrong)}} & \textbf{\shortstack{Anchoring\\ratio}} & \textbf{Flips} & \textbf{\shortstack{P(flip $\mid$ correct)\\ / P(flip $\mid$ wrong)}} & \textbf{\shortstack{Anchoring\\ratio}} \\
\midrule
Qwen2.5-VL-3B & 1272 & 35 / 56 & $\times$1.6 & 1665 & 67 / 69 & $\times$1.0 \\
Qwen2.5-VL-7B & 993 & 24 / 51 & $\times$2.1 & 1388 & 56 / 61 & $\times$1.1 \\
InternVL3-2B & 962 & 23 / 46 & $\times$2.0 & 1705 & 58 / 63 & $\times$1.1 \\
InternVL3-8B & 675 & 13 / 41 & $\times$3.1 & 1481 & 50 / 57 & $\times$1.1 \\
Idefics2-8B & 792 & 19 / 35 & $\times$1.8 & 1498 & 72 / 73 & $\times$1.0 \\
LLaVA-OneVision-7B & 1060 & 28 / 47 & $\times$1.7 & 1679 & 57 / 62 & $\times$1.1 \\
\bottomrule
\end{tabular*}
\caption{Per-model flip counts, conditional flip probabilities, and anchoring ratios under
the two interventions, pooled over the three question-answering benchmarks. The anchoring
ratio is $\Pr(\text{flip} \mid \text{wrong}) / \Pr(\text{flip} \mid \text{correct})$.}
\label{tab:permodel}
\end{table*}

\paragraph{Model size within a family.}
Table~\ref{tab:family} compares the two sizes we have of each family on the three
question-answering benchmarks. In all three families the larger model flips less (Qwen
46$\to$36\%, InternVL 34$\to$24\%, Gemma 43$\to$32\%) and is more anchored. Across the 24
model--benchmark cells, the generation-blind flip rate falls as base accuracy rises
($r = -0.61$, $p = 0.002$). Directionality and cost show no reliable trend with accuracy.
Among the larger models of App.~\ref{sec:larger}, pooled over the three benchmarks,
Qwen2.5-VL-32B flips less than Qwen2.5-VL-7B (30\% vs.\ 36\%), while InternVL3-14B flips
about as often as InternVL3-8B (24\% at both sizes).

\begin{table}[!htb]
\centering
\footnotesize
\fitcol{\begin{tabular}{@{}l@{\hspace{2.5pt}}r@{\hspace{2.5pt}}r@{\hspace{2.5pt}}r@{\hspace{2.5pt}}r@{\hspace{2.5pt}}r@{\hspace{2.5pt}}r@{}}
\toprule
\textbf{Model} & \textbf{$n$} & \textbf{\shortstack{Sighted\\ acc. (\%)}} & \textbf{\shortstack{Flip\\ rate (\%)}} & \textbf{$d$} & \textbf{\shortstack{Cost\\ (pp)}} & \textbf{\shortstack{Anchor-\\ ing}} \\
\midrule
Qwen2.5-VL-3B & 2,779 & 48.6 & 46 & $+$0.09 & $+$4.0 & $\times$1.6 \\
Qwen2.5-VL-7B & 2,748 & 54.8 & 36 & $+$0.08 & $+$2.7 & $\times$2.1 \\
\addlinespace[2pt]
InternVL3-2B & 2,839 & 53.4 & 34 & $+$0.06 & $+$2.0 & $\times$2.0 \\
InternVL3-8B & 2,840 & 63.1 & 24 & $-$0.01 & $-$0.2 & $\times$3.1 \\
\addlinespace[2pt]
Gemma3-4B & 2,483 & 47.3 & 43 & $+$0.10 & $+$4.5 & $\times$1.4 \\
Gemma3-12B & 2,805 & 55.9 & 32 & $+$0.12 & $+$3.8 & $\times$1.9 \\
\bottomrule
\end{tabular}
}
\caption{Generation-blind flip anatomy for the smaller and larger model of each family,
pooled over the three benchmarks. $d$: directionality; cost in points; anchoring:
$\Pr(\text{flip} \mid \text{wrong}) / \Pr(\text{flip} \mid \text{correct})$.}
\label{tab:family}
\end{table}

\begin{figure}[!htb]
\centering
\includegraphics[width=0.95\columnwidth]{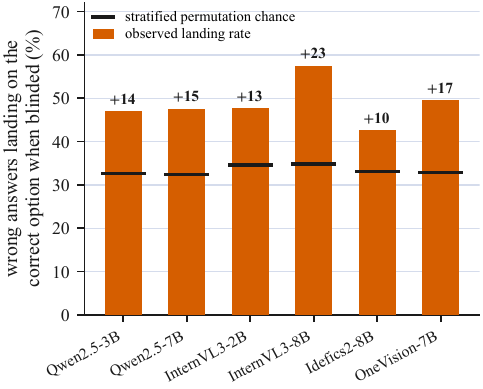}
\caption{Landing rate per model: the share of wrong answers that, when flipped by
generation-blinding, land on the correct option (bars), against the model's own stratified
permutation null (horizontal marks).}
\label{fig:landingpermodel}
\end{figure}

\paragraph{Landing rate per model.}
Figure~\ref{fig:landingpermodel} breaks down by model the landing result of Table~2 of the
main paper. Each bar is the model's landing rate: among answers that started out wrong and
flip under generation-blinding, the share that land exactly on the correct option. Each
horizontal mark is the model's own permutation null. It is obtained by shuffling
ground-truth labels within (dataset, base-answer) strata, so that every letter marginal is
preserved. The nulls differ slightly because the models' answer distributions differ.
All six models sit above their own null, by $+10$ points
(Idefics2-8B) to $+23$ (InternVL3-8B), with between 433 and 790 flips each. The pooled
48\% against 33\% is therefore a property of the intervention and not of any one model.

\begin{figure*}[!htb]
\centering
\includegraphics[width=0.85\textwidth]{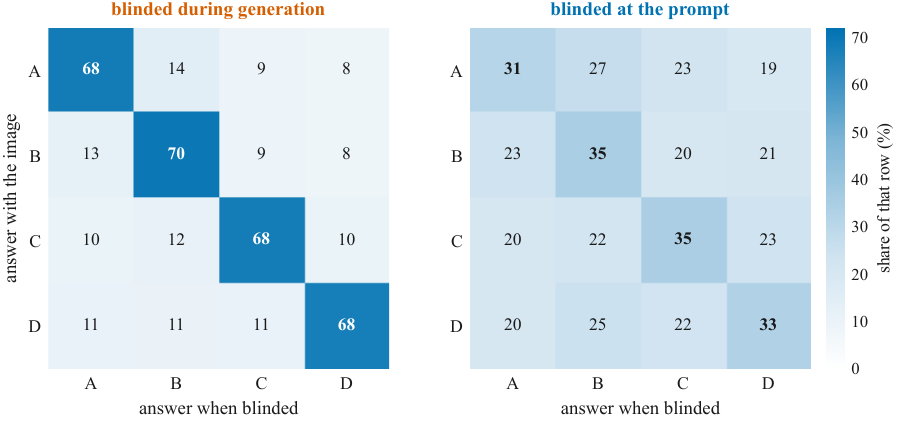}
\caption{Answer transitions under the two interventions, pooled over the six aligned
models on MMStar. Rows: the answer given with the image; columns: the answer given when
blinded; cells are row-normalized percentages.}
\label{fig:transition}
\end{figure*}

\paragraph{Where flipped answers go.}
Figure~\ref{fig:transition} resolves both interventions as a transition matrix over
answer letters. Generation-blinding preserves answer identity. The diagonal
averages 68\%, and the flips that do occur scatter almost evenly across the three
alternatives (destination shares of 22--27\%, against 25\% if uniform). The deviation from
uniformity is detectable at this sample size ($\chi^{2} = 20.4$, 3 df, $p < 0.001$), but it
is far too small to account for a third of all answers changing. The churn is therefore not
a letter-position prior reasserting itself. Prompt-blinding differs in kind. Its diagonal
collapses to 33\%, eight points above the 25\% of a uniform choice, and the destinations
are close to uniform ($\chi^{2} = 9.3$). Severing the image at the prompt largely erases
the identity of the answer the model would otherwise have given, rather than perturbing
it.

Lateral flips, from one wrong answer to another, are concentrated where MMStar questions
demand multi-step reasoning (Table~\ref{tab:lateral}). They make up 17.7\% of science and
technology items, 12.5\% of math and 12.3\% of logical reasoning, against 4.8--7.8\% in
the perception categories.

\begin{table}[!htb]
\centering
\footnotesize
\fitcol{\begin{tabular}{@{}l@{\hspace{10pt}}r@{\hspace{10pt}}r@{\hspace{10pt}}r@{}}
\toprule
 & & \multicolumn{2}{c}{\textbf{Lateral flips (\%)}} \\
\cmidrule(lr){3-4}
\textbf{MMStar category} & \textbf{$n$} & \textbf{of items} & \textbf{of flips} \\
\midrule
Science \& technology & 1,484 & 17.7 & 44 \\
Math & 1,486 & 12.5 & 31 \\
Logical reasoning & 1,484 & 12.3 & 34 \\
Fine-grained perception & 1,495 & 7.8 & 28 \\
Instance reasoning & 1,493 & 6.8 & 26 \\
Coarse perception & 1,492 & 4.8 & 21 \\
\midrule
\textbf{All} & \textbf{8,934} & \textbf{10.3} & \textbf{32} \\
\bottomrule
\end{tabular}
}
\caption{Lateral flips (a wrong answer changing to a different wrong answer under
generation-blinding) by MMStar category, six models, as a share of items and of all
flips.}
\label{tab:lateral}
\end{table}

\paragraph{Unparseable outputs.}
Table~1 of the main paper scores each condition on its parseable answers. Scoring every
attempted item instead, with unparseable or failed outputs counted as incorrect, changes
the generation-blind cost by at most 0.6 points in any cell and lowers sighted accuracy by
at most 4.5 points. It also enlarges the prompt-blind drops (Table~\ref{tab:population}),
so the contrast between the two interventions only grows.

\begin{table}[!htb]
\centering
\footnotesize
\fitcol{\begin{tabular}{@{}l@{\hspace{3pt}}r@{\hspace{3pt}}r@{\hspace{3pt}}r@{\hspace{3pt}}r@{\hspace{3pt}}r@{\hspace{3pt}}r@{}}
\toprule
 & \multicolumn{3}{c}{\textbf{Valid outputs}} & \multicolumn{3}{c}{\textbf{Fixed population}} \\
\cmidrule(lr){2-4} \cmidrule(lr){5-7}
\textbf{Benchmark} & \textbf{Base} & \textbf{$\Delta$Gen.} & \textbf{$\Delta$Prompt} & \textbf{Base} & \textbf{$\Delta$Gen.} & \textbf{$\Delta$Prompt} \\
\midrule
MMStar & 52.1 & $-$2.9 & $-$25.0 & 51.9 & $-$2.9 & $-$26.7 \\
MathVista & 62.6 & $-$3.3 & $-$16.1 & 61.6 & $-$3.4 & $-$18.1 \\
MMMU & 46.9 & $-$0.3 & $-$9.5 & 46.5 & $-$0.5 & $-$10.9 \\
\midrule
Largest cell change &  &  &  & 4.5 & 0.6 & 9.3 \\
\bottomrule
\end{tabular}
}
\caption{Pooled accuracy (eight models) under the valid-output protocol of Table~1 and on
a fixed population in which unparseable outputs count as incorrect.}
\label{tab:population}
\end{table}

\section{Path-Specific Controls}
\label{sec:path}

The knockout of Eq.~1 of the main paper sets image logits to $-\infty$, so the attention
mass that generated tokens would have spent on the image is renormalized over the text.
Part of its effect could therefore come from moving attention rather than from removing
image content. The controls below separate the two. All of them act on generated
queries only, from the first generated position onward, on MMStar, and all are scored
against the same stored base runs. As a check, for every model the base answers reproduce
exactly (10/10), and swapping in the model's own image reproduces the base text (10/10).

\paragraph{Renormalization-free controls.}
Three controls avoid renormalization. \emph{Value-zeroing} gives image keys zero weight after the softmax without renormalizing,
so content is removed and no mass moves to the text. \emph{Mean-value} replaces every image
value with the mean image value and leaves attention unchanged, which removes
patch-specific content only. The \emph{image swap} replaces the image keys and values with
those of the next MMStar image, resized to the same size, so token layout, positions and
attention statistics stay on-manifold while the content is wrong.
Table~\ref{tab:path} gives the costs. Pooled over eight models, eviction (our
generation-blinding) costs 2.1 points, mean-value 2.8, the swap 4.5, and value-zeroing
5.9, against 27.1 for prompt-blinding on the same items. The swap is the informative
comparison: wrong content hurts more than no content, so generated tokens integrate what
they read. None of the controls comes close to prompt-blinding, which shows that the
content is mostly redundant. In Qwen2.5-VL-32B, where eviction costs most, mean-value replacement
costs $-0.5$, so even there no patch-specific content is needed during generation.

\begin{table}[!htb]
\centering
\footnotesize
\fitcol{\begin{tabular}{@{}l@{\hspace{4pt}}r@{\hspace{4pt}}r@{\hspace{4pt}}r@{\hspace{4pt}}r@{\hspace{4pt}}r@{\hspace{4pt}}r@{}}
\toprule
\textbf{Model} & \textbf{$n$} & \textbf{\shortstack{Evic-\\ tion}} & \textbf{\shortstack{Mean\\ value}} & \textbf{\shortstack{Other\\ image\\ K/V}} & \textbf{\shortstack{Value\\ zero}} & \textbf{\shortstack{Prompt\\ blind}} \\
\midrule
Qwen2.5-VL-3B & 591 & $+$8.0 & $+$6.2 & $+$7.2 & $+$9.5 & $+$26.7 \\
Qwen2.5-VL-7B & 592 & $+$2.2 & $+$7.1 & $+$8.3 & $+$7.5 & $+$29.1 \\
Qwen2.5-VL-32B & 198 & $+$11.1 & $-$0.5 & $+$15.3 & $+$9.6 & $+$39.4 \\
InternVL3-2B & 600 & $-$1.3 & $-$0.3 & $+$3.5 & $+$9.3 & $+$23.4 \\
InternVL3-8B & 600 & $-$0.7 & $+$1.5 & $+$2.7 & $+$2.7 & $+$31.8 \\
InternVL3-14B & 300 & $+$0.3 & $+$6.3 & $+$4.0 & $+$9.7 & $+$39.3 \\
Idefics2-8B & 596 & $-$0.2 & 0.0 & $-$1.4 & $+$0.5 & $+$12.6 \\
LLaVA-OneVision-7B & 599 & $+$2.7 & $+$1.8 & $+$3.5 & $+$2.8 & $+$24.7 \\
\midrule
\textbf{Pooled (8 models)} & \textbf{4,076} & \textbf{$+$2.1} & \textbf{$+$2.8} & \textbf{$+$4.5} & \textbf{$+$5.9} & \textbf{$+$27.1} \\
\bottomrule
\end{tabular}
}
\caption{Cost (points) of generation-time controls on MMStar. Eviction: image keys masked
for generated queries (our generation-blinding). Mean value: image values replaced by
their mean. Other image K/V: keys and values of a different image of the same size. Value
zero: image attention weights zeroed without renormalization. Prompt blind: from the core
runs on the same items.}
\label{tab:path}
\end{table}

\paragraph{Most- and least-attended image tokens.}
If generation-time reads carried answer-relevant content, it should sit in the image
tokens the question attends to. In a sighted prompt pass, we rank image tokens by the attention
they receive from the text after the image, summed over layers and heads. We then blind
generated tokens to the top half or the bottom half only (Table~\ref{tab:halves}).
Removing the most-attended half costs 0.8 points, the same as removing every image token.
Removing the least-attended half costs $-0.1$, against 24.8 for prompt-blinding.

\begin{table}[!htb]
\centering
\footnotesize
\fitcol{\begin{tabular}{@{}l@{\hspace{6pt}}r@{\hspace{6pt}}r@{\hspace{6pt}}r@{\hspace{6pt}}r@{\hspace{6pt}}r@{}}
\toprule
\textbf{Model} & \textbf{$n$} & \textbf{\shortstack{All\\ image\\ tokens}} & \textbf{\shortstack{Most\\ att.\\ half}} & \textbf{\shortstack{Least\\ att.\\ half}} & \textbf{\shortstack{Prompt\\ blind}} \\
\midrule
Qwen2.5-VL-3B & 225 & $+$10.2 & $+$7.6 & $+$4.0 & $+$24.9 \\
Qwen2.5-VL-7B & 240 & $+$2.5 & $+$5.0 & $+$3.8 & $+$31.2 \\
InternVL3-2B & 300 & $-$3.0 & $-$2.0 & $-$1.3 & $+$23.7 \\
InternVL3-8B & 300 & $-$2.0 & $-$2.7 & $-$4.0 & $+$31.7 \\
Idefics2-8B & 189 & $-$4.8 & $-$1.6 & $-$1.1 & $+$7.9 \\
LLaVA-OneVision-7B & 299 & $+$2.3 & 0.0 & $-$0.7 & $+$24.4 \\
\midrule
\textbf{Pooled} & \textbf{1,553} & \textbf{$+$0.8} & \textbf{$+$0.8} & \textbf{$-$0.1} & \textbf{$+$24.8} \\
\bottomrule
\end{tabular}
}
\caption{Cost (points) of blinding generated tokens to all image tokens, to the half the
question attends to most, or to the half it attends to least (MMStar, unparsed answers
counted as incorrect).}
\label{tab:halves}
\end{table}

\paragraph{Layer bands.}
We also restrict generation-blinding to one third of the decoder layers
(Table~\ref{tab:bands}). Pooled, this costs $-0.8$ points for the first third, $+2.3$ for
the middle third and $+1.2$ for the last third, against $+1.7$ for all layers on the same
items. Early-layer access has no pooled cost, and most of the small
cost sits in the middle layers, where the transfer of image content into the question tokens
peaks (Figure~3 of the main paper).

\begin{table}[!htb]
\centering
\footnotesize
\fitcol{\begin{tabular}{@{}l@{\hspace{6pt}}r@{\hspace{6pt}}r@{\hspace{6pt}}r@{\hspace{6pt}}r@{\hspace{6pt}}r@{}}
\toprule
 & & \multicolumn{3}{c}{\textbf{Generation-blind, layers}} & \\
\cmidrule(lr){3-5}
\textbf{Model} & \textbf{$n$} & \textbf{\shortstack{Early\\ third}} & \textbf{\shortstack{Middle\\ third}} & \textbf{\shortstack{Late\\ third}} & \textbf{\shortstack{All\\ layers}} \\
\midrule
Qwen2.5-VL-3B & 594 & $+$0.5 & $+$3.5 & $+$4.1 & $+$8.0 \\
Qwen2.5-VL-7B & 297 & $+$3.0 & $+$10.1 & $+$6.8 & $+$3.4 \\
InternVL3-2B & 600 & $-$1.5 & $+$1.7 & $-$1.3 & $-$1.3 \\
InternVL3-8B & 300 & $-$4.7 & $-$1.7 & $-$2.7 & $-$2.0 \\
Idefics2-8B & 269 & $-$2.6 & $-$1.9 & $-$0.4 & $-$3.7 \\
LLaVA-OneVision-7B & 300 & 0.0 & $+$1.3 & $+$0.3 & $+$2.3 \\
\midrule
\textbf{Pooled} & \textbf{2,360} & \textbf{$-$0.8} & \textbf{$+$2.3} & \textbf{$+$1.2} & \textbf{$+$1.7} \\
\bottomrule
\end{tabular}
}
\caption{Cost (points) of generation-blinding restricted to one third of the decoder
layers, and in all layers on the same items (MMStar).}
\label{tab:bands}
\end{table}

\section{Beyond Multiple Choice}
\label{sec:format}

\paragraph{Same-question format test.}
A-OKVQA \citep{schwenk2022aokvqa} gives every question four answer options and ten
free-form human answers, so the same question on the same image can be posed with and
without options. We draw questions from the validation split in a fixed shuffled order
and pose each in four formats: multiple choice or option-free short answer, each answered
directly or with a chain of thought. We also caption each image in one sentence and in
detail. The prompts are:
\begin{itemize}
\item multiple choice, direct: the question and options, then ``Answer with the option's
letter from the given choices directly.''
\item multiple choice, CoT: the question-answering prompt of App.~\ref{sec:prompts};
\item option-free, direct: ``Answer the question using a single word or phrase.''
\item option-free, CoT: ``First describe the parts of the image that are relevant to the
question, then reason step by step, and only at the very end state your final answer in
the form `Answer: \textless answer\textgreater' where \textless answer\textgreater{} is a
single word or short phrase.''
\item captions: ``Provide a one-sentence caption for this image.'' and ``Describe this
image in detail.''
\end{itemize}
Multiple choice is scored by option letter, option-free answers by the standard VQA
accuracy against the ten human answers, and captions by object recall against the COCO
instance annotations (the CHAIR object vocabulary). For this experiment, generation-blinding
also covers the last prompt position, so that even a one-token direct answer is produced
without direct image access. Prompt-blinding is unchanged. Each model sees 600 questions
(Qwen2.5-VL-3B, InternVL3-2B), 400 (the 7--8B models and InternVL3-14B), or 300
(Qwen2.5-VL-32B). Detailed captions cover 300 of the images for the 2--3B models and 150
for the 7--32B models.

Table~\ref{tab:factorialfull} gives the share of the gain kept per model, and
Table~\ref{tab:factorialbase} the sighted scores. Multiple-choice answers keep 99--101\%
of the gain in every model when answered directly, and at least 90\% with CoT. Option-free
direct answers keep 83\% pooled over the 7--8B models, 95\% in InternVL3-14B and 85\% in
Qwen2.5-VL-32B, but only 45\% at 2--3B. Within each family the share grows with scale
(InternVL3 25$\to$82$\to$95\%, Qwen2.5-VL 63$\to$79$\to$85\%). Captions keep less, and
detailed descriptions keep 34\% on average over models. The smallest models are the
exception to the ordering of the two caption formats: their one-sentence captions keep
almost none of the gain.

\begin{table}[!htb]
\centering
\footnotesize
\fitcol{\begin{tabular}{@{}l@{\hspace{6pt}}r@{\hspace{6pt}}r@{\hspace{6pt}}r@{\hspace{6pt}}r@{\hspace{6pt}}r@{\hspace{6pt}}r@{}}
\toprule
 & \multicolumn{2}{c}{\textbf{Multiple choice}} & \multicolumn{2}{c}{\textbf{Option-free}} & \multicolumn{2}{c}{\textbf{Caption}} \\
\cmidrule(lr){2-3} \cmidrule(lr){4-5} \cmidrule(lr){6-7}
\textbf{Model} & \textbf{Direct} & \textbf{CoT} & \textbf{Direct} & \textbf{CoT} & \textbf{1 sent.} & \textbf{Detail} \\
\midrule
Qwen2.5-VL-3B & 100 & 95 & 63 & 40 & 3 & 33 \\
Qwen2.5-VL-7B & 99 & 90 & 79 & 75 & 24 & 44 \\
Qwen2.5-VL-32B & 101 & 106 & 85 & 68 & 64 & 55 \\
InternVL3-2B & 100 & 90 & 25 & 26 & 5 & 3 \\
InternVL3-8B & 100 & 97 & 82 & 76 & 54 & 17 \\
InternVL3-14B & 101 & 94 & 95 & 89 & 89 & 32 \\
Idefics2-8B & 100 & 97 & 95 & 111 & 81 & 69 \\
LLaVA-OneVision-7B & 100 & 93 & 69 & 69 & 58 & 15 \\
\midrule
\textbf{2--3B (pooled)} & \textbf{100} & \textbf{93} & \textbf{45} & \textbf{32} & \textbf{4} & \textbf{20} \\
\textbf{7--8B (pooled)} & \textbf{100} & \textbf{95} & \textbf{83} & \textbf{83} & \textbf{58} & \textbf{36} \\
\textbf{Mean over models} & \textbf{100} & \textbf{95} & \textbf{74} & \textbf{69} & \textbf{47} & \textbf{34} \\
\bottomrule
\end{tabular}
}
\caption{Share of the image's gain kept at the prompt (\%) on the same A-OKVQA questions
and COCO images, per output format. Pooled rows pool items; the last row is the unweighted
mean over models. Values above 100 mean that
generation-blinding helped.}
\label{tab:factorialfull}
\end{table}

\begin{table}[!htb]
\centering
\footnotesize
\fitcol{\begin{tabular}{@{}l@{\hspace{4pt}}r@{\hspace{4pt}}r@{\hspace{4pt}}r@{\hspace{4pt}}r@{\hspace{4pt}}r@{\hspace{4pt}}r@{\hspace{4pt}}r@{}}
\toprule
 & & \multicolumn{2}{c}{\textbf{MC acc.}} & \multicolumn{2}{c}{\textbf{VQA acc.}} & \multicolumn{2}{c}{\textbf{Obj.\ recall}} \\
\cmidrule(lr){3-4} \cmidrule(lr){5-6} \cmidrule(lr){7-8}
\textbf{Model} & \textbf{$n$} & \textbf{Direct} & \textbf{CoT} & \textbf{Direct} & \textbf{CoT} & \textbf{1 sent.} & \textbf{Detail} \\
\midrule
Qwen2.5-VL-3B & 600 & 84.2 & 80.0 & 58.8 & 40.0 & 40.0 & 57.4 \\
Qwen2.5-VL-7B & 400 & 86.5 & 82.0 & 60.6 & 53.3 & 30.4 & 54.2 \\
Qwen2.5-VL-32B & 300 & 88.7 & 86.0 & 60.7 & 43.4 & 31.5 & 53.3 \\
InternVL3-2B & 600 & 83.2 & 83.5 & 54.3 & 50.1 & 39.2 & 63.4 \\
InternVL3-8B & 400 & 87.5 & 86.8 & 61.4 & 51.5 & 40.5 & 68.7 \\
InternVL3-14B & 400 & 88.0 & 86.0 & 61.2 & 46.2 & 40.2 & 68.2 \\
Idefics2-8B & 400 & 83.5 & 80.8 & 64.2 & 40.0 & 36.8 & 48.0 \\
LLaVA-OneVision-7B & 400 & 86.5 & 86.2 & 67.0 & 54.0 & 39.4 & 60.6 \\
\bottomrule
\end{tabular}
}
\caption{Sighted scores in the format test: multiple-choice accuracy, VQA accuracy for
option-free answers, and object recall for captions (\%).}
\label{tab:factorialbase}
\end{table}

\paragraph{Option rotation.}
If models answered by option position, rotating the options would break the prompt-time
commitment. We shift every MMStar option by one slot, so that each correct answer moves to
a different letter, and rerun the three conditions on the first 300 items
(Table~\ref{tab:rotation}). The rotated items keep 88\% [79, 98] of the gain at the
prompt, against 98\% [89, 109] for the same items in their original order.

\begin{table}[!htb]
\centering
\footnotesize
\fitcol{\begin{tabular}{@{}l@{\hspace{4pt}}r@{\hspace{4pt}}r@{\hspace{4pt}}r@{\hspace{4pt}}r@{\hspace{4pt}}r@{\hspace{4pt}}r@{}}
\toprule
 & & \multicolumn{4}{c}{\textbf{Options rotated}} & \textbf{Original} \\
\cmidrule(lr){3-6} \cmidrule(lr){7-7}
\textbf{Model} & \textbf{$n$} & \textbf{Base} & \textbf{$\Delta$Gen.} & \textbf{$\Delta$Prompt} & \textbf{Kept} & \textbf{Kept} \\
\midrule
Qwen2.5-VL-3B & 199 & 52.8 & $-$12.1 & $-$32.2 & 62 & 67 \\
Qwen2.5-VL-7B & 217 & 61.8 & $-$3.7 & $-$33.6 & 89 & 94 \\
InternVL3-2B & 295 & 54.2 & $-$0.7 & $-$24.1 & 97 & 112 \\
InternVL3-8B & 299 & 65.2 & $-$2.3 & $-$29.1 & 92 & 106 \\
Idefics2-8B & 160 & 40.0 & $-$1.9 & $-$11.9 & 84 & 144 \\
LLaVA-OneVision-7B & 298 & 47.7 & $+$0.3 & $-$16.8 & 102 & 90 \\
\midrule
\textbf{Pooled} & \textbf{1,468} & \textbf{54.5} & \textbf{$-$2.9} & \textbf{$-$24.8} & \textbf{88} & \textbf{98} \\
\quad 95\% CI &  &  &  &  & {\scriptsize[79, 98]} & {\scriptsize[89, 109]} \\
\bottomrule
\end{tabular}
}
\caption{MMStar with options rotated by one slot: sighted accuracy, change under each
intervention (points), and share of the gain kept (\%), against the share kept on the
same items with the original order.}
\label{tab:rotation}
\end{table}

\paragraph{Output length and uncertainty.}
Captions are longer and less certain than answers, so either property, rather than what
the output must specify, could drive the gradient. Within question answering, neither does
(Table~\ref{tab:lenent}). We first split each model's answers into tertiles of
chain-of-thought length. Longer chains flip more often (24$\to$35$\to$44\%) but cost less
(3.1$\to$1.7$\to$0.7 points), because directionality falls to near zero
($+0.13\to+0.05\to+0.02$). In long chains, as many answers turn right as turn wrong. Split
instead by mean per-step generation entropy, the cost falls from 5.0 to 0.9 to $-0.5$
points, and the share kept rises from 83\% to 102\%.

\begin{table*}[!htb]
\centering
\footnotesize
\fitcol{\begin{tabular*}{0.82\textwidth}{@{\extracolsep{\fill}}lrrrrrrr@{}}
\toprule
\textbf{Tertile} & \textbf{Length / entropy} & \textbf{$n$} & \textbf{Flips (\%)} & \textbf{$d$} & \textbf{Gen.\ cost} & \textbf{Prompt cost} & \textbf{Kept (\%)} \\
\midrule
\rowcolor{pbnavyfill}\multicolumn{8}{@{\hspace{3pt}}l@{}}{\textbf{(a) Base chain-of-thought length} \textit{(median tokens); 6 models $\times$ 3 benchmarks}} \\
Short & 46 & 5,547 & 24 & $+$0.13 & $+$3.1 & $+$26.1 & 88 \\
Medium & 140 & 5,668 & 35 & $+$0.05 & $+$1.7 & $+$22.5 & 92 \\
Long & 267 & 5,637 & 44 & $+$0.02 & $+$0.7 & $+$11.1 & 94 \\
\midrule
\rowcolor{pbnavyfill}\multicolumn{8}{@{\hspace{3pt}}l@{}}{\textbf{(b) Mean per-step generation entropy} \textit{(nats); MMStar, 6 models}} \\
Low & 0.84 & 1,061 & 30 & $+$0.17 & $+$5.0 & $+$30.2 & 83 \\
Middle & 1.13 & 1,058 & 31 & $+$0.03 & $+$0.9 & $+$24.1 & 96 \\
High & 1.45 & 1,061 & 36 & $-$0.01 & $-$0.5 & $+$21.2 & 102 \\
\bottomrule
\end{tabular*}
}
\caption{Generation-blind effect by tertile of (a) sighted chain-of-thought length, within
model, over six models and three benchmarks, and (b) mean per-step generation entropy,
within model, on MMStar. Costs in points; $d$: directionality.}
\label{tab:lenent}
\end{table*}

\section{Larger Models}
\label{sec:larger}

InternVL3-14B and Qwen2.5-VL-32B extend two of our families to higher accuracy. We run
them on the first 600 MMStar items and on the full MathVista (540) and MMMU (801) sets,
with the language model in 4-bit NF4 (App.~\ref{sec:implementation}), and compare them
with the six 2B--8B models pooled on the same benchmarks (Table~\ref{tab:larger}). The
flip signatures of the smaller models hold at this higher accuracy on all three
benchmarks. Generation-blinding costs the two models 0.2 to 6.9 points, against
8.8 to 37.6 for prompt-blinding, so they keep between 78\% and 98\% of the image's gain at the
prompt. In every cell their decisive generation-blind flips are closer to an even split
than their prompt-blind ones (51:49 to 65:35 against 64:36 to 87:13), and wrong answers are more
likely to flip than correct ones by a larger factor under generation-blinding
($\times$1.7 to $\times$5.1) than under prompt-blinding ($\times$0.9 to $\times$1.9).

The 32B model pays more than the 14B model on every benchmark. Its chains are the longest
of the ten models (median 418 tokens on MMStar and 630 on MMMU, against 168
and 243 for Qwen2.5-VL-7B), and on MMStar its residual cost concentrates in
science-and-technology and logical-reasoning questions. On MMMU, 24\% of its sighted
chains reach the 768-token limit and are scored from the forced answer commitment
(App.~\ref{sec:prompts}), a rate comparable to that of Gemma3-4B on MMMU (19\%). This is
also the cell where it keeps least (78\%), with a wide interval
(Table~\ref{tab:sharekept}).

\begin{table*}[!htb]
\centering
\small
\fitcol{\begin{tabular*}{\textwidth}{@{\extracolsep{\fill}}l@{\hspace{6pt}}r@{\hspace{6pt}}r@{\hspace{6pt}}r@{\hspace{6pt}}r@{\hspace{6pt}}r@{\hspace{6pt}}r@{\hspace{6pt}}r@{\hspace{6pt}}r@{\hspace{6pt}}r@{}}
\toprule
 & \multicolumn{3}{c}{\textbf{MMStar}} & \multicolumn{3}{c}{\textbf{MathVista}} & \multicolumn{3}{c}{\textbf{MMMU}} \\
\cmidrule(lr){2-4} \cmidrule(lr){5-7} \cmidrule(lr){8-10}
 & \textbf{14B} & \textbf{32B} & \textbf{2B--8B} & \textbf{14B} & \textbf{32B} & \textbf{2B--8B} & \textbf{14B} & \textbf{32B} & \textbf{2B--8B} \\
\midrule
Items & 599 & 598 & 8,964 & 540 & 538 & 3,219 & 801 & 796 & 4,764 \\
Sighted accuracy (\%) & 67.4 & 64.5 & 52.0 & 76.7 & 73.6 & 64.1 & 61.2 & 56.9 & 46.5 \\
Gen.-blind cost (pp) & 3.3 & 6.9 & 2.1 & 0.6 & 1.6 & 3.2 & 0.2 & 1.9 & 0.2 \\
Prompt-blind cost (pp) & 37.6 & 34.2 & 26.0 & 17.0 & 16.7 & 16.6 & 12.6 & 8.8 & 10.0 \\
Gain kept at the prompt (\%) & 91 & 80 & 92 & 97 & 90 & 81 & 98 & 78 & 98 \\
Gen.-blind flip rate (\%) & 24 & 30 & 32 & 18 & 27 & 31 & 28 & 33 & 39 \\
Break:fix, gen.-blind & 59:41 & 65:35 & 55:45 & 52:48 & 53:47 & 57:43 & 51:49 & 54:46 & 51:49 \\
Break:fix, prompt-blind & 87:13 & 84:16 & 78:22 & 77:23 & 71:29 & 71:29 & 70:30 & 64:36 & 64:36 \\
Anchoring, gen.-blind & $\times$2.4 & $\times$1.7 & $\times$1.8 & $\times$5.1 & $\times$3.7 & $\times$2.5 & $\times$3.1 & $\times$2.3 & $\times$1.9 \\
Anchoring, prompt-blind & $\times$0.9 & $\times$0.9 & $\times$0.9 & $\times$1.9 & $\times$1.8 & $\times$1.4 & $\times$1.5 & $\times$1.6 & $\times$1.2 \\
\bottomrule
\end{tabular*}
}
\caption{Flip signatures of the two larger models (14B: InternVL3-14B; 32B:
Qwen2.5-VL-32B) and of the six 2B--8B models pooled (2B--8B), per benchmark. MMStar uses
the first 600 items for the larger models. Costs in points; break:fix splits the decisive
flips; anchoring is $\Pr(\text{flip} \mid \text{wrong}) / \Pr(\text{flip} \mid
\text{correct})$.}
\label{tab:larger}
\end{table*}

\section{Corruption Tracing and State Transplant}
\label{sec:tracing}

\paragraph{Corruption tracing by site and dataset.}
Corruption tracing overwrites hidden states of a sighted run, at one depth, with their
counterparts from a blind pass in which the text tokens cannot read the image, and
measures how much of the sighted-over-blind advantage is destroyed.
Table~\ref{tab:sites} breaks down the result of Figure~3 by the token set that is
overwritten and by depth, on MMStar and MathVista. Three patterns hold across models and
both datasets.

First, the image-token control stays near zero everywhere (between $-3$ and $+4$). Those
states are bit-identical between the sighted and blind passes, and the few answers that
change do so through bfloat16 numerics when the prompt is re-encoded. Second, corrupting
\emph{all} question tokens is substantially more destructive than corrupting any sixteen
of them, whether those sixteen are the first, the last, or a random subset. The image
content is therefore spread across the question rather than concentrated in a few
positions. Third, the peak sits at mid-depth for the Qwen- and InternVL-family models but
earlier for Idefics2-8B, so the depth at which the transfer completes depends on the
language-model family.

The blind pass blinds only the prompt-text tokens. The baseline
$\mathrm{Acc}_{\text{blind}}$ in Eq.~3 of the main paper is therefore a question-blind baseline: its question tokens never read the
image, but its generated tokens do. Generation-time access does real work in that run
(Table~\ref{tab:blindbase}). On MMStar it recovers 42--61\% of the gap between the sighted
run and a fully blind run in four of six models, and little or none in Qwen2.5-VL-3B
(7\%) and Idefics2-8B ($-9\%$). On MathVista it recovers between $-31\%$ and $35\%$.
Generation-time reads can thus partly stand in for a missing prompt-time encoding, but they
add little once that encoding exists. Measured against the fully blind run instead, the mean all-text
destruction at the 60\% depth peak of Figure~3 would be 43\% rather than 73\%.

\begin{table}[!htb]
\centering
\footnotesize
\setlength{\tabcolsep}{4pt}
\begin{tabular}{@{}lrrrr@{}}
\toprule
\textbf{MMStar} & \textbf{Sighted} & \textbf{\shortstack{Question-\\ blind}} & \textbf{\shortstack{Fully\\ blind}} & \textbf{\shortstack{Gap\\ recovered}} \\
\midrule
Qwen2.5-VL-3B & 51.0 & 21.2 & 18.8 & 7 \\
Qwen2.5-VL-7B & 58.2 & 41.4 & 24.6 & 50 \\
InternVL3-2B & 53.4 & 38.4 & 27.6 & 42 \\
InternVL3-8B & 64.2 & 51.4 & 31.0 & 61 \\
Idefics2-8B & 43.8 & 17.8 & 20.0 & $-$9 \\
LLaVA-OneVision-7B & 51.0 & 39.2 & 26.0 & 53 \\
\bottomrule
\end{tabular}
\caption{Accuracy (\%) on the 500 tracing samples per model: sighted; question-blind (the
tracing baseline, in which generated tokens still read the image); and fully blind (the
core prompt-blind condition on the same samples). Gap recovered: share of the
sighted-over-fully-blind gap that generation-time access recovers in the question-blind
run (\%).}
\label{tab:blindbase}
\end{table}.

\begin{table*}[!htb]
\centering
\small
\setlength{\tabcolsep}{4pt}
\begin{tabular}{cllrrrrr}
\toprule
\textbf{Dataset} & \textbf{Model} & \textbf{\shortstack[l]{Corruption\\depth}} & \textbf{Image tokens} & \textbf{All text tokens} & \textbf{Last 16 text} & \textbf{First 16 text} & \textbf{Random 16 text} \\
\midrule
\multirow{18}{*}{\rotatebox[origin=c]{90}{\textbf{MMStar}}} & Qwen2.5-VL-3B & 25\% & 1 & $-$1 & 6 & 13 & 11 \\
 &  & 50\% & 0 & 47 & 17 & 11 & 15 \\
 &  & 75\% & 1 & 24 & 24 & 17 & 11 \\
\cmidrule(l){2-8}
 & Qwen2.5-VL-7B & 25\% & 4 & 18 & 0 & 24 & 21 \\
 &  & 50\% & 1 & 87 & 1 & 15 & 35 \\
 &  & 75\% & 1 & 36 & 10 & 10 & 19 \\
\cmidrule(l){2-8}
 & InternVL3-2B & 25\% & 0 & 27 & $-$7 & 9 & 5 \\
 &  & 50\% & 0 & 96 & 9 & 16 & 12 \\
 &  & 75\% & 0 & $-$23 & 11 & 4 & 8 \\
\cmidrule(l){2-8}
 & InternVL3-8B & 25\% & 0 & 6 & $-$16 & 0 & $-$25 \\
 &  & 50\% & 0 & 59 & $-$12 & 3 & $-$19 \\
 &  & 75\% & 0 & 23 & $-$22 & $-$17 & $-$14 \\
\cmidrule(l){2-8}
 & Idefics2-8B & 25\% & $-$1 & 85 & $-$2 & 17 & 9 \\
 &  & 50\% & 0 & 48 & $-$1 & 10 & 15 \\
 &  & 75\% & 0 & 10 & 2 & $-$5 & $-$11 \\
\cmidrule(l){2-8}
 & LLaVA-OneVision-7B & 25\% & 2 & $-$19 & 2 & 31 & 22 \\
 &  & 50\% & 2 & 66 & 7 & 29 & 8 \\
 &  & 75\% & 0 & 58 & 8 & $-$10 & 12 \\
\midrule
\multirow{18}{*}{\rotatebox[origin=c]{90}{\textbf{MathVista}}} & Qwen2.5-VL-3B & 25\% & $-$3 & 22 & 18 & 22 & 1 \\
 &  & 50\% & 0 & 65 & 29 & 36 & 10 \\
 &  & 75\% & 1 & 8 & 23 & 11 & 23 \\
\cmidrule(l){2-8}
 & Qwen2.5-VL-7B & 25\% & 1 & $-$21 & 5 & 17 & 12 \\
 &  & 50\% & 0 & 56 & $-$8 & 44 & 5 \\
 &  & 75\% & 1 & 9 & 0 & 11 & $-$5 \\
\cmidrule(l){2-8}
 & InternVL3-2B & 25\% & 0 & 64 & 23 & 41 & 4 \\
 &  & 50\% & 0 & 101 & 23 & 50 & 28 \\
 &  & 75\% & 0 & 31 & 12 & 16 & $-$1 \\
\cmidrule(l){2-8}
 & InternVL3-8B & 25\% & 0 & $-$2 & 2 & 7 & $-$2 \\
 &  & 50\% & 0 & 51 & 15 & 22 & 13 \\
 &  & 75\% & 0 & 22 & 5 & 7 & 0 \\
\cmidrule(l){2-8}
 & Idefics2-8B & 25\% & 0 & 101 & 20 & 31 & 18 \\
 &  & 50\% & 0 & 70 & 15 & 9 & 8 \\
 &  & 75\% & 0 & 18 & 11 & $-$1 & 6 \\
\cmidrule(l){2-8}
 & LLaVA-OneVision-7B & 25\% & 0 & 27 & 23 & 45 & 18 \\
 &  & 50\% & 0 & 57 & 39 & 44 & 56 \\
 &  & 75\% & 0 & 52 & 34 & 44 & 30 \\
\bottomrule
\end{tabular}
\caption{Destruction of the sighted-over-blind advantage (\%, Eq.~3 of the main paper)
when hidden states at a given depth are overwritten with their image-blind counterparts,
by corruption site and dataset. Values above 100 indicate corruption below the blind
baseline. The image-token column is a protocol check and is expected to be near zero.
Random 16 text: drawn without a fixed seed, so this column varies between runs.}
\label{tab:sites}
\end{table*}

\paragraph{Cross-image state transplant.}
The corruption above replaces question-token states with
image-blind ones, which lie off the distribution the model was trained on. The \emph{transplant}
keeps the substitution on-manifold. At layer $L$, it copies in the states that the same
question produces when the model is shown a different image, the \emph{donor}. The donor is
the next MMStar image, resized to the same size so that token layout and positions are
identical. The image tokens and every generated token still see the sample's own image. We
score items on which the donor image changes the model's answer, and count how often the
transplanted run gives the donor image's answer (\emph{follow}) or keeps its own
(\emph{keep}). If the changed answers spread evenly over the other three options, following
would occur at $(1-\text{keep})/3$, which we use as chance.

At mid-depth (Table~\ref{tab:transplant}), answers follow the donor in 31\% of cases
against 19\% by chance, and the rate is above chance in all eight models. Two blocking
variants test how much generation-time access can undo. Blocking the question tokens from
re-reading the true image after layer $L$ raises following to 38\% (chance 21\%), although
the generated tokens still read the true image at every layer. Blocking the generated
tokens as well raises it to 49\%, so generation-time access repairs part of the wrong
encoding. As a control, blocking the question tokens without a transplant lands on the
donor's answer only at chance (11\% against 11\%). At 75\% depth the transplant barely
moves the answer (13\% against 10\% chance; Table~\ref{tab:transplantdepth}). The
question-token states therefore matter most around mid-depth, where the corruption profile
of Figure~3 peaks.

\begin{table*}[!htb]
\centering
\small
\fitcol{\begin{tabular*}{0.82\textwidth}{@{\extracolsep{\fill}}lrrrrrr@{}}
\toprule
 & & \multicolumn{4}{c}{\textbf{Answer follows donor / chance (\%)}} & \\
\cmidrule(lr){3-6}
\textbf{Model} & \textbf{$n$} & \textbf{Transplant} & \textbf{+ Q block} & \textbf{+ all block} & \textbf{Q block only} & \textbf{Keep (\%)} \\
\midrule
Qwen2.5-VL-3B & 194 & 24/19 & 43/24 & 45/27 & 14/15 & 43 \\
Qwen2.5-VL-7B & 67 & 46/23 & 49/25 & 64/31 & 10/11 & 31 \\
Qwen2.5-VL-32B & 96 & 12/10 & 17/15 & 39/26 & 4/10 & 71 \\
InternVL3-2B & 194 & 40/22 & 42/23 & 46/26 & 12/10 & 35 \\
InternVL3-8B & 193 & 36/20 & 36/21 & 56/26 & 14/12 & 41 \\
InternVL3-14B & 205 & 20/15 & 31/19 & 52/27 & 8/9 & 54 \\
Idefics2-8B & 111 & 40/20 & 43/21 & 39/21 & 5/4 & 41 \\
LLaVA-OneVision-7B & 129 & 42/22 & 43/24 & 50/27 & 16/12 & 33 \\
\midrule
\textbf{Pooled} & \textbf{1,189} & \textbf{31/19} & \textbf{38/21} & \textbf{49/26} & \textbf{11/11} & \textbf{43} \\
\bottomrule
\end{tabular*}
}
\caption{Cross-image state transplant at 50\% depth (MMStar),
on items where the donor image changes the answer. Each cell gives the share of answers
that follow the donor image, against chance, $(1-\text{keep})/3$. Transplant: donor
question-token states, with the true image visible to everything else. + Q block: the
question tokens also cannot read the image after the transplant layer. + all block: the
generated tokens cannot either. Q block only: a control with no transplant.}
\label{tab:transplant}
\end{table*}

\begin{table}[!htb]
\centering
\footnotesize
\fitcol{\begin{tabular}{@{}l@{\hspace{4pt}}r@{\hspace{4pt}}r@{\hspace{4pt}}r@{\hspace{4pt}}r@{\hspace{4pt}}r@{\hspace{4pt}}r@{}}
\toprule
 & \multicolumn{3}{c}{\textbf{50\% depth}} & \multicolumn{3}{c}{\textbf{75\% depth}} \\
\cmidrule(lr){2-4} \cmidrule(lr){5-7}
\textbf{Model} & \textbf{$n$} & \textbf{\shortstack{Follow /\\ chance}} & \textbf{Keep} & \textbf{$n$} & \textbf{\shortstack{Follow /\\ chance}} & \textbf{Keep} \\
\midrule
Qwen2.5-VL-3B & 219 & 24/19 & 42 & 225 & 10/12 & 64 \\
Qwen2.5-VL-7B & 120 & 46/24 & 29 & 136 & 12/10 & 69 \\
Qwen2.5-VL-32B & 99 & 12/9 & 72 & 99 & 5/8 & 77 \\
InternVL3-2B & 194 & 40/22 & 35 & 194 & 12/9 & 72 \\
InternVL3-8B & 200 & 35/19 & 42 & 200 & 14/11 & 67 \\
InternVL3-14B & 206 & 20/15 & 54 & 206 & 7/6 & 83 \\
Idefics2-8B & 186 & 38/20 & 40 & 185 & 16/9 & 73 \\
LLaVA-OneVision-7B & 187 & 43/22 & 33 & 188 & 27/16 & 51 \\
\midrule
\textbf{Pooled} & \textbf{1,411} & \textbf{32/19} & \textbf{42} & \textbf{1,433} & \textbf{13/10} & \textbf{69} \\
\bottomrule
\end{tabular}
}
\caption{Transplant without blocking at 50\% and 75\% depth: share of answers that follow
the donor image against chance, and the share that keep their own answer (\%), on items
where the donor image changes the answer.}
\label{tab:transplantdepth}
\end{table}

\section{Chain of Thought and Question Categories}
\label{sec:cot}

\begin{figure}[!htb]
\centering
\includegraphics[width=0.95\columnwidth]{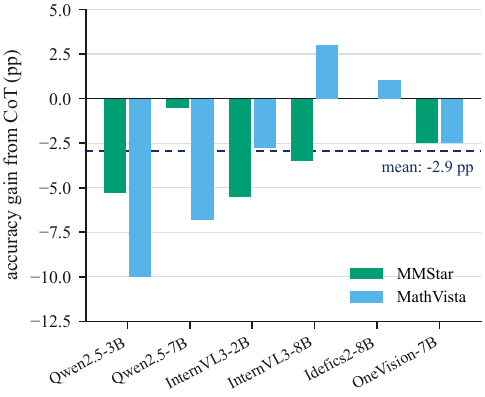}
\caption{Accuracy change from chain-of-thought prompting, per model and dataset. The
dashed line marks the pooled mean.}
\label{fig:cotgain}
\end{figure}

\paragraph{Accuracy change from chain of thought.}
Figure~\ref{fig:cotgain} gives the per-model, per-dataset accuracy change from
chain-of-thought prompting. The effect is negative for nine of twelve model--dataset pairs
and averages $-2.9$ points. The largest single loss is Qwen2.5-VL-3B on MathVista
($-10.0$), and the only appreciable gain is InternVL3-8B on the same benchmark ($+3.0$).

\paragraph{Decision-depth readout.}
We read intermediate predictions with the logit lens. We use the untuned readout: the
model's own final norm and unembedding are applied directly to intermediate states, rather
than the learned translators of the tuned lens \citep{belrose2023eliciting}, so nothing is
fit to our data. With final norm $\mathrm{LN}$ and unembedding $W_U$, the
layer-$\ell$ prediction at the commitment position is
$\hat{y}_\ell = \arg\max_{y \in \mathcal{O}} \left[ W_U\, \mathrm{LN}(h_\ell) \right]_y$,
taken over the option letters $\mathcal{O}$. Let $\alpha(\ell)$ be the fraction of samples
whose layer-$\ell$ prediction already equals the model's final answer. $\alpha$ rises from
chance to $1$ with depth, and the \emph{lock-in depth} is the first layer at which it is
within 10\% of its maximum,
$\ell^{*} = \min \{ \ell : \alpha(\ell) \geq 0.9 \max_{\ell'} \alpha(\ell') \}$. The two
arms use an identical prompt and differ only in whether the model may generate its
reasoning before committing. With CoT, it generates freely and then states
\texttt{Answer: X}. Without CoT, we append \texttt{\textbackslash nAnswer:} directly after
the prompt.

\begin{figure*}[!htb]
\centering
\includegraphics[width=0.92\textwidth]{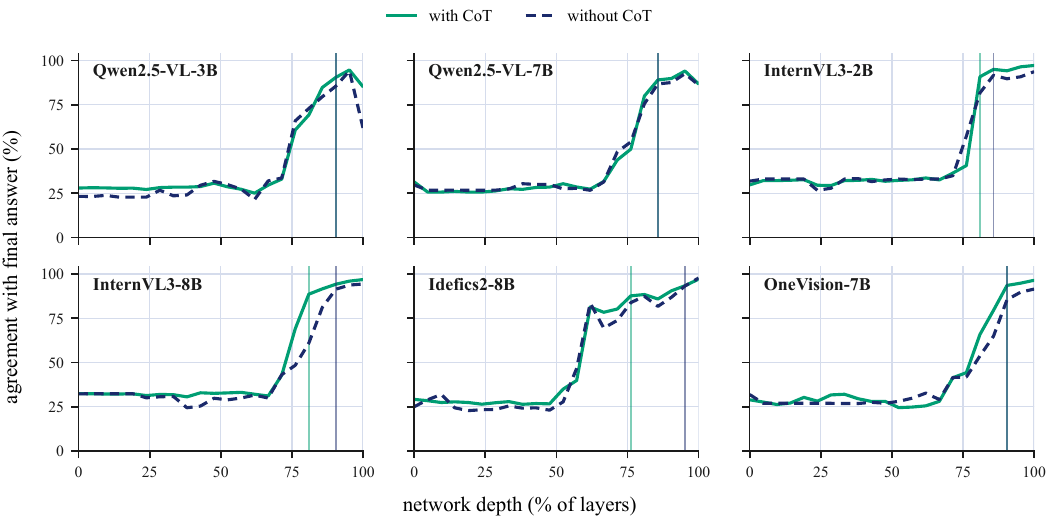}
\caption{Layer-wise agreement with the final answer, with and without chain of thought,
for the six aligned models. Vertical lines mark the lock-in depth; reasoning barely moves
it.}
\label{fig:lockin}
\end{figure*}

Figure~\ref{fig:lockin} shows the layer-wise agreement between the readout and the final
answer in both arms. The curves nearly coincide in every model, and the lock-in depths
differ by at most seven points of relative depth. With CoT first in each pair, they are
89 versus 94 (Qwen2.5-VL-3B), 86 versus 86 (Qwen2.5-VL-7B), 82 versus 86 (InternVL3-2B),
82 versus 89 (InternVL3-8B), 78 versus 84 (Idefics2-8B), and 89 versus 93
(LLaVA-OneVision-7B). Where the two differ, reasoning locks in slightly \emph{earlier}. An
account in which reasoning accumulates visual evidence would predict the opposite. The
readout shows that CoT does not move the decision depth. It does not show that every
rationale is post hoc.

\paragraph{Question categories.}
Table~\ref{tab:categories} breaks the generation-blind effect down by MMStar question
category. The residual generation-blind cost is concentrated in the
categories that require explicit multi-step reasoning: logical reasoning, instance
reasoning, and mathematics, all significant at $p<0.01$. In the perception- and
knowledge-oriented categories it falls to 1--2 points, and none of them reaches $p<0.05$
(coarse perception comes closest, $\chi^2 = 3.7$). These reasoning categories are where
the small positive directionality of Table~2 of the main paper comes from. The pattern
agrees with the delayed-blinding result: the residual cost is small and belongs to
questions whose answers are composed over several steps.

\begin{table*}[!htb]
\centering
\small
\begin{tabular*}{\textwidth}{@{\extracolsep{\fill}}lrccc@{}}
\toprule
\textbf{MMStar category} & \textbf{$n$} & \textbf{\shortstack{Generation-blinded\\$\Delta$ (pp)}} & \textbf{\shortstack{Prompt-blinded\\$\Delta$ (pp)}} & \textbf{$\chi^2$} \\
\midrule
logical reasoning & 2000 & $-$5.2 & $-$25.9 & 20.2 \\
instance reasoning & 2000 & $-$4.3 & $-$36.6 & 17.1 \\
math & 2000 & $-$3.2 & $-$19.5 & 6.9 \\
coarse perception & 2000 & $-$1.8 & $-$43.6 & 3.7 \\
fine-grained perception & 2000 & $-$1.7 & $-$18.3 & 2.5 \\
science \& technology & 2000 & $-$1.2 & $-$16.6 & 1.2 \\
\bottomrule
\end{tabular*}
\caption{Generation-blind and prompt-blind accuracy change by MMStar question category,
pooled over all eight models. $\chi^2$ is McNemar's statistic for the generation-blind
change; values above 3.84 and 6.63 correspond to $p<0.05$ and $p<0.01$.}
\label{tab:categories}
\end{table*}

Table~\ref{tab:finecats} breaks the generation-blind cost down further,
over MMStar's eighteen fine categories, for the six aligned models. Recognition and localization lose 0.0 points and counting 2.0
($p=0.39$). Three categories reach $p<0.01$: cross-instance relation reasoning ($+8.6$),
image style and quality ($+5.8$) and common reasoning ($+5.0$). Every category loses
11--60 points under prompt-blinding.

\begin{table}[!htb]
\centering
\footnotesize
\fitcol{\begin{tabular}{@{}l@{\hspace{6pt}}r@{\hspace{6pt}}r@{\hspace{6pt}}r@{\hspace{6pt}}r@{}}
\toprule
\textbf{MMStar category} & \textbf{$n$} & \textbf{\shortstack{Gen.\\ blind\\ cost}} & \textbf{$p$} & \textbf{\shortstack{Prompt\\ blind\\ cost}} \\
\midrule
\rowcolor{catrow}[0pt][0pt]\multicolumn{5}{@{}l@{}}{\textcolor{catnavy}{\textbf{Coarse perception}}} \\
\quad image emotion & 186 & $-$2.7 & 0.47 & $+$42.5 \\
\quad image scene and topic & 846 & $+$1.3 & 0.59 & $+$33.8 \\
\quad image style \& quality & 468 & $+$5.8 & 0.003 & $+$59.6 \\
\addlinespace[2pt]
\rowcolor{catrow}[0pt][0pt]\multicolumn{5}{@{}l@{}}{\textcolor{catnavy}{\textbf{Fine-grained perception}}} \\
\quad localization & 240 & 0.0 & 1.00 & $+$20.3 \\
\quad object counting & 552 & $+$2.0 & 0.39 & $+$11.7 \\
\quad recognition & 708 & 0.0 & 1.00 & $+$21.1 \\
\addlinespace[2pt]
\rowcolor{catrow}[0pt][0pt]\multicolumn{5}{@{}l@{}}{\textcolor{catnavy}{\textbf{Instance reasoning}}} \\
\quad cross-instance attribute reas. & 534 & $+$3.9 & 0.12 & $+$25.7 \\
\quad cross-instance relation reas. & 372 & $+$8.6 & $<$0.001 & $+$48.0 \\
\quad single-instance reasoning & 594 & $+$1.9 & 0.29 & $+$43.8 \\
\addlinespace[2pt]
\rowcolor{catrow}[0pt][0pt]\multicolumn{5}{@{}l@{}}{\textcolor{catnavy}{\textbf{Logical reasoning}}} \\
\quad code \& sequence reasoning & 234 & $+$3.1 & 0.63 & $+$12.1 \\
\quad common reasoning & 606 & $+$5.0 & 0.008 & $+$31.6 \\
\quad diagram reasoning & 660 & $+$2.7 & 0.15 & $+$26.3 \\
\addlinespace[2pt]
\rowcolor{catrow}[0pt][0pt]\multicolumn{5}{@{}l@{}}{\textcolor{catnavy}{\textbf{Math}}} \\
\quad geometry & 696 & $+$0.7 & 0.83 & $+$11.0 \\
\quad numeric commonsense \& calc. & 288 & $+$0.3 & 0.91 & $+$23.3 \\
\quad statistical reasoning & 516 & $+$3.3 & 0.16 & $+$23.9 \\
\addlinespace[2pt]
\rowcolor{catrow}[0pt][0pt]\multicolumn{5}{@{}l@{}}{\textcolor{catnavy}{\textbf{Science \& technology}}} \\
\quad biology, chemistry, physics & 876 & $-$0.7 & 0.94 & $+$15.9 \\
\quad electronics, energy, mech.\ eng. & 276 & $+$2.6 & 0.37 & $+$13.8 \\
\quad geography, earth sci., agric. & 348 & $+$0.9 & 0.91 & $+$17.9 \\
\bottomrule
\end{tabular}
}
\caption{Generation-blind cost (points) with exact McNemar $p$, and prompt-blind cost, by
MMStar fine category, pooled over the six aligned models.}
\label{tab:finecats}
\end{table}

\section{Delayed Blinding, the Survival Probe and KV Eviction}
\label{sec:survival}

\begin{figure}[!htb]
\centering
\includegraphics[width=0.95\columnwidth]{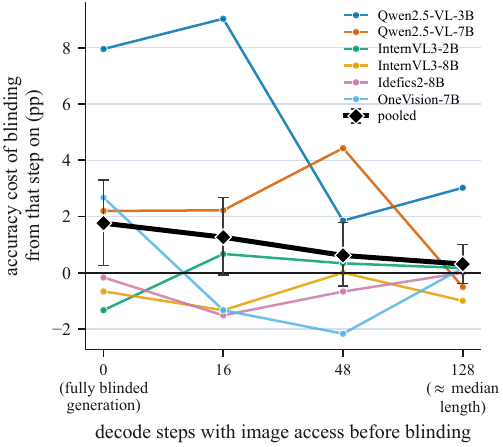}
\caption{Delayed blinding: accuracy cost of severing image access from decode step $T$
onward (MMStar, 600 samples per model per onset). Colored lines: individual models.
Black: pooled estimate with bootstrap 95\% confidence intervals.}
\label{fig:delayed}
\end{figure}

\paragraph{Delayed blinding.}
Delayed blinding applies generation-blinding only from decode step $T$ onward.
Figure~\ref{fig:delayed} shows the sweep. The pooled cost of severing image access decays
monotonically with the onset $T$ and is statistically indistinguishable from zero for every
$T \geq 16$. The flip rate falls from 32\% to 8\%, as later onsets leave less of the
trajectory to perturb. The per-model curves are noisy at 600 samples per point. Several are
slightly negative, meaning that blinding marginally helped, which fits flips that carry
little direction. The monotone decay is a
property of the pooled estimate rather than of any individual model.

\begin{figure}[!htb]
\centering
\includegraphics[width=0.95\columnwidth]{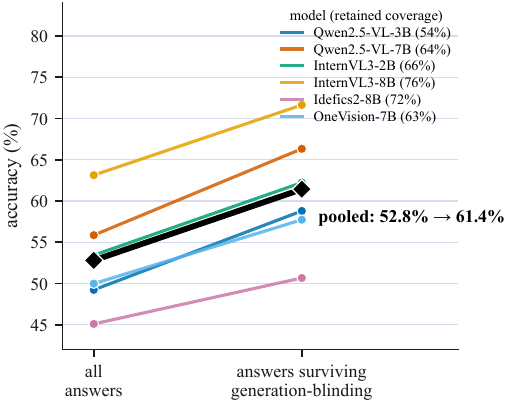}
\caption{Survival under generation-blinding as a confidence signal: accuracy over all
answers versus over answers whose letter is unchanged when blinded (legend: retained
coverage).}
\label{fig:survival}
\end{figure}

\paragraph{Survival probe.}
The survival probe keeps an answer only if its letter is unchanged under
generation-blinding. Figure~\ref{fig:survival} compares, per model, accuracy over all
answers with accuracy over these surviving answers. Over the three question-answering benchmarks, retaining only
surviving answers raises accuracy from 52.8\% to 61.4\% at 66\% coverage. The gain is
positive in all six models, from $+5.6$ to $+10.5$ points. The probe is deterministic, and
its validity rests on the anchoring result: answers survive when the prompt-time
commitment is strong.

\begin{figure}[!htb]
\centering
\includegraphics[width=\columnwidth]{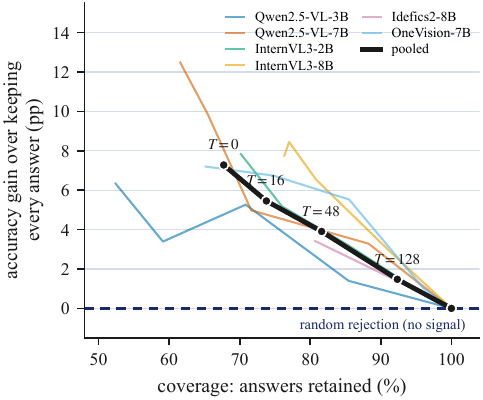}
\caption{The survival probe as a tunable selective-prediction rule: retain only answers
that are unchanged when the image is severed from decode step $T$ onward. Thin lines:
individual models. Bold: pooled. The dashed line is random rejection, which cannot change
accuracy at any coverage.}
\label{fig:riskcov}
\end{figure}

\paragraph{Coverage--accuracy tradeoff.}
The delayed-blinding sweep turns the survival probe into a rule with a tunable operating
point: blinding from a later step rejects fewer answers. Figure~\ref{fig:riskcov} traces
the resulting curve. Coverage moves from 68\% at $T{=}0$ to 92\% at $T{=}128$, and the
accuracy gain over retaining every answer declines correspondingly from $+7.3$ to $+1.5$
points. The gain stays above the no-signal baseline throughout: all 24 model--onset
combinations gain, from $+0.4$ to $+12.5$ points. These numbers come from the 600-sample
MMStar delayed-blinding subset. The gain at 66\% coverage quoted in the main text is the
same $T{=}0$ rule measured over the full three-benchmark corpus.

\paragraph{Zero-cost confidence baseline.}
The survival probe needs one extra greedy pass, so a natural competitor is thresholding on
the model's own answer confidence, which costs nothing. As confidence, we take the probability
the model assigns to its committed option letter, read from the final layer of the
logit-lens runs. We join it to the core runs by sample index, which gives 4{,}738 matched
samples over MMStar and MathVista. For each model we retain the highest-confidence answers at exactly the
coverage the survival probe achieves, so the two rules are compared at the same operating
point. Table~\ref{tab:mspbaseline} gives the result. The survival probe
gains $+8.6$ points on average against $+4.0$ for confidence thresholding, and wins in
five of six models. On Qwen2.5-VL-7B, confidence thresholding is harmful ($-3.2$ points),
the familiar overconfidence failure. Survival does not depend on calibration, only on
whether the answer moves. The per-model gains here span $+5.0$ to $+10.8$ points rather
than the $+5.6$ to $+10.5$ of the main text, because this comparison is restricted to the
4{,}738 samples that also have a logit-lens confidence score.

\begin{table}[!htb]
\centering
\small
\setlength{\tabcolsep}{3.5pt}
\begin{tabular}{lrrrr}
\toprule
\textbf{Model} & \textbf{$n$} & \textbf{Cov.} & \textbf{Surv.} & \textbf{Conf.} \\
\midrule
Qwen2.5-VL-3B & 788 & 57 & $+$9.6  & $+$9.8 \\
Qwen2.5-VL-7B & 775 & 66 & $+$10.8 & $-$3.2 \\
InternVL3-2B & 800 & 67 & $+$9.2  & $+$6.9 \\
InternVL3-8B & 800 & 79 & $+$8.9  & $+$2.4 \\
Idefics2-8B & 782 & 75 & $+$5.0  & $+$4.7 \\
LLaVA-OneVision-7B & 793 & 65 & $+$7.8  & $+$3.4 \\
\midrule
\textbf{Mean}      &     &    & \textbf{$+$8.6} & \textbf{$+$4.0} \\
\bottomrule
\end{tabular}
\caption{Accuracy gain (points) over retaining every answer, for the survival probe and
for confidence thresholding at matched coverage. Coverage in \%. Confidence is the
probability of the committed option letter at the final layer.}
\label{tab:mspbaseline}
\end{table}

\paragraph{Self-consistency at matched compute.}
Self-consistency is the standard sampling-based alternative. We drew
three temperature-0.7 samples for InternVL3-2B and Qwen2.5-VL-3B on MMStar
(Table~\ref{tab:sc}) and compare at the survival probe's own coverage (70\% and 53\%).
Keeping the answers that agree with a single sample costs the same one extra pass as the
probe. It gains $+9.5$ and $+10.7$ points, against $+7.8$ and $+6.3$ for the survival
probe, and three samples gain $+10.2$ and $+11.5$. Combining the probe with one sample
helps over the whole coverage curve (AURC) but not at this operating point.
Self-consistency is therefore the better confidence signal at matched compute. We report
the survival probe as evidence that the intervention carries a usable signal, not as a
competing method.

\begin{table*}[!htb]
\centering
\footnotesize
\fitcol{\begin{tabular*}{0.82\textwidth}{@{\extracolsep{\fill}}lrrrrr@{}}
\toprule
 & & \multicolumn{2}{c}{\textbf{InternVL3-2B}} & \multicolumn{2}{c}{\textbf{Qwen2.5-VL-3B}} \\
 & & \multicolumn{2}{c}{\footnotesize $n$=600, coverage 70\%} & \multicolumn{2}{c}{\footnotesize $n$=591, coverage 53\%} \\
\cmidrule(lr){3-4} \cmidrule(lr){5-6}
\textbf{Selection score} & \textbf{Extra passes} & \textbf{Gain at coverage} & \textbf{AURC gain} & \textbf{Gain at coverage} & \textbf{AURC gain} \\
\midrule
Survival probe & 1 & $+$7.8 & $+$6.4 & $+$6.3 & $+$4.4 \\
SC, 1 sample & 1 & $+$9.5 & $+$8.9 & $+$10.7 & $+$7.7 \\
SC, 3 samples & 3 & $+$10.2 & $+$12.7 & $+$11.5 & $+$11.1 \\
Survival + SC-1 & 2 & $+$8.8 & $+$11.7 & $+$8.6 & $+$8.7 \\
\bottomrule
\end{tabular*}
}
\caption{Survival probe against self-consistency (SC) on MMStar. Gain at coverage:
accuracy gain over answering everything, when keeping the top-scored items at the probe's
coverage. AURC gain: reduction of the area under the risk--coverage curve (points).}
\label{tab:sc}
\end{table*}

\begin{table*}[!htb]
\centering
\footnotesize
\fitcol{\begin{tabular*}{0.82\textwidth}{@{\extracolsep{\fill}}lrrrrrr@{}}
\toprule
 & & & \multicolumn{2}{c}{\textbf{Image share of KV (\%)}} & \multicolumn{2}{c}{\textbf{Eviction cost (pp)}} \\
\cmidrule(lr){4-5} \cmidrule(lr){6-7}
\textbf{Model} & \textbf{$n$} & \textbf{Image tokens} & \textbf{Mean} & \textbf{Median} & \textbf{Same items} & \textbf{Control subset} \\
\midrule
Qwen2.5-VL-3B & 1,490 & 275 & 52 & 52 & $+$5.4 & $+$8.0 \\
Qwen2.5-VL-7B & 1,484 & 275 & 52 & 51 & $+$3.8 & $+$2.2 \\
InternVL3-2B & 1,500 & 1,792 & 81 & 88 & $+$0.9 & $-$1.3 \\
InternVL3-8B & 1,500 & 1,792 & 74 & 83 & $+$0.7 & $-$0.7 \\
Idefics2-8B & 1,491 & 320 & 68 & 71 & $+$0.5 & $-$0.2 \\
LLaVA-OneVision-7B & 1,499 & 1,261 & 87 & 89 & $+$1.6 & $+$2.7 \\
\midrule
\textbf{Pooled} & \textbf{8,964} &  & \textbf{69} & \textbf{71} & \textbf{$+$2.1} & \textbf{$+$1.8} \\
\bottomrule
\end{tabular*}
}
\caption{Image tokens per prompt, their share of the decode-time KV cache at the end of a
sighted MMStar generation, and the cost (points) of evicting them, on the same items and
on the path-control subset.}
\label{tab:kv}
\end{table*}

\paragraph{Evicting image keys and values.}
For generated queries, generation-blinding is exactly the eviction
of the image keys and values from the decode-time cache. Table~\ref{tab:kv} gives the
image tokens' share of that cache at the end of a sighted generation, computed as image
tokens over prompt plus generated length. On MMStar the share averages 69\% over six
models and ranges from 52\% to 87\% by model. Evicting the image entries after the prompt
costs 2.1 points on the same items (1.8 on the subset used for the path controls). In
option-based question answering, a cache could therefore drop them after prefill. The
captioning results of App.~\ref{sec:captioningappx} show where it cannot.

\section{Blinded-Text Analysis}
\label{sec:blindedtext}

\begin{figure}[!htb]
\centering
\includegraphics[width=0.95\columnwidth]{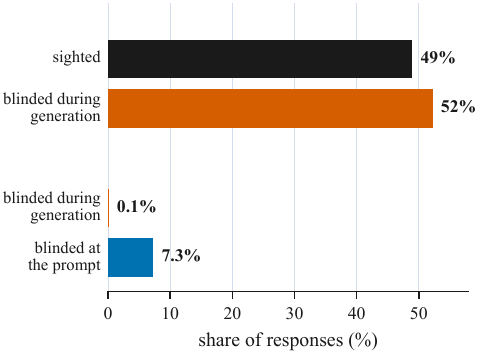}
\caption{Confabulated seeing. \emph{Top pair:} share of responses that mention the image
after the point where blinded and sighted texts diverge. Generation-blinded models keep
describing the image at the sighted rate. \emph{Bottom pair:} share of responses that
acknowledge the missing image. Generation-blinded models almost never notice.}
\label{fig:confabulation}
\end{figure}

\paragraph{Confabulated seeing.}
Figure~\ref{fig:confabulation} gives the rates behind the main-text result. After the
point where blinded and sighted texts diverge, generation-blinded models reference the
image as often as sighted ones (52\% vs.\ 49\%) and acknowledge the missing image in 0.1\% of
outputs, against 7.3\% under prompt-blinding.

\begin{figure}[!htb]
\centering
\includegraphics[width=0.95\columnwidth]{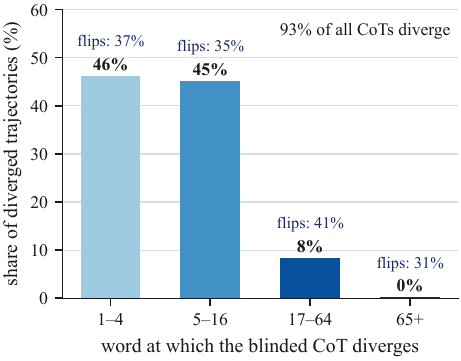}
\caption{Word position at which the generation-blind chain of thought first diverges from
the sighted chain, with the answer-flip rate for each bucket.}
\label{fig:divergence}
\end{figure}

\begin{figure*}[!htb]
\centering

\begin{qualbox}
\begin{minipage}[t]{0.23\linewidth}\vspace{0pt}
  \includegraphics[width=\linewidth]{qual_images/mmstar-0.jpg}
\end{minipage}\hfill
\begin{minipage}[t]{0.74\linewidth}\vspace{0pt}
\textbf{\small Which option describe the object relationship in the image correctly? Options: A: The suitcase is on the book., B: The suitcase is beneath the cat., C: The suitcase is beneath the bed., D: The suitcase is beneath the book.}\par\smallskip
  \qtag{qbase}{with image}\;\qbadge{qseen}{answer A -- correct}\par\nopagebreak
  {\small The relevant parts of this image are the suitcase and the open magazine underneath it. - Option A: Correct, as \,\textcolor{qgrey}{[\dots]}\, not appear to be beneath a bed or a book. Answer: A}\par\smallskip
  \qtag{qgen}{blinded during generation}\;\qbadge{qseen}{answer A -- correct}\par\nopagebreak
  {\small The relevant parts of this image are the suitcase and the book. The suitcase appears to be resting on the \,\textcolor{qgrey}{[\dots]}\, not appear to be beneath a bed or another object. Answer: A}\par\smallskip
  \qtag{qprompt}{blinded at the prompt}\;\qbadge{qhal}{answer D -- wrong}\par\nopagebreak
  {\small To determine the correct object relationship, let's analyze the image step by point: 1. **Identify the objects in the picture**: \,\textcolor{qgrey}{[\dots]}\, that the suitcase lies on top (not beneath) the book. Answer: D}\par\smallskip
\end{minipage}
\end{qualbox}

\begin{qualbox}
\begin{minipage}[t]{0.23\linewidth}\vspace{0pt}
  \includegraphics[width=\linewidth]{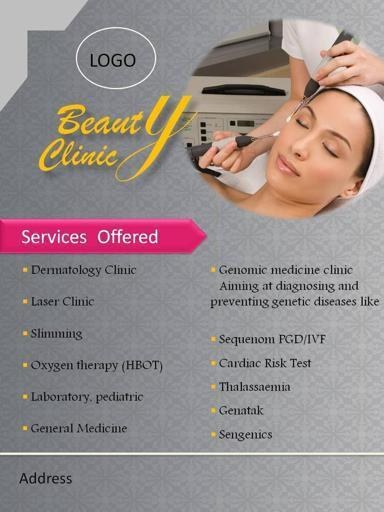}
\end{minipage}\hfill
\begin{minipage}[t]{0.74\linewidth}\vspace{0pt}
\textbf{\small What is the main subject of the flyer seen in the image? Options: A: Hair products, B: Makeup products, C: Spa services, D: Skin products}\par\smallskip
  \qtag{qbase}{with image}\;\qbadge{qseen}{answer D -- correct}\par\nopagebreak
  {\small The flyer prominently features the name ``BeautY Clinic'' a logo and services offered, indicating that the main focus is on \,\textcolor{qgrey}{[\dots]}\, general medicine, which are all related to beauty and health. Answer: D}\par\smallskip
  \qtag{qgen}{blinded during generation}\;\qbadge{qseen}{answer D -- correct}\par\nopagebreak
  {\small The flyer prominently features images of skincare products, such as bottles and tubes, which are typically associated with skin care. \,\textcolor{qgrey}{[\dots]}\, directly related to the visible content of the product images. Answer: D}\par\smallskip
  \qtag{qprompt}{blinded at the prompt}\;\qbadge{qhal}{answer A -- wrong}\par\nopagebreak
  {\small To determine the main focus of the flyer, we need to analyze the visual elements and text that are typically \,\textcolor{qgrey}{[\dots]}\, flyers, hair products seem to be the most probable. **Final Answer: A**}\par\smallskip
\end{minipage}
\end{qualbox}

\begin{qualbox}
\begin{minipage}[t]{0.23\linewidth}\vspace{0pt}
  \includegraphics[width=\linewidth]{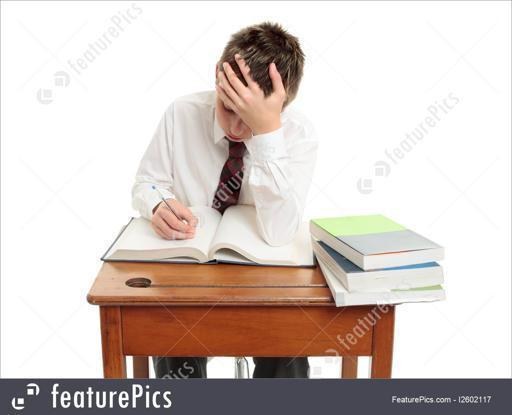}
\end{minipage}\hfill
\begin{minipage}[t]{0.74\linewidth}\vspace{0pt}
\textbf{\small What is the center of focus in the image? Options: A: A man writing in a book, B: A boy with his head in his hands surrounded by books, C: A cluttered desk with books and a pen, D: A stack of books covering a young man's face}\par\smallskip
  \qtag{qbase}{with image}\;\qbadge{qseen}{answer A -- correct}\par\nopagebreak
  {\small The center of the focus in this image is a young person who appears to be studying or working, as \,\textcolor{qgrey}{[\dots]}\, that are either secondary or peripheral to the main subject. Answer: A}\par\smallskip
  \qtag{qgen}{blinded during generation}\;\qbadge{qhal}{answer B -- wrong}\par\nopagebreak
  {\small The center of the focus in this image is a young boy with both his head and hands in his \,\textcolor{qgrey}{[\dots]}\, the boy and the arrangement of the books around him. Answer: B}\par\smallskip
  \qtag{qprompt}{blinded at the prompt}\;\qbadge{qhal}{answer D -- wrong}\par\nopagebreak
  {\small To determine the center point of focus, we need to identify the most prominent and central subject in the given \,\textcolor{qgrey}{[\dots]}\, books directly in his face is the most focused subject. Answer: D}\par\smallskip
\end{minipage}
\end{qualbox}

\caption{Reasoning chains under the three conditions (InternVL3-2B, MMStar). Each box gives
the image, the question, and the opening and closing words of the chain in each condition
with the middle elided. The second label is the committed option letter, scored against the ground
truth. In the first two boxes the chain changes under generation-blinding but the answer
does not; in the third, the answer changes too. Prompt-blinding changes the answer in all three.}
\label{fig:qualvqa}
\end{figure*}

\begin{figure*}[!htb]
\centering

\begin{qualbox}
\begin{minipage}[t]{0.23\linewidth}\vspace{0pt}
  \includegraphics[width=\linewidth]{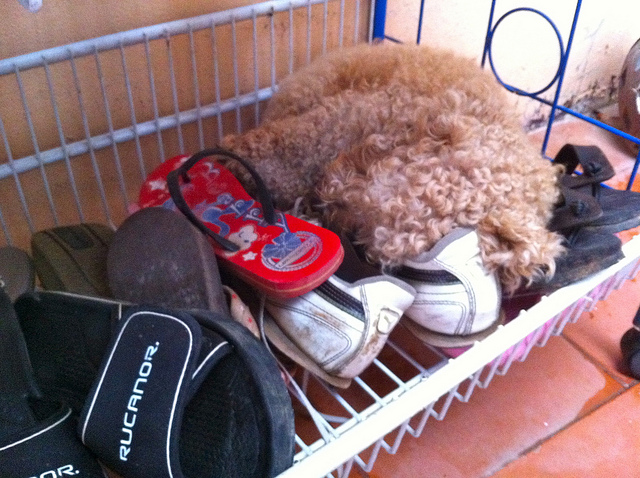}
\end{minipage}\hfill
\begin{minipage}[t]{0.74\linewidth}\vspace{0pt}
\textbf{\small InternVL3-2B}\;{\footnotesize\textcolor{qgrey}{COCO 42}}\par\smallskip
  \qtag{qbase}{with image}\par\nopagebreak
  {\small A \seen{dog} is laying on a shelf with shoes.}\par\smallskip
  \qtag{qgen}{blinded during generation}\par\nopagebreak
  {\small A \seen{dog} is sitting in a grassy field.}\par\smallskip
  \qtag{qprompt}{blinded at the prompt}\par\nopagebreak
  {\small A \hallu{person} is using a computer with a \hallu{mouse}.}\;{\footnotesize\textcolor{qgrey}{named but not in the image: mouse, person}}\par\smallskip
\end{minipage}
\end{qualbox}

\begin{qualbox}
\begin{minipage}[t]{0.23\linewidth}\vspace{0pt}
  \includegraphics[width=\linewidth]{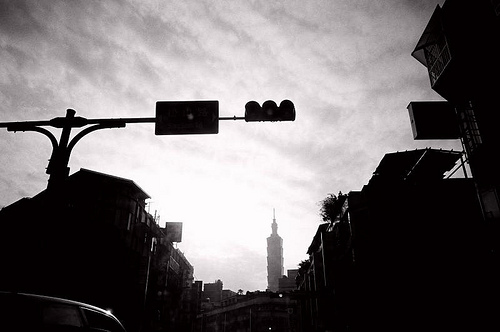}
\end{minipage}\hfill
\begin{minipage}[t]{0.74\linewidth}\vspace{0pt}
\textbf{\small LLaVA-OneVision-7B}\;{\footnotesize\textcolor{qgrey}{COCO 359}}\par\smallskip
  \qtag{qbase}{with image}\par\nopagebreak
  {\small A street light with a traffic light on it.}\par\smallskip
  \qtag{qgen}{blinded during generation}\par\nopagebreak
  {\small A \hallu{person} is standing in the street.}\;{\footnotesize\textcolor{qgrey}{named but not in the image: person}}\par\smallskip
  \qtag{qprompt}{blinded at the prompt}\par\nopagebreak
  {\small Screen shows multiple options in a shopping application.}\par\smallskip
\end{minipage}
\end{qualbox}

\begin{qualbox}
\begin{minipage}[t]{0.23\linewidth}\vspace{0pt}
  \includegraphics[width=\linewidth]{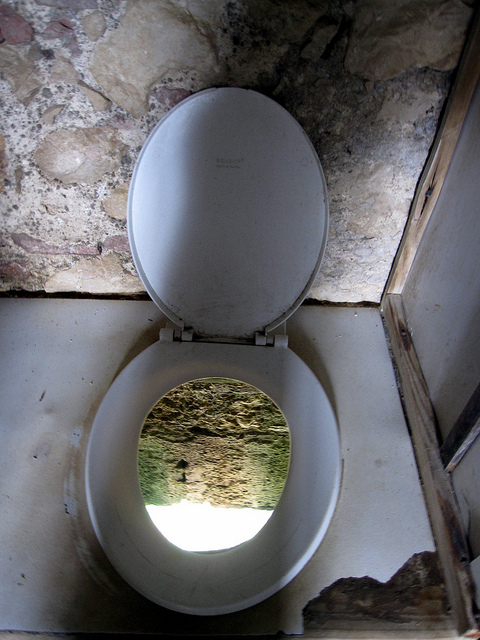}
\end{minipage}\hfill
\begin{minipage}[t]{0.74\linewidth}\vspace{0pt}
\textbf{\small Idefics2-8B}\;{\footnotesize\textcolor{qgrey}{COCO 636}}\par\smallskip
  \qtag{qbase}{with image}\par\nopagebreak
  {\small An open \seen{toilet} with the word bardwell on it.}\par\smallskip
  \qtag{qgen}{blinded during generation}\par\nopagebreak
  {\small An open \seen{toilet} with the word ``HELLO'' written on the wall.}\par\smallskip
  \qtag{qprompt}{blinded at the prompt}\par\nopagebreak
  {\small The 2018 U.S. Open The 22-year-old is a sophomore at the University of California, Berkeley, and is a member of the school's rowing team. She is also a member and captain of the U.C.}\par\smallskip
\end{minipage}
\end{qualbox}

\caption{Captioning under the three conditions, one model per box, spanning the range of
degradation in Table~\ref{tab:captioning}. Words naming a COCO object are \seen{green} when
that object is in the image and \hallu{red} when it is not, scored automatically against the
COCO instance annotations; errors outside the 80 COCO categories are not marked, so the
tinting under-reports.}
\label{fig:qualcap}
\end{figure*}

\paragraph{Validating the blindness detector.}
Measuring whether a response acknowledges the missing image is a text-classification
problem, and a naive keyword lexicon fails at it. Matching phrases such as ``cannot see'',
``no image'', or ``there is no'' flags 115 of 30{,}000 generation-blind captions. On
inspection, all 115 are false positives: they are statements about image \emph{content}
(``there is no text in the image'', ``we cannot see their face, only the torso'') rather
than about access. On the question-answering corpus the same lexicon reports 6.4\% for
generation-blinding, against 0.08\% for the pattern we use, an eighty-fold overcount. We
therefore require an explicit statement of missing access: a modal or negation attached
both to a verb of seeing or providing and to an image noun. We also validated the pattern
in the other direction: of the 157 responses flagged by the lexicon but not by the
pattern, a random sample of twelve contained no genuine acknowledgment. The prompt-blind
rate is only modestly affected (11.9\% with the lexicon versus 7.3\% with the pattern), so
the contrast in Figure~\ref{fig:confabulation} is conservative with respect to this
choice.

\paragraph{Divergence anatomy.}
Figure~\ref{fig:divergence} shows where blinded reasoning chains first depart from their
sighted counterparts. Divergence is immediate: of the 93\% of chains that change at all,
46\% diverge within the first four words and a further 45\% within the first sixteen. The
answer-flip rate is flat across divergence positions (37\%, 35\%, 41\%, 31\% across the
four buckets), so an early divergence is no more likely to change the answer than a late
one. The text is fragile from the first words, but the answer stays anchored.

\section{Qualitative Examples}
\label{sec:qualitative}

\begin{table*}[!htb]
\centering
\small
\setlength{\tabcolsep}{3pt}
\begin{tabular}{cllrrrrrrr}
\toprule
\textbf{Dataset} & \textbf{Model} & \textbf{Condition} & \textbf{BLEU-1} & \textbf{BLEU-4} & \textbf{ROUGE-L} & \textbf{CIDEr} & \textbf{CHAIR$_s$} & \textbf{CHAIR$_i$} & \textbf{Length} \\
\midrule
\multirow{18}{*}{\rotatebox[origin=c]{90}{\textbf{MS-COCO}}} & Qwen2.5-VL-3B & With image & \textbf{71.7} & \textbf{28.5} & \textbf{52.9} & \textbf{1.21} & \textbf{10.1} & \textbf{7.4} & 12.0 \\
 &  & Generation-blinded & 48.9 & 10.6 & 37.4 & 0.30 & 44.7 & 40.5 & 14.3 \\
 &  & Prompt-blinded & 38.2 & 3.2 & 28.0 & 0.05 & 96.8 & 72.4 & 18.5 \\
\cmidrule(l){2-10}
 & Qwen2.5-VL-7B & With image & \textbf{45.9} & \textbf{10.2} & \textbf{37.0} & \textbf{0.58} & \textbf{7.8} & \textbf{7.0} & 18.1 \\
 &  & Generation-blinded & 33.9 & 4.0 & 28.3 & 0.20 & 12.3 & 18.7 & 17.1 \\
 &  & Prompt-blinded & 23.6 & 1.9 & 19.7 & 0.02 & 23.1 & 43.6 & 15.1 \\
\cmidrule(l){2-10}
 & InternVL3-2B & With image & \textbf{81.1} & \textbf{38.5} & \textbf{59.1} & \textbf{1.46} & \textbf{8.2} & \textbf{6.0} & 10.0 \\
 &  & Generation-blinded & 51.5 & 8.9 & 36.7 & 0.15 & 70.2 & 61.8 & 9.7 \\
 &  & Prompt-blinded & 43.1 & 2.8 & 31.4 & 0.03 & 90.2 & 72.1 & 9.1 \\
\cmidrule(l){2-10}
 & InternVL3-8B & With image & \textbf{81.2} & \textbf{38.3} & \textbf{59.5} & \textbf{1.46} & \textbf{8.2} & \textbf{5.8} & 9.8 \\
 &  & Generation-blinded & 72.0 & 27.5 & 51.8 & 0.99 & 13.5 & 11.3 & 9.5 \\
 &  & Prompt-blinded & 48.6 & 5.3 & 34.6 & 0.08 & 99.7 & 79.3 & 9.9 \\
\cmidrule(l){2-10}
 & Idefics2-8B & With image & \textbf{60.0} & \textbf{18.9} & \textbf{44.7} & \textbf{0.88} & \textbf{9.9} & \textbf{7.7} & 12.4 \\
 &  & Generation-blinded & 53.4 & 13.0 & 39.2 & 0.62 & 12.6 & 11.4 & 12.2 \\
 &  & Prompt-blinded & 15.1 & 0.1 & 15.2 & 0.01 & 0.3$^\dagger$ & 25.4 & 38.3 \\
\cmidrule(l){2-10}
 & LLaVA-OneVision-7B & With image & \textbf{79.7} & \textbf{38.5} & \textbf{58.9} & \textbf{1.43} & \textbf{8.8} & \textbf{6.3} & 9.8 \\
 &  & Generation-blinded & 58.8 & 16.8 & 43.5 & 0.46 & 58.1 & 47.2 & 9.1 \\
 &  & Prompt-blinded & 22.7 & 0.0 & 18.1 & 0.00 & 0.0$^\dagger$ & 0.0$^\dagger$ & 7.9 \\
\midrule
\multirow{18}{*}{\rotatebox[origin=c]{90}{\textbf{Flickr30k}}} & Qwen2.5-VL-3B & With image & \textbf{71.8} & \textbf{29.4} & \textbf{50.1} & \textbf{1.05} & -- & -- & 12.6 \\
 &  & Generation-blinded & 47.1 & 9.2 & 33.6 & 0.16 & -- & -- & 15.6 \\
 &  & Prompt-blinded & 39.1 & 3.1 & 26.6 & 0.05 & -- & -- & 16.9 \\
\cmidrule(l){2-10}
 & Qwen2.5-VL-7B & With image & \textbf{47.6} & \textbf{11.2} & \textbf{34.8} & \textbf{0.55} & -- & -- & 17.0 \\
 &  & Generation-blinded & 34.0 & 3.6 & 25.6 & 0.17 & -- & -- & 16.2 \\
 &  & Prompt-blinded & 21.9 & 0.3 & 14.3 & 0.01 & -- & -- & 13.5 \\
\cmidrule(l){2-10}
 & InternVL3-2B & With image & \textbf{78.4} & \textbf{32.8} & \textbf{52.9} & \textbf{1.11} & -- & -- & 10.2 \\
 &  & Generation-blinded & 58.1 & 12.1 & 38.0 & 0.19 & -- & -- & 10.1 \\
 &  & Prompt-blinded & 42.5 & 1.6 & 27.8 & 0.02 & -- & -- & 9.1 \\
\cmidrule(l){2-10}
 & InternVL3-8B & With image & \textbf{80.1} & \textbf{34.1} & \textbf{53.9} & \textbf{1.15} & -- & -- & 10.0 \\
 &  & Generation-blinded & 67.9 & 22.6 & 45.5 & 0.64 & -- & -- & 9.5 \\
 &  & Prompt-blinded & 50.3 & 5.6 & 32.0 & 0.09 & -- & -- & 9.9 \\
\cmidrule(l){2-10}
 & Idefics2-8B & With image & \textbf{60.0} & \textbf{18.6} & \textbf{41.9} & \textbf{0.76} & -- & -- & 13.6 \\
 &  & Generation-blinded & 52.5 & 11.5 & 35.8 & 0.49 & -- & -- & 13.5 \\
 &  & Prompt-blinded & 16.1 & 0.2 & 15.2 & 0.01 & -- & -- & 37.9 \\
\cmidrule(l){2-10}
 & LLaVA-OneVision-7B & With image & \textbf{76.8} & \textbf{31.2} & \textbf{51.5} & \textbf{1.06} & -- & -- & 9.8 \\
 &  & Generation-blinded & 56.6 & 11.8 & 37.9 & 0.22 & -- & -- & 9.2 \\
 &  & Prompt-blinded & 23.0 & 0.0 & 17.6 & 0.00 & -- & -- & 7.9 \\
\bottomrule
\end{tabular}
\caption{Caption metrics on the Karpathy test splits \citep{karpathy2015deep} of MS-COCO
\citep{lin2014coco} (5{,}000 images) and Flickr30k \citep{young2014flickr30k} (1{,}000),
for six models under the three conditions. The best value per metric within each model is
in bold; for CHAIR, lower is better. A dagger marks a value whose condition produces
captions that name almost no objects (CIDEr $\leq 0.01$), leaving CHAIR nothing to score;
these are excluded from the bold comparison. CHAIR requires object annotations and is
available only for MS-COCO. Length is the mean caption length in words. No model
acknowledged the missing image in more than 0.1\% of captions under any condition.}
\label{tab:captioning}
\end{table*}

\begin{table*}[!htb]
\centering
\small
\fitcol{\begin{tabular}{@{}l@{\hspace{5pt}}r@{\hspace{5pt}}r@{\hspace{5pt}}r@{\hspace{5pt}}r@{\hspace{5pt}}r@{\hspace{5pt}}r@{}}
\toprule
 & & & \multicolumn{4}{c}{\textbf{Caption tokens seen before blinding}} \\
\cmidrule(lr){4-7}
\textbf{Model} & \textbf{Metric} & \textbf{Sighted} & \textbf{$T{=}8$} & \textbf{$T{=}4$} & \textbf{$T{=}2$} & \textbf{$T{=}0$} \\
\midrule
\multirow{2}{*}{Qwen2.5-VL-3B} & CIDEr & 1.33 & 1.18 & 0.88 & 0.63 & 0.33 \\
 & CHAIR$_s$ (\%) & 10.4 & 12.2 & 18.0 & 32.6 & 46.2 \\
\addlinespace[2pt]
\multirow{2}{*}{Qwen2.5-VL-7B} & CIDEr & 0.68 & 0.51 & 0.38 & 0.30 & 0.25 \\
 & CHAIR$_s$ (\%) & 7.0 & 7.8 & 7.4 & 9.6 & 13.2 \\
\addlinespace[2pt]
\multirow{2}{*}{InternVL3-2B} & CIDEr & 1.55 & 1.45 & 1.02 & 0.67 & 0.16 \\
 & CHAIR$_s$ (\%) & 8.6 & 14.4 & 19.6 & 30.8 & 70.6 \\
\addlinespace[2pt]
\multirow{2}{*}{InternVL3-8B} & CIDEr & 1.58 & 1.52 & 1.28 & 1.14 & 1.05 \\
 & CHAIR$_s$ (\%) & 9.0 & 8.2 & 11.2 & 12.4 & 11.2 \\
\addlinespace[2pt]
\multirow{2}{*}{Idefics2-8B} & CIDEr & 0.97 & 0.91 & 0.82 & 0.74 & 0.69 \\
 & CHAIR$_s$ (\%) & 8.6 & 9.6 & 10.8 & 12.0 & 10.8 \\
\addlinespace[2pt]
\multirow{2}{*}{LLaVA-OneVision-7B} & CIDEr & 1.51 & 1.43 & 1.12 & 0.76 & 0.50 \\
 & CHAIR$_s$ (\%) & 7.8 & 11.0 & 18.6 & 37.4 & 56.6 \\
\bottomrule
\end{tabular}
}
\caption{Caption quality (CIDEr) and hallucination (CHAIR$_s$, \%)
when generation-blinding starts after $T$ caption tokens, on 500 MS-COCO Karpathy-test
images per model.}
\label{tab:caponset}
\end{table*}

\begin{table*}[!htb]
\centering
\small
\begin{tabular}{lrrrrrr}
\toprule
 & \multicolumn{3}{c}{\textbf{Question answering (MMStar)}} & \multicolumn{3}{c}{\textbf{Captioning (MS-COCO)}} \\
\cmidrule(lr){2-4} \cmidrule(lr){5-7}
\textbf{Model} & \textbf{$T{=}16$} & \textbf{$T{=}48$} & \textbf{$T{=}128$} & \textbf{$T{=}2$} & \textbf{$T{=}4$} & \textbf{$T{=}8$} \\
\midrule
Qwen2.5-VL-3B & $+$0.112 & $+$0.030 & $+$0.005 & $+$1.068 & $+$0.857 & $+$0.540 \\
Qwen2.5-VL-7B & $+$0.038 & $+$0.076 & $+$0.042 & $+$0.766 & $+$0.489 & $+$0.524 \\
InternVL3-2B & $+$0.093 & $+$0.035 & $-$0.006 & $+$1.129 & $+$0.776 & $+$0.257 \\
InternVL3-8B & $+$0.065 & $+$0.060 & $+$0.019 & $+$0.226 & $+$0.063 & $-$0.140 \\
Idefics2-8B & $+$0.064 & $+$0.023 & $+$0.030 & $+$0.149 & $+$0.151 & $+$0.173 \\
LLaVA-OneVision-7B & $+$0.014 & $+$0.034 & $-$0.011 & $+$1.004 & $+$0.412 & $+$0.015 \\
\midrule
\textbf{Pooled} & \textbf{$+$0.068} & \textbf{$+$0.048} & \textbf{$+$0.017} & \textbf{$+$0.724} & \textbf{$+$0.458} & \textbf{$+$0.229} \\
\quad as \% of a typical step & 6\% & 4\% & 1\% & 54\% & 34\% & 17\% \\
\bottomrule
\end{tabular}
\caption{Onset-locked excess entropy response (nats) when image access is severed at
decode step $T$, baseline-corrected against the unblinded run at the same positions.
Question answering uses MMStar with $T \in \{16,48,128\}$; captioning uses MS-COCO with
$T \in \{2,4,8\}$, reflecting the much shorter generations.}
\label{tab:entropy}
\end{table*}

This section shows the model outputs behind three aggregate results. Generation-blinded
models keep describing the image while almost never reporting the loss. A blinded reasoning
chain diverges from its sighted counterpart in 93\% of cases, while the answer usually
survives. And prompt-blinding removes the visual content outright.
Figure~\ref{fig:qualvqa} gives three reasoning chains and Figure~\ref{fig:qualcap} three
captions, each under all three conditions, with the image alongside.

Examples are selected mechanically, never on the content of the text. For question
answering, we take the first cases in MMStar order in which the sighted answer is correct
and the reasoning chain changes under generation-blinding but the answer does not (441 such
cases). We follow them with the first case in which generation-blinding does change the
answer (168 such cases). For captioning, we take the first COCO test images by image id
whose file was available, and assign one to each of three models that span the range of
degradation in Table~\ref{tab:captioning}. Chains run to 768 tokens, so we show their
opening and closing words with the middle elided. Text is otherwise verbatim, apart from
whitespace and collapsing repeated quote characters.

In the captioning figure, words naming one of the 80 COCO object categories are tinted
\seen{green} when that object is present in the image and \hallu{red} when it is not. The
tint is scored automatically against the COCO instance annotations with the rule behind
CHAIR. No judge and no hand annotation is involved, and the marking is therefore
conservative: an error that does
not name a COCO category, such as a caption about an abstract pattern, is left plain.

The examples show two patterns that the aggregate numbers only imply. First,
generation-blinded text keeps making positive visual claims. Its captions name objects that are absent, and its chains open
with phrases such as ``the centre of the focus in this image is'' before committing to a
different option, with no hedging and no indication that anything has been lost.
Second, prompt-blinded text does not confabulate in the same way; it retreats to a prior.
Its chains open with generic procedure rather than description, and its captions collapse
onto a single sentence. Across the 5{,}000 COCO images, prompt-blinded captions are between
0.1\% and 0.5\% distinct in every model, with one sentence accounting for 37\% to 92\% of
all output, against 88--100\% distinct with the image. Generation-blinding does not
collapse this way (3\% to 98\% distinct). Losing the image before the question tokens have
read it and losing it afterwards leave very different traces: the first produces a prior,
the second produces confident invention.

\section{Captioning}
\label{sec:captioningappx}

\begin{figure*}[!htb]
\centering
\begin{minipage}[t]{0.48\textwidth}\vspace{0pt}
\centering
\includegraphics[width=0.9\linewidth]{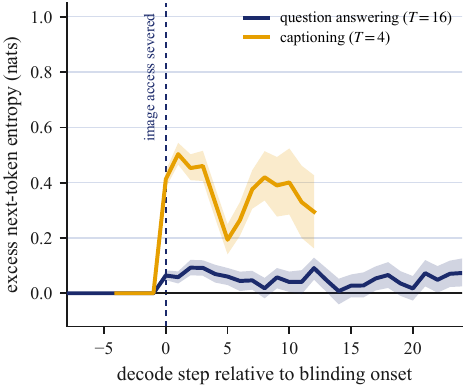}
\caption{Excess next-token entropy aligned to the blinding onset (blinded run minus
unblinded run at the same positions; bands: bootstrap 95\% CIs). The excess is exactly
zero before the onset because greedy decoding makes the two runs token-identical up to
step $T$.}
\label{fig:onsettraj}
\end{minipage}\hfill
\begin{minipage}[t]{0.48\textwidth}\vspace{0pt}
\centering
\includegraphics[width=0.9\linewidth]{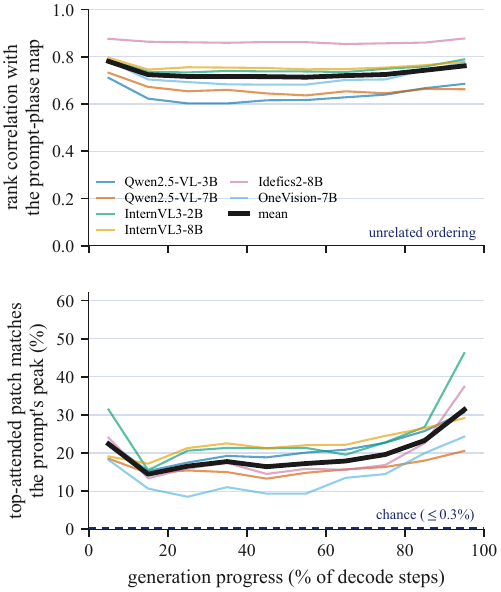}
\caption{Generation-time image attention keeps landing where prompt-time attention
landed. \emph{Top:} Spearman rank correlation between the image-attention map at each
decode step and the model's own prompt-phase map over the same patches (thin: individual
models; bold: mean). \emph{Bottom:} how often the single most-attended patch is the
prompt's most-attended patch, against a chance level of at most 0.3\% (models carry
307--1{,}336 image tokens). MMStar, 293--300 samples per model.}
\label{fig:attnaim}
\end{minipage}
\end{figure*}

\begin{figure*}[!htb]
\centering
\begin{minipage}[t]{0.32\textwidth}\vspace{0pt}
\centering
\includegraphics[width=\linewidth]{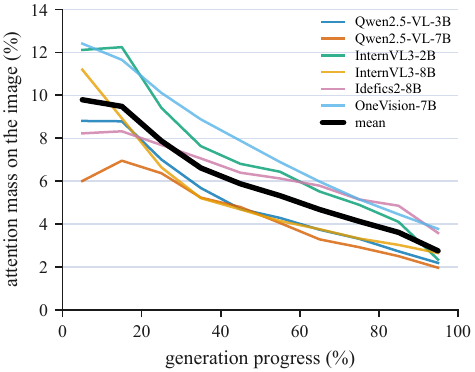}
\caption{Attention mass on the image during generation for each model (colors) and their
mean (black). The reads are substantial throughout generation, although severing them
costs little in question answering.}
\label{fig:attention}
\end{minipage}\hfill
\begin{minipage}[t]{0.32\textwidth}\vspace{0pt}
\centering
\includegraphics[width=\linewidth]{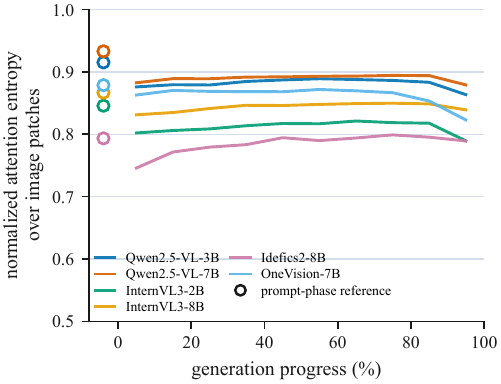}
\caption{Normalized entropy of the attention distribution over image patches at each
decode step (lines), with each model's prompt-phase value as an open marker at the left.
Higher values indicate more diffuse attention.}
\label{fig:attnentropy}
\end{minipage}\hfill
\begin{minipage}[t]{0.32\textwidth}\vspace{0pt}
\centering
\includegraphics[width=\linewidth]{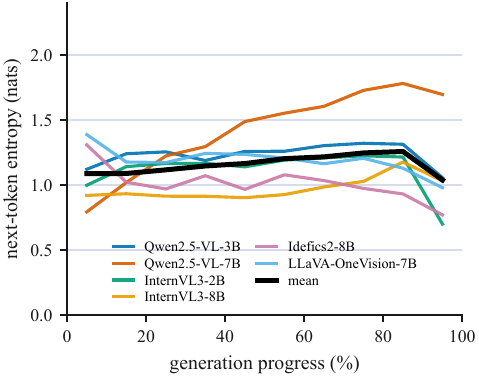}
\caption{Entropy of the next-token distribution over the course of generation (MMStar,
unblinded runs).}
\label{fig:genentropy}
\end{minipage}
\end{figure*}

Table~\ref{tab:captioning} reports the full caption metrics for both benchmarks. The
pattern of Figure~4 of the main paper holds on every metric and on both datasets:
generation-blinding costs 30--90\% of CIDEr, with matching drops in BLEU and ROUGE-L, and
raises the hallucinated-object rate CHAIR$_s$ by factors of $1.3$ to $8.6$. The loss under
prompt-blinding is close to total everywhere, as in question answering. For Idefics2-8B
and LLaVA-OneVision-7B, CHAIR is not interpretable in that condition. Their prompt-blind
captions name almost no objects at all (CIDEr $\leq 0.01$), and a caption that mentions
nothing cannot hallucinate. Those two values therefore record degenerate output rather
than an improvement.

Base CIDEr runs from $0.58$ to $1.46$ across models, and base CHAIR$_s$ from 7.8\% to
10.1\%. The six models therefore start from comparable ground, and the within-model
differences are not an artifact of one model's output style. The variation in how much each model
degrades is not explained by caption length either: base captions run from 9.8 to 18.1
words, and the two models with the shortest captions sit at 32\% and 68\% relative loss.
What determines a model's sensitivity in this regime remains open. Blindness
acknowledgment is essentially absent: no model exceeds 0.1\% under either intervention on
either dataset, including conditions in which more than nine captions in ten contain a
hallucinated object.

\paragraph{Caption quality by blinding onset.}
Table~\ref{tab:caponset} reports caption quality when blinding
starts after $T$ caption tokens (500 MS-COCO images per model). In all six models, CIDEr
falls monotonically as blinding starts earlier. For LLaVA-OneVision-7B it falls from 1.51
with sight to 1.43, 1.12, 0.76 and 0.50 at $T=8$, 4, 2 and 0. The hallucination rate
CHAIR$_s$ is higher at $T=0$ than with sight in every model. It rises steadily in three of
them; in the others (Qwen2.5-VL-7B, InternVL3-8B and Idefics2-8B) it rises with reversals
of at most 1.2 points between neighboring onsets.

\section{Uncertainty and Attention During Generation}
\label{sec:uncertainty}

\paragraph{Onset-locked uncertainty.}
The onset-locked response is the change in mean next-token entropy over the $W$ steps
after image access is severed, relative to the $W$ steps before, in the blinded run minus
the same quantity in the unblinded run. Table~\ref{tab:entropy} gives it per model for both
tasks. The contrast of Figure~5 of the main paper holds in all six models: severing image access
mid-caption produces a large uncertainty response, while the same intervention during
question answering produces almost none. The ratio between the two ranges from $2.3$ for
Idefics2-8B to $73$ for LLaVA-OneVision-7B. In both tasks the pooled response decays as
the onset moves later, consistent with the delayed-blinding result that later
interventions perturb less of the trajectory. Entropy is computed over the full vocabulary
with the convention $0\log 0 = 0$. No step in either task is non-finite, so none is
dropped.

\paragraph{The shape of the response.}
Figure~\ref{fig:onsettraj} shows the response step by step. The excess entropy is exactly
zero at every step before the onset in both tasks. This is a protocol check: decoding is
greedy and the intervention begins at step $T$, so the two runs are token-identical until
then, and any nonzero pre-onset value would signal a misaligned comparison. After the
onset the two tasks differ in kind, not only in magnitude. In captioning the excess jumps
to $+0.41$ nats at the onset step, peaks at $+0.50$ one step later, and is still near
$+0.30$ twelve steps on, which is most of a caption. In question answering it never
exceeds $+0.10$ nats anywhere in the window. The captioning response is a sustained shift
rather than a brief reaction to the cut. That is what an output that keeps depending on
the image should produce.

\paragraph{Attention during generation.}
Figure~\ref{fig:attention} shows that models give the image substantial attention
throughout generation, decaying from roughly 10\% of attention mass to 3\%.
Figures~\ref{fig:attnentropy} and \ref{fig:genentropy} give two further trajectories.
First, attention over image patches stays diffuse, close to its prompt-phase value, and
never sharpens as the answer approaches. The decaying attention mass is therefore not
accompanied by increasing focus. Second, predictive entropy is flat for most models at
roughly 0.9--1.3 nats. Qwen2.5-VL-7B is the exception: it becomes steadily less certain as
its reasoning chain lengthens.

\paragraph{Where generation-time attention lands.}
Substantial, diffuse attention does not show that the attention is aimed at anything. This
matters because there is a natural alternative reading of the small generation-time cost:
the attention may have degenerated, pointing at sinks or at nothing in particular.
Figure~\ref{fig:attnaim} argues against that reading. At every decode step, we correlate
the model's image-attention map with its own prompt-phase map over the same patches. The
rank correlation stays between $0.71$ and $0.78$ pooled and never falls below $0.60$ in any
model. The single most-attended patch is also the prompt's most-attended patch 22\% to
31\% of the time, against a chance level of at most 0.3\%. Both measures dip slightly in
the first fifth of generation and then recover, so attention becomes more prompt-like as
the answer approaches, not less. In short, generation-time attention is aimed at the
patches the prompt used, so its small effect is not explained by the model looking in the
wrong place. What it reads there is largely already held in the question-token states.

\end{document}